\pdfoutput=1
\documentclass[journal]{IEEEtran}
\usepackage{amsmath,amsfonts}
\usepackage{algorithmic}
\usepackage{array}
\usepackage[caption=false,font=normalsize,labelfont=sf,textfont=sf]{subfig}
\usepackage{textcomp}
\usepackage{stfloats}
\usepackage{url}
\usepackage{verbatim}
\usepackage{graphicx}
\usepackage{cite}
\usepackage{multirow}
\usepackage{threeparttable}
\usepackage{caption}
\usepackage{booktabs}
\usepackage{bm}
\usepackage{xcolor}
\usepackage{soul}
\usepackage[colorlinks=true, urlcolor=blue]{hyperref}
\usepackage{overpic}
\def\BibTeX{{\rm B\kern-.05em{\sc i\kern-.025em b}\kern-.08em
    T\kern-.1667em\lower.7ex\hbox{E}\kern-.125emX}}
\usepackage{balance}

\definecolor{revcolor}{RGB}{140, 0, 140}   %

\newif\ifhighlight
\highlighttrue        %
\highlightfalse     %

\ifhighlight
  \newcommand{\rev}[1]{\textcolor{revcolor}{#1}}
  \newenvironment{revblock}{\color{revcolor}}{}
  \newcommand{\rc}{\color{revcolor}}
\else
  \newcommand{\rev}[1]{#1}
  
  \newcommand{\rc}{}
\fi

\begin{document}
\bstctlcite{IEEEexample:BSTcontrol}
\title{\huge DecepTIV: A Large-Scale Benchmark for Robust Detection of T2V and I2V Synthetic Videos}
\author{Sotirios Stamnas, Vitomir \v{S}truc, and Victor Sanchez
\thanks{S. Stamnas is with the University of Warwick, CV4 7AL, Coventry, U.K. (e-mail: Sotirios.Stamnas@warwick.ac.uk).}%
\thanks{V. \v{S}truc is with the Faculty of Electrical Engineering, University of Ljubljana, Tr\v{z}a\v{s}ka cesta 25, 1000 Ljubljana, Slovenia (e-mail: vitomir.struc@fe.uni-lj.si).}%
\thanks{V. Sanchez is with the University of Warwick, CV4 7AL, Coventry, U.K., and also with the Universitat Aut\`{o}noma de Barcelona, 08193 Barcelona, Spain (e-mail: V.F.Sanchez-Silva@warwick.ac.uk).}
}

\markboth{}{Stamnas \MakeLowercase{\textit{et al.}}: DecepTIV: A Large-Scale Benchmark for Robust Detection of T2V
and I2V Synthetic Videos}

\maketitle

\begin{abstract}
The latest advances in generative AI have enabled the creation of synthetic media that are indistinguishable from authentic content. To counteract this, the research community has developed numerous synthetic media detectors, primarily targeting face-centric deepfake manipulations. However, the detection of the most recent type of synthetic videos, Text-To-Video (T2V) and Image-To-Video (I2V), \rev{has received considerably less attention, and progress is still limited by the lack of reliable open-source detection datasets}.~To address this gap, we introduce DecepTIV, a large-scale fake video detection dataset containing thousands of videos generated by the latest T2V and I2V models. To ensure real-world relevance, DecepTIV features realistic-looking scenes in contexts where misinformation could pose societal risks. Additionally, we also propose a modular generation pipeline that supports extending the dataset with future T2V and I2V models. The pipeline generates synthetic videos based on real video content, ensuring content similarity between real and fake examples.~We show that such content similarity is essential for training robust detectors, as models may otherwise overfit to scene semantics. We further introduce a rigorous evaluation protocol that includes in-generator, cross-generator, perturbation-based, and cross-dataset testing to simulate realistic detection challenges.~Using this protocol, we benchmark the performance of \rev{fourteen state-of-the-art fake media detectors} and expose critical limitations in their generalization. Finally, to address the shortcomings of existing detectors, we also introduce TuneTIV, a baseline detector trained using Visual Prompt Tuning, which achieves the best performance across nearly all settings.~Our dataset DecepTIV, along with the full code of our experiments and the video generation pipeline, is publicly available at \href{https://github.com/sotossta/DecepTIV}{https://github.com/sotossta/DecepTIV}. \vspace{-1mm}
\end{abstract}


\section{Introduction}
\label{sec:intro}

\begin{table*}[tb]
\caption{Comparison of existing T2V and I2V detection datasets.}
\label{table:existing_dataset_comparison}
\centering
\resizebox{1.0\linewidth}{!}{
\begin{threeparttable}

\centering
\begin{tabular}{l|lllllllll}

\toprule
Dataset        & Published   & \begin{tabular}[c]{@{}l@{}}Fake \\ Videos\end{tabular} & Methods     & \begin{tabular}[c]{@{}l@{}}Enhanced\\ Prompts\end{tabular} & \begin{tabular}[c]{@{}l@{}}Unique \\ Prompts\end{tabular} & \begin{tabular}[c]{@{}l@{}}Real-World \\ Deceptiveness\end{tabular} & \begin{tabular}[c]{@{}l@{}}Content \\ Correlation\end{tabular} & \begin{tabular}[c]{@{}l@{}}No. \\ Perturb.\end{tabular} \\ \midrule
Vahdati \emph{et al}. \cite{vahdati2024beyond} & CVPRW’ 24  & 8,651  & 7  & $\times$    & Unclear     & Low & $\times$       & 1    \\

GenVideo \cite{chen2024demamba}       & Unpublished$^{\dagger}$     & \textbf{1,048,575}   & 10   & $\times$  & 5,600  & Low & $\times$    & 8   \\

Chang et al. \cite{chang2024matters}   &Unpublished$^{\dagger}$      & 7,819    & 5    & $\times$       & Unclear     & Low   & Only in I2V    & 0           \\

GenVidBench \cite{ni2025genvidbench}    & AAAI' 26       & 109,200      & 8       & $\times$   & 27,300    & Low    & Partially        & 0        \\ \midrule

{DecepTIV} (Ours)       & -        & 40,620    & \textbf{15} & $\checkmark$   & \textbf{31,620} & \textbf{High}         & \textbf{Yes}   & \textbf{15}                                                                          \\ \bottomrule
\end{tabular}

\begin{tablenotes}
\item[$\dagger$] Available on ArXiv as a preprint.
\end{tablenotes}
\end{threeparttable}
}
\end{table*}

\IEEEPARstart{I}{n} recent years, generative AI has made great strides, allowing the creation of fake media~\footnote{In this work, \emph{fake or synthetic media} refers to AI-generated videos and images with no text or audio.} with unprecedented realism. While often used for creative and entertainment purposes, this technology has also facilitated the generation of deceptive images and videos that can be used for defamation or misinformation. 
To counteract potential misuse of these technologies, the research community has developed various approaches for detecting synthetic media \cite{shiohara2022SBI, qian2020thinking, wang2023dire} that provide impressive detection performance.
One of the key reasons behind this progress has been the availability of high-quality detection datasets \cite{rossler2019faceforensics++,he2021forgerynet,zhu2023genimage}, which are essential for training and testing detectors. Specifically, as of 2025, there are at least 16 open-source fake image and video detection datasets, featuring more than 40 different manipulations \cite{yan2024df40, yan2023deepfakebench}.

Most recently, two novel synthetic video generation paradigms, Text-To-Video (T2V) and Image-To-Video (I2V), have revolutionized generative AI. These methods generate fully artificial videos given a descriptive text-prompt, a starting frame, or a combination of both. Unlike traditional deepfakes, which largely focus on facial manipulations, T2V and I2V methods can generate videos depicting people, objects, and entire scenes. While this technology offers great creative potential, it also raises serious concerns about misuse, such as fabricating events to spread misinformation and fear. Specifically, popular models like Sora 2~\cite{Sora_2}, have been used to create ultra-realistic videos of robberies, home intrusions, and bombings that never occurred~\cite{Sora_2_example}. \rev{Although T2V/I2V video detection has recently attracted growing attention, with dedicated detectors \cite{xu2023tall,kundu2025towards,kundu2026saga,ben2026training}, and datasets \cite{vahdati2024beyond,chen2024demamba,chang2024matters,ni2025genvidbench} being proposed, progress is still hindered by the lack of large-scale, reliable datasets tailored to this type of fake media.}

\begin{figure}[t]
    \centering
    \begin{overpic}[width=1.0\columnwidth]{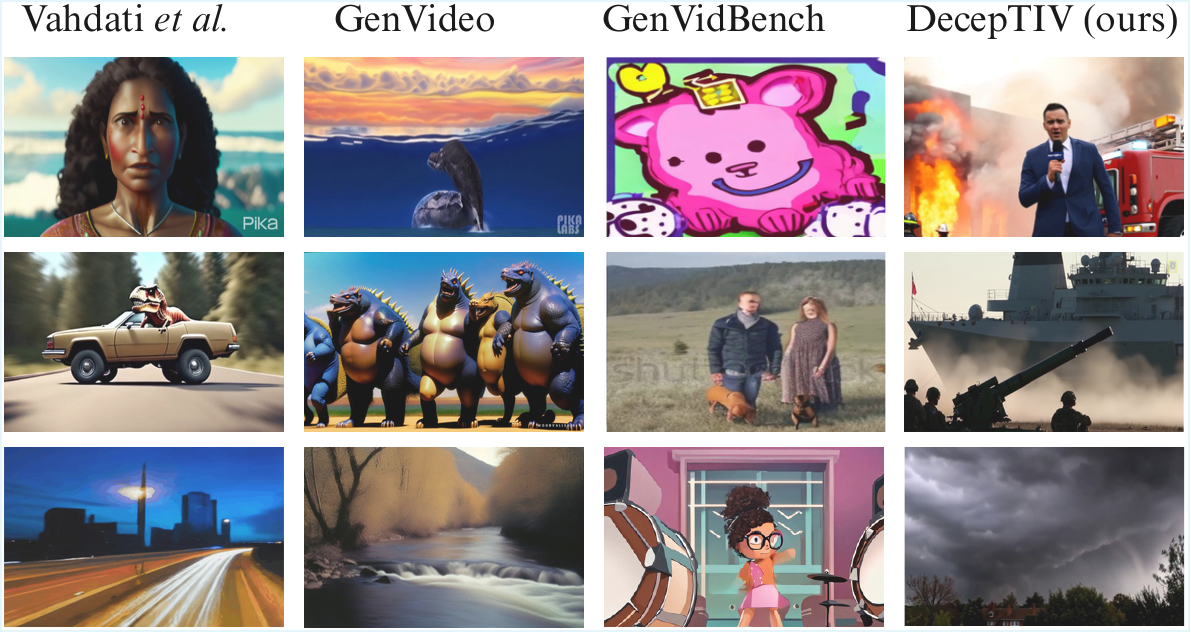}
        \put(19, 50.5){\small \cite{vahdati2024beyond}}   
        \put(41.4, 50.5){\small \cite{chen2024demamba}}
        \put(69, 50.5){\small \cite{ni2025genvidbench}}
    \end{overpic}
    \vspace{-2mm}
    \caption{Example frames of AI-generated videos in existing datasets and DecepTIV.}
    \label{fig:comparison_of_video_samples}
\end{figure}
\setcounter{footnote}{0}

While there are a few recent works that have introduced T2V/I2V detection datasets, these primarily share four main disadvantages: \textbf{(1)} The video generation pipelines are often unspecified or poorly documented; \textbf{(2)} Good practices such as ``prompt enhancement'', which can improve the quality of the videos, are not employed; \textbf{(3)} As illustrated in Fig. \ref{fig:comparison_of_video_samples}, existing datasets often contain videos with cartoon-like characters and fictional scenes, making them less suitable for real-world detection scenarios; \textbf{(4)} There is no content correlation between real and fake videos. First, an unclear generation pipeline can result in inconsistent video quality, hinder reproducibility, and prevent future dataset expansion as new T2V/I2V models emerge. Second, prompt enhancement is crucial in aligning the input prompt to the linguistic style, length and content emphasis used during model training~\cite{kong2024hunyuanvideo}, \emph{e.g.}, describing scene dynamics effectively \cite{xing2024dynamicrafter}. Its absence in the generation of current datasets may lead to suboptimal video quality. Third, synthetic videos featuring fictional characters and scenes pose minimal societal risk in terms of spreading misinformation, unlike synthetic videos that depict real-world events. Furthermore, the real videos used in current T2V/I2V detection datasets consist of natural footage \cite{kay2017kinetics,xu2023youku,monfort2021spoken,hosler2019video,yang2024vript, wang2024videofactory}, meaning that the distribution of real and fake videos is quite different and therefore suboptimal for training detectors. Finally, the lack of content correlation between real and fake \rev{training} videos poses a serious risk: detectors may inadvertently learn to distinguish videos based on scene semantics rather than patterns hidden in fake videos. This issue does not arise in facial manipulation datasets, where content is inherently controlled due to the focus on faces. \rev{While GenVidBench \cite{ni2025genvidbench} introduced semantic alignment between real and fake videos in its test set, the training data of existing datasets remains uncorrelated.} To address these gaps in synthetic video detection, we make the following contributions:

\begin{enumerate}
    \item We introduce \textbf{DecepTIV}, a novel large-scale dataset for T2V/I2V video detection. DecepTIV includes videos generated by 15 State-Of-The-Art (SOTA) models and addresses key limitations of existing datasets, such as the lack of content correlation \rev{between real and fake training videos} and absence of realistic videos that could pose security concerns.~DecepTIV also contains videos with 15 types of perturbations that are commonly used to hide traces useful for detecting fake videos.

    \item We propose an extensible pipeline for generating synthetic videos based on real reference videos, that can be easily adapted to any T2V or I2V model. This approach ensures content correlation and facilitates future dataset expansion with data of similar characteristics as new generative models emerge.

    \item We incorporate DecepTIV into a benchmark to facilitate reproducible detector training and testing and propose four evaluation protocols for testing detectors trained on DecepTIV, which emphasize real-world detection cases: \textbf{(1)} In-generator; \textbf{(2)} Cross-generator; \textbf{(3)} Perturbed video; and \textbf{(4)} Cross-dataset.

    \item We introduce TuneTIV, a baseline detector built on a CLIP-ViT backbone and fine-tuned via Visual Prompt Tuning \cite{jia2022visual}. We benchmark TuneTIV against \rev{14 SOTA fake media detectors} using our evaluation protocols. TuneTIV achieves the best performance across nearly all settings and demonstrates strong generalization to unseen generators. 
\end{enumerate}

\section{Related Work} \label{sec:Related_Work}

\begin{figure}[t]
    \centering
    \includegraphics[width=1.0\columnwidth]{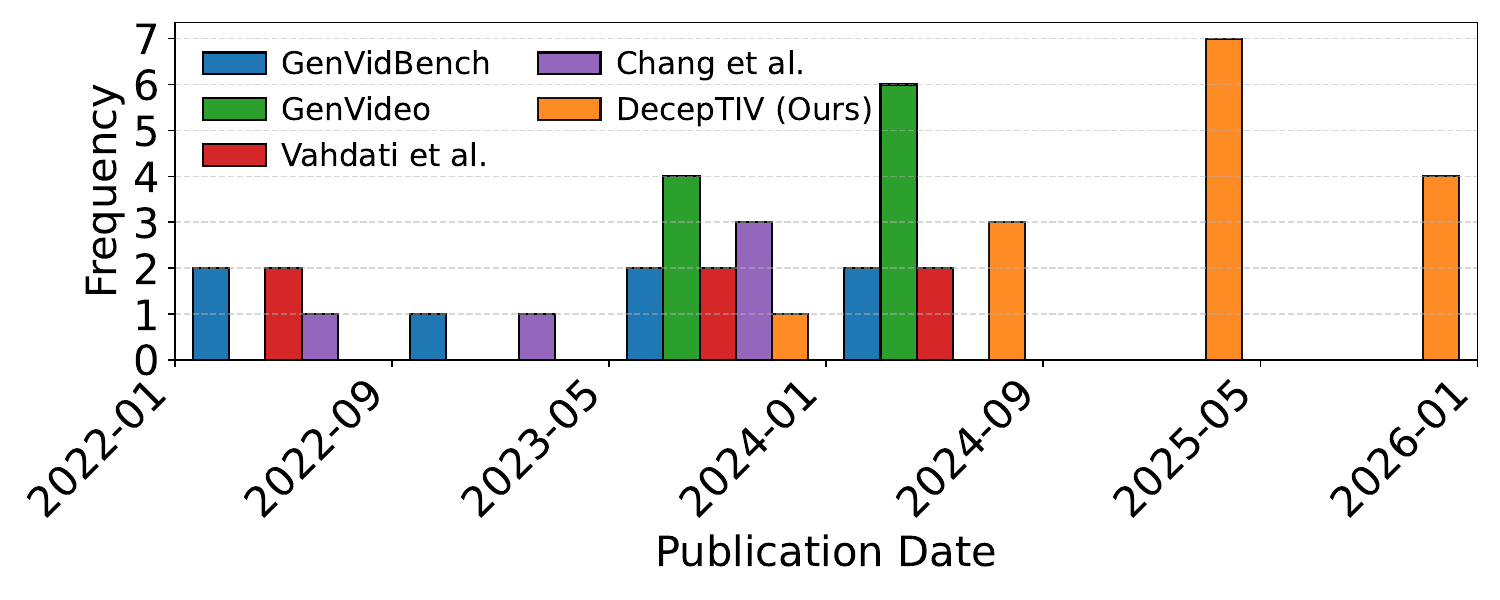}\vspace{-1mm}
    \caption{Distribution of publication dates of the T2V/I2V generators used in existing detection datasets and in DecepTIV.}
    \label{fig:distribution_publication_dates_gen}
\end{figure}

\noindent\textbf{Video Generation}. Recent advances in generative modeling, such as Video Latent Diffusion Models (LDMs) \cite{ho2022video} and autoregressive transformers \cite{vaswani2017attention}, have led to two major video generation paradigms: T2V, which generates videos based on descriptive text prompts, and I2V, which produces temporally consistent videos conditioned on an initial frame and a prompt describing the scene dynamics. Modern models such as CogVideo \cite{hong2022cogvideo}, Stable Video Diffusion \cite{blattmann2023stable}, DynamiCrafter \cite{xing2024dynamicrafter}, EasyAnimate \cite{xu2024easyanimate}, Open-Sora \cite{opensora}, HunyuanVideo \cite{kong2024hunyuanvideo}, and Wan \cite{wang2025wan}, improve spatio-temporal coherence, video length, and visual fidelity using hierarchical training, motion priors, and large-scale architectures. Closed-source models like Sora~2~\cite{Sora_2}, Veo~3~\cite{Veo3}, Gen~3~\cite{Runway-Gen3}, and Luma~\cite{Luma} further achieve SOTA photorealism. A full overview of video generation models is provided in~\cite{xing2024survey}.

\vspace{1mm}\noindent\textbf{Fake Media Detection}.~There has been a significant amount of research focused on developing detection algorithms for AI-generated content.~Early detection methods employ CNN architectures to distinguish between fake and authentic images \cite{afchar2018mesonet,rossler2019faceforensics++}. A popular line of research extracts features from the frequency domain to expose synthetic content \cite{thies2019dneuraltextures,liu2021spatial,luo2021generalizing,zhang2019detecting}.
Other methods leverage temporal inconsistencies that might occur in fake videos \cite{zheng2021exploring,xu2023tall,guan2022delving}. Lastly, recent works formulate the detection problem as an anomaly detection task; \emph{i.e.}, learning exclusively from pristine media, with the aim of detecting synthetic media as out-of-distribution samples~\cite{khalid2020oc, larue2023seeable, leyva2024data, stamnas2025difffake, ricker2024aeroblade}.
\begin{table*}[]
\caption{Statistics of real \& fake videos in \emph{DecepTIV}. The last row refers to the cumulative statistics of the fake videos across all generators.}\vspace{-1mm}
\label{table:table_statistics}
\centering
\begin{tabular}{l|lcll|ll|ll|ll}
\toprule

\multirow{2}{*}{\textbf{Video source}} & \multirow{2}{*}{\textbf{Type}} & \multirow{2}{*}{\textbf{Resolution}} & \multirow{2}{*}{\textbf{FPS}} & \multirow{2}{*}{\textbf{Length}} & \multicolumn{2}{l|}{\;\;\;\;\;\;\;\;\;\textbf{Training}}        & \multicolumn{2}{l|}{\;\;\;\;\;\;\;\;\;\textbf{Validation}}   & \multicolumn{2}{l}{\;\;\;\;\;\;\;\;\;\;\textbf{Testing}}      \\
                              &                       &                             &                      &                         & \# Videos      & \# Frames          & \# Videos      & \# Frames       & \# Videos     & \# Frames                          \\ \midrule
Real                          & \;\;-                     & $480-1080$                    &15-30                    & $1-10$s                   & $2,183$                   & $489,334$                 & $397$                     & $87,406$                  & $420$                     & $93,925$                  \\ \midrule

HunyuanVideo \cite{kong2024hunyuanvideo}                  & T2V                   & $624\times832$                     & $24$                   & $5$s                      & $2,183$                   & $281,607$                 & $397$                     & $51,213$                  & $420$                     & $54,180$                  \\
Open-Sora \cite{opensora}                    & T2V                   & $848\times480$                   & $24$                   & $4$s                      & $2,183$                   & $222,666$                 & 397                     & $40,494$                  & $420$                     & $42,840$                  \\
EasyAnimate-T2V \cite{xu2024easyanimate}               & T2V                   & $1008\times576$                    & $16$                   & $3$s                      & $4,366$                   & $213,934$                 & $794$                     & $38,906$                  & $840$                     & $41,160$                  \\
EasyAnimate-I2V \cite{xu2024easyanimate}               & I2V                   & $1008\times576$                    & $16$                   & $3$s                      & $4,366$                   & $213,934$                 & $794$                     & $38,906$                  & $840$                     & $41,160$                  \\

DynamiCrafter \cite{xing2024dynamicrafter}                 & I2V                   & $1024\times576$                    & $8$                    & $2$s                      & $6,549$                   & $104,784$                 & $1,191$                   & $19,056$                  & $1,260$                   & $20,160$                  \\
SVD \cite{blattmann2023stable}                           & I2V                   & $1024\times576$                    & $8$                    & $3$s                      & $6,549$                   & $163,725$                 & $1,191$                   & $29,775$                  & $1,260$                   & $31,500$                  \\

CogVideo-T2V \cite{hong2022cogvideo}                  & T2V                   & $720\times480$                     & $8$                    & $6$s                      & \;\;\;\;-                       & \;\;\;\;-                       & \;\;\;\;-                       & \;\;\;\;-                       & $840$                     & $41,160$                  \\
CogVideo-I2V \cite{hong2022cogvideo}                  & I2V                   & $720\times480$                     & $8$                    & $6$s                      & \;\;\;\;-                       & \;\;\;\;-                       & \;\;\;\;-                       & \;\;\;\;-                       & $840$                     & $41,160$                  \\
Wan2.1 \cite{wang2025wan}                         & T2V                   & $832\times480$                     & $15$                   & $5$s                      & \;\;\;\;-                       & \;\;\;\;-                       & \;\;\;\;-                       & \;\;\;\;-                       & $420$                     & $34,020$                  \\
Luma \cite{Luma}                         & T2V                   & $1280\times720$                    & $24$                   & 5s                      & \;\;\;\;-                       & \;\;\;\;-                       & \;\;\;\;-                       & \;\;\;\;-                       & $420$                     & $50,820$                  \\
Gen3 \cite{Runway-Gen3}                    & I2V                   & $1280\times768$                    & $24$                   & $5$s                      & \;\;\;\;-                       & \;\;\;\;-                       & \;\;\;\;-                       & \;\;\;\;-                       & $420$                     & $52,500$ \\                  
Veo3-T2V \cite{Veo3}                      & T2V                   & $1280\times720$                    & $24$                   & $4$s                      & \;\;\;\;-               & \;\;\;\;-                  & \;\;\;\;-              & \;\;\;\;-                & $420$           & $40,320$           \\
Veo3-I2V \cite{Veo3}                      & I2V                   & $1280\times720$                    & $24$                   & $4$s                      & \;\;\;\;-               & \;\;\;\;-                  & \;\;\;\;-              & \;\;\;\;-                & $420$           & $40,320$           \\
Sora2-T2V \cite{Sora_2}                     & T2V                   & $720\times1280$                    & $30$                   & $4$s                      & \;\;\;\;-               & \;\;\;\;-                  & \;\;\;\;-              & \;\;\;\;-                & $420$           & $50,400$           \\
Sora2-I2V \cite{Sora_2}                     & I2V                   & $720\times1280$                    & $30$                   & $4$s                      & \;\;\;\;-               & \;\;\;\;-                  & \;\;\;\;-              & \;\;\;\;-                & $420$           & $50,400$           \\ \midrule
\textbf{Total}                & \;\;\;\;-                     & \;\;\;\;-                           & \;\;\;\;-                    & \;\;\;\;-                       & \textbf{26,196} & \textbf{1,200,650} & \textbf{4,764} & \textbf{218,350} & \textbf{9660} & \textbf{632,100}        \\ \bottomrule
\end{tabular}
\vspace{-2mm}
\end{table*}

For T2V/I2V videos, specialized detectors have been proposed.~For example, DeMamba \cite{chen2024demamba} uses a structured state space model to capture spatio-temporal inconsistencies across different regions, in order to verify video authenticity.~Chang \emph{et al}.~\cite{chang2024matters} employs
an Ensemble-of-Experts model that integrates appearance, optical flow, and depth information to expose failures of synthetic videos.~ UNITE \cite{kundu2025towards} combines domain-agnostic features with a video transformer and a novel attention-diversity loss, to detect partially manipulated (foreground/background) and fully synthetic videos (T2V/I2V). \rev{Going beyond binary detection, SAGA \cite{kundu2026saga} attributes generated videos to their source at multiple levels, from the generation task to the specific generator, using a video transformer built on vision foundation model features. More recently, Ben Hayun \emph{et al}. \cite{ben2026training} proposed a training-free detector that scores videos according to their spatial and temporal likelihood under statistics of real videos.}

\vspace{1mm}\noindent\textbf{Fake Media Detection Datasets}.~The vast majority of existing fake media detection datasets focus on traditional face-centric deepfakes, including face-swapping, reenactment, synthesis, and editing \cite{rossler2019faceforensics++, jiang2020deeperforensics, dolhansky2020deepfake, wang2020cnn, zhu2023genimage}. Recent benchmarks like DeepfakeBench \cite{yan2023deepfakebench} and DF40 \cite{yan2024df40} aggregate videos from up to 40 distinct deepfake techniques, offering a unified evaluation protocol. While these datasets are useful for face-manipulation detection, it has been shown that they generalize poorly to modern video generation methods, such as T2V/I2V, due to the substantially different forensic traces these exhibit \cite{vahdati2024beyond,kundu2025towards}.

Recently, some works have constructed datasets targeting T2V/I2V videos, as summarized in Table \ref{table:existing_dataset_comparison}. Vahdati \emph{et al}. \cite{vahdati2024beyond} generate a small-scale T2V/I2V dataset, and show that accurate detection of unknown generators can be achieved through few-shot transferability. Chen \emph{et al}. introduce GenVideo \cite{chen2024demamba}, a large-scale dataset containing more than one million fake videos generated by 10 different methods. These videos are used for training, while fake testing videos are sampled from the Evalcrafter benchmark \cite{liu2024evalcrafter}. Chang \emph{et al}. \cite{chang2024matters} create a small-scale dataset and analyze fake videos in terms of appearance, motion, and geometry. Lastly, Ni \emph{et al}. introduce GenVidBench \cite{ni2025genvidbench}, a 100k-level dataset that provides rich semantic labels.

Although these datasets are a first step towards facilitating the detection of T2V/I2V media, they share several limitations. First, as shown in Fig. \ref{fig:distribution_publication_dates_gen}, existing datasets use many outdated generators (as old as May 2022), and none employ prompt enhancement, which has been shown to improve video quality. They also rely on a limited number of prompts to generate fake videos, \emph{e.g.}, GenVideo uses only 5,600 prompts for over a million videos, leading to repetitive content. Moreover, many samples feature cartoon-like or fictional scenes, limiting their real-world deceptiveness risk. The most critical issue, however, is the lack of content correlation between real and fake videos. Existing datasets source real videos from natural video collections \cite{kay2017kinetics,xu2023youku,monfort2021spoken,hosler2019video,yang2024vript,wang2024videofactory} without semantic alignment to fake videos, which may cause detectors to learn superficial scene cues rather than true forensic patterns. Only GenVidBench aligns real and fake videos, but only for the test set, leaving training uncorrelated and limiting reliability.

To address existing dataset limitations, we introduce DecepTIV, a large-scale synthetic video detection dataset with $\sim$~40,000 fake videos generated using 15 of the latest T2V/I2V methods.~To simulate realistic adversarial conditions, we include 15 perturbations that obscure common forensic traces, making the dataset challenging, timely, and relevant to real-world detection. Furthermore, we present a generation pipeline that conditions fake video generation on real video content, ensuring strong content correlation, and extensibility to any T2V/I2V model. Lastly, we introduce \textbf{TuneTIV}, a fake media detector based on a fine-tuned CLIP-ViT backbone with Visual Prompt Tuning \cite{jia2022visual}. TuneTIV achieves SOTA performance on DecepTIV across the majority of experiments.

\section{The DecepTIV Dataset and Benchmark} \label{sec:benchmark_and_dataset}

\begin{figure}[tb]
    \centering
    \includegraphics[width=1.0\linewidth]{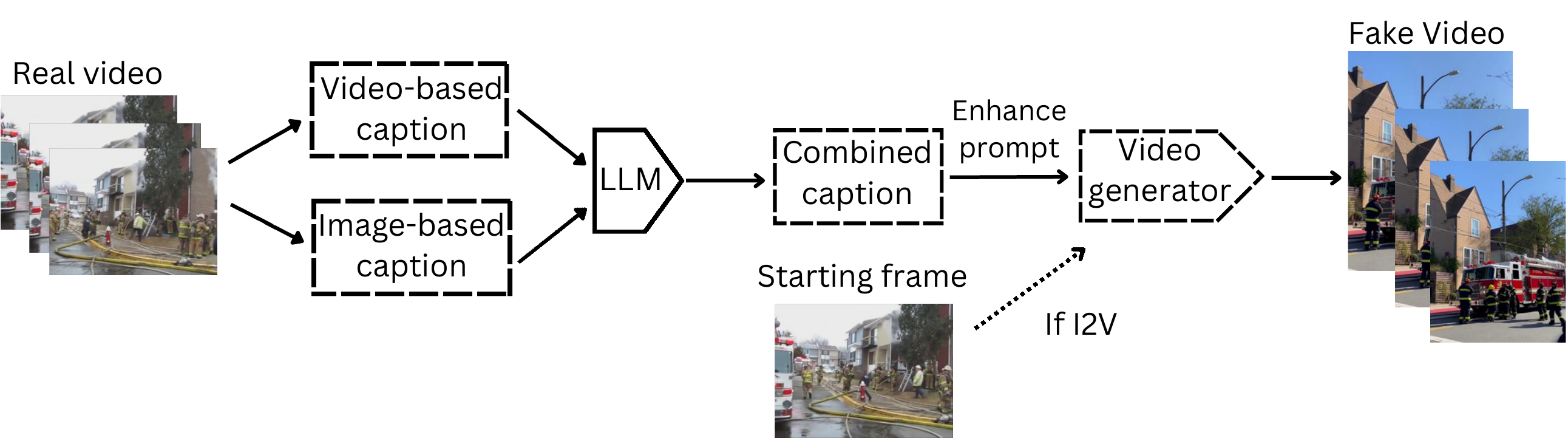}
    \caption{%
    Proposed pipeline for generating fake videos.~Two types of captions are first extracted to describe a real reference video. %
    These captions are then combined and enhanced according to generator-specific instructions and  used to generate a fake video.\vspace{-0.5mm}}%
    \label{fig:fake_video_generation_pipeline}
\end{figure}

\begin{figure*}[t]
    \centering
    \includegraphics[width=0.9\linewidth]{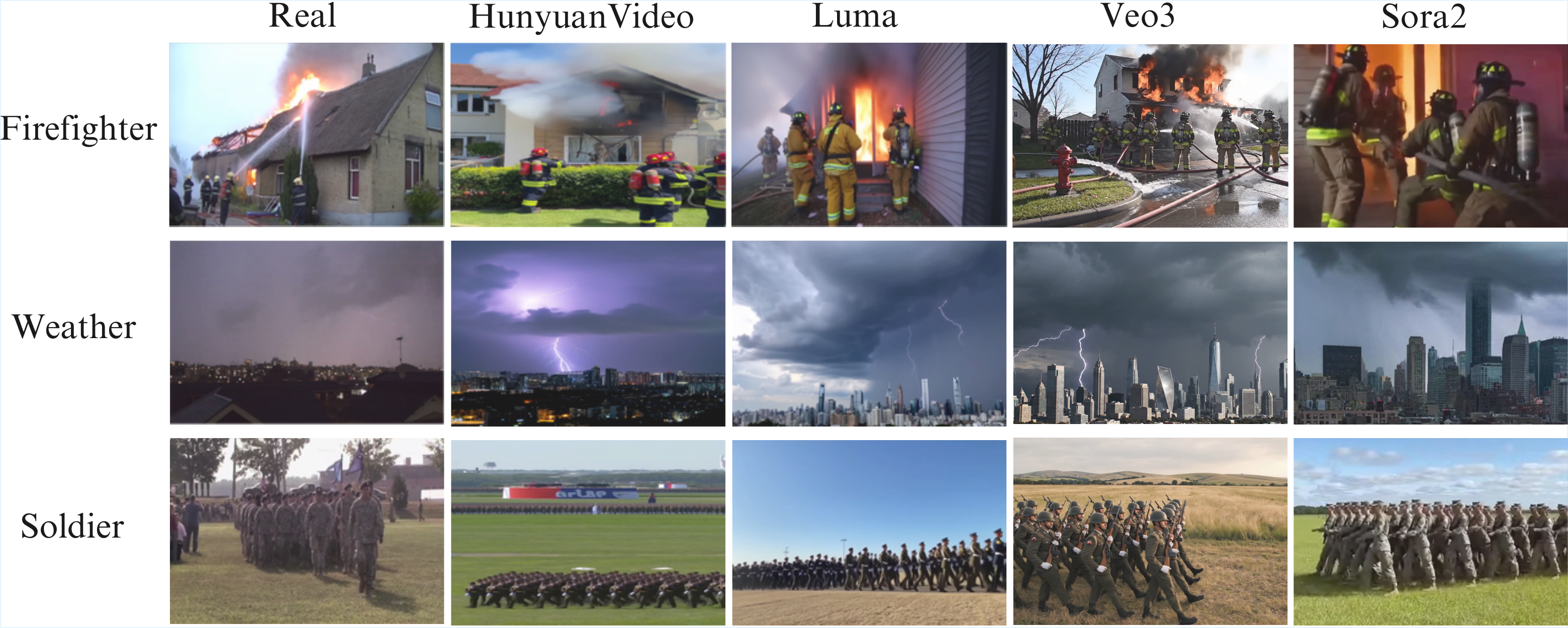}\vspace{-1mm}
    \caption{%
    Example frames of synthetic videos derived from real videos.}\vspace{-3mm}
    \label{fig:deceptiv_examples}
\end{figure*}

Our dataset, DecepTIV, consists of 3,000 real and 40,620 fake videos, which are used for training, validation, and testing. The dataset statistics with the underlying generation methods are summarized in Table \ref{table:table_statistics}. \rev{In addition to the original videos, we provide an encoding-matched version of DecepTIV, in which all real and fake videos are re-encoded with an identical pipeline (libx264, CRF 23), to support evaluation under consistent encoding conditions (see Section \ref{sec:evaluation_and_analysis}).}~To address the challenge of generalizable detection across different generation methods, we employ 15 of the most recent and advanced video generation models. These models are selected based on factors such as their popularity, availability of generation code, and their ranking on the VBench benchmark \cite{huang2024vbench}. 
Specifically, we include the T2V models EasyAnimate-T2V \cite{xu2024easyanimate} (EA-T2V), Open-Sora \cite{opensora} (OpenS) , HunyuanVideo \cite{kong2024hunyuanvideo} (HunV), CogVideo-T2V \cite{hong2022cogvideo} (CogV-T2V), Wan2.1 \cite{wang2025wan}, Luma \cite{Luma} Veo3-T2V \cite{Veo3}, and Sora2-T2V \cite{Sora_2}. The I2V models that we utilize are EasyAnimate-I2V \cite{xu2024easyanimate} (EA-I2V), Stable-Video-Diffusion \cite{blattmann2023stable} (SVD), DynamiCrafter \cite{xing2024dynamicrafter} (DynaC), CogVideo-I2V \cite{hong2022cogvideo} (CogV-I2V), Gen3 \cite{Runway-Gen3}, Veo3-I2V \cite{Veo3} and Sora2-I2V \cite{Sora_2}. Note that Gen3, Luma, Veo3, and Sora2 are closed-source commercial generators that produce videos with high visual fidelity. Especially, Veo3 and Sora2 are two of the most advanced and popular video generators used in social media nowadays.  

~As there is some variation in the number of frames produced by each model, we generate a higher number of videos from models that yield fewer frames, ensuring a relatively balanced distribution of frames across all methods.

\begin{table}[t]
\caption{%
Video quality metrics for \emph{DecepTIV} and baseline datasets.\vspace{-1.5mm}
}
\label{table:video_quality_metrics_all_datasets}
\centering
\resizebox{1.0\columnwidth}{!}{
\begin{threeparttable}
\begin{tabular}{llllll}
\toprule
\textbf{Dataset}         & \textbf{FVD} ($\downarrow$)             & \textbf{Clip Scores} ($\uparrow$)    & \begin{tabular}[c]{@{}l@{}}\textbf{Background}  \\ \textbf{Consistency}\end{tabular} ($\uparrow$) & \begin{tabular}[c]{@{}l@{}}\textbf{Subject} \\ \textbf{Consistency}\end{tabular} ($\uparrow$) & \begin{tabular}[c]{@{}l@{}}\textbf{Motion} \\ \textbf{Smoothness}\end{tabular} ($\uparrow$) \\ \midrule
Vahdati \emph{et al.}\cite{vahdati2024beyond}         & $909.67$          & $\mathbf{36.91}$ & $0.937$                  & $0.928$               & $0.963$             \\
GenVideo$^{\dagger}$ \cite{chen2024demamba}        & $457.94$          & -              & $0.953$                  & $\mathbf{0.958}$      & $0.976$             \\
GenVidBench \cite{ni2025genvidbench}     & $384.82$          & $25.68$          & $0.951$                  & $0.944$               & $0.966$             \\ \midrule
\emph{DecepTIV} (ours) & $\mathbf{140.96}$ & $30.60$          & $\mathbf{0.956}$         & $0.941$               & $\mathbf{0.983}$    \\ \bottomrule 
\end{tabular}
\begin{tablenotes}
\item[$\dagger$] GenVideo has not released the prompts of the generated videos; therefore, Clip Scores cannot be computed.
\end{tablenotes}
\end{threeparttable}}
\vspace{-3mm}
\end{table}

\vspace{1mm}\noindent\textbf{Collection of Real Videos}. 
Our goal is to create fake videos whose content is dependent on real videos. Therefore, we carefully collect a suitable set of real videos. Unlike existing T2V/I2V datasets, which borrow real videos from existing datasets, we instead collect videos directly from YouTube.  Given that T2V/I2V techniques offer significantly greater flexibility in the variety of content that can be generated, we select real videos that not only feature people’s faces but also depict people performing actions (\emph{e.g.} a firefighter putting out a fire) or general scenes (\emph{e.g.} a storm raging over a house).  To ensure relevance for real-world synthetic video detection, we prioritize videos covering ``sensitive'' topics where misinformation could pose a risk. Specifically, using the YouTube-8M benchmark \cite{abu2016youtube}, we extract videos categorized under {\emph{firefighter}, \emph{weather}, and \emph{soldier}.} \rev{Besides their relevance to misinformation, the selected categories span distinct visual and physical characteristics that challenge generative models in different ways: soldier scenes contain complex human dynamics and crowds, firefighter scenes contain volumetric and semi-transparent regions such as smoke and fire, and weather scenes contain fluid dynamics and high-frequency textures.} The distribution across categories is approximately balanced, with 813 videos for firefighter, 1,100 for weather, and 1,087 for soldier. \rev{Since all YouTube-8M videos were uploaded before June 2018, they predate the emergence of photorealistic T2V and I2V generation and therefore contain no content produced by such generators.} Similar to \cite{blattmann2023stable,kong2024hunyuanvideo}, after collecting the initial set of real videos, we utilize PySceneDetect \cite{pyscenedetect} to split them into uninterrupted single-shot video clips of up to 10 seconds. \rev{The real videos were downloaded at the highest available resolution, discarding videos below 480p, and re-encoded with libx264 (CRF 22) during clip extraction. The codec, container, quality setting and resolution of all real and fake videos are reported in Table~\ref{table:video_properties} (Appendix~\ref{sec:generator_details}).} We then apply the text-detector CRAFT \cite{baek2019CRAFT} to identify and discard clips that contain visible text, in order to maintain consistency with fake videos, since T2V models typically do not generate videos with text. To further refine the dataset, we compute the optical flow of each video using OpenCV \cite{OpenCV}, \rev{on frames resized to a short side of 240 pixels, and discard clips at both extremes of the motion distribution. Clips with very low optical flow mostly correspond to near-static content, such as still images, slideshows or title screens, which would pair real videos without motion with fake videos containing motion. Clips with very high optical flow mostly correspond to undetected scene transitions, rapid camera shake or edited montages, whose content cannot be reproduced faithfully from a single prompt. The retained clips have a mean optical-flow magnitude between 0.02 and 1.82 pixels per frame. Finally, every retained clip was manually reviewed to ensure that it contains sufficient, coherent motion, is of sufficient visual quality, and consists of camera-captured footage, discarding animations, computer-generated imagery and video game footage.}

\begin{figure*}[t]
    \centering
    \subfloat[Objects distribution]{
        \includegraphics[width=0.27\linewidth]{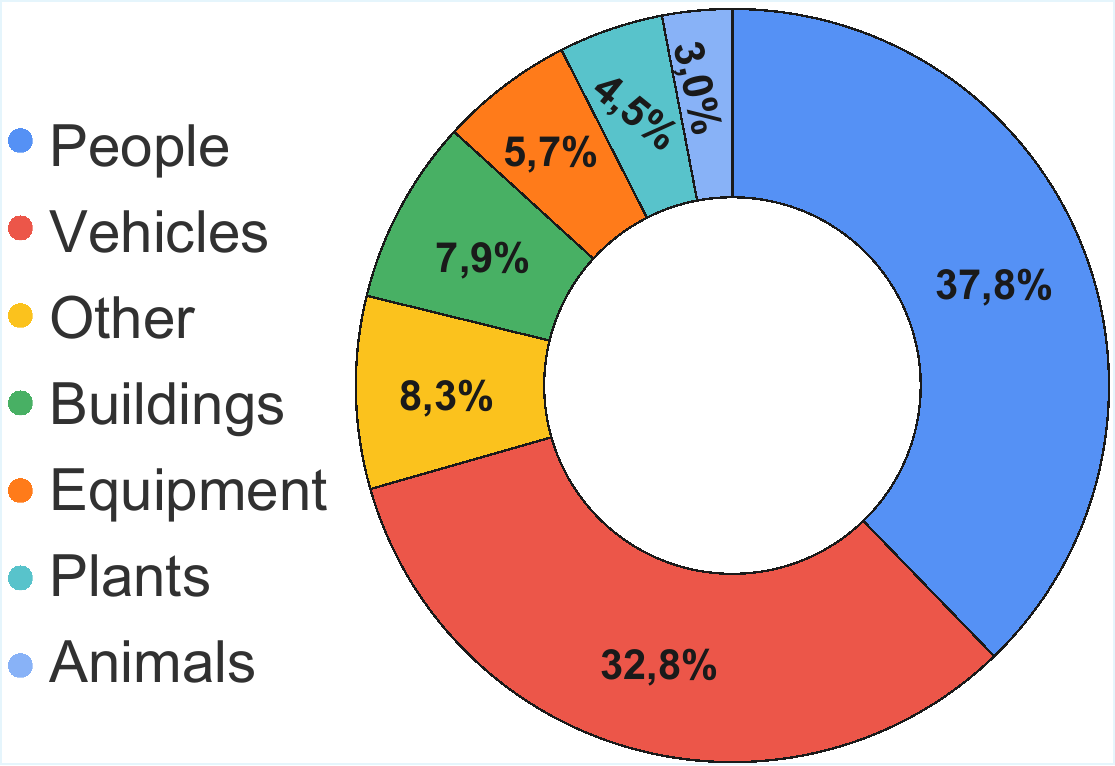}
        \label{fig:objects_dist}
    }
    \hfill
    \subfloat[Actions \& events distribution]{
        \includegraphics[width=0.33\linewidth]{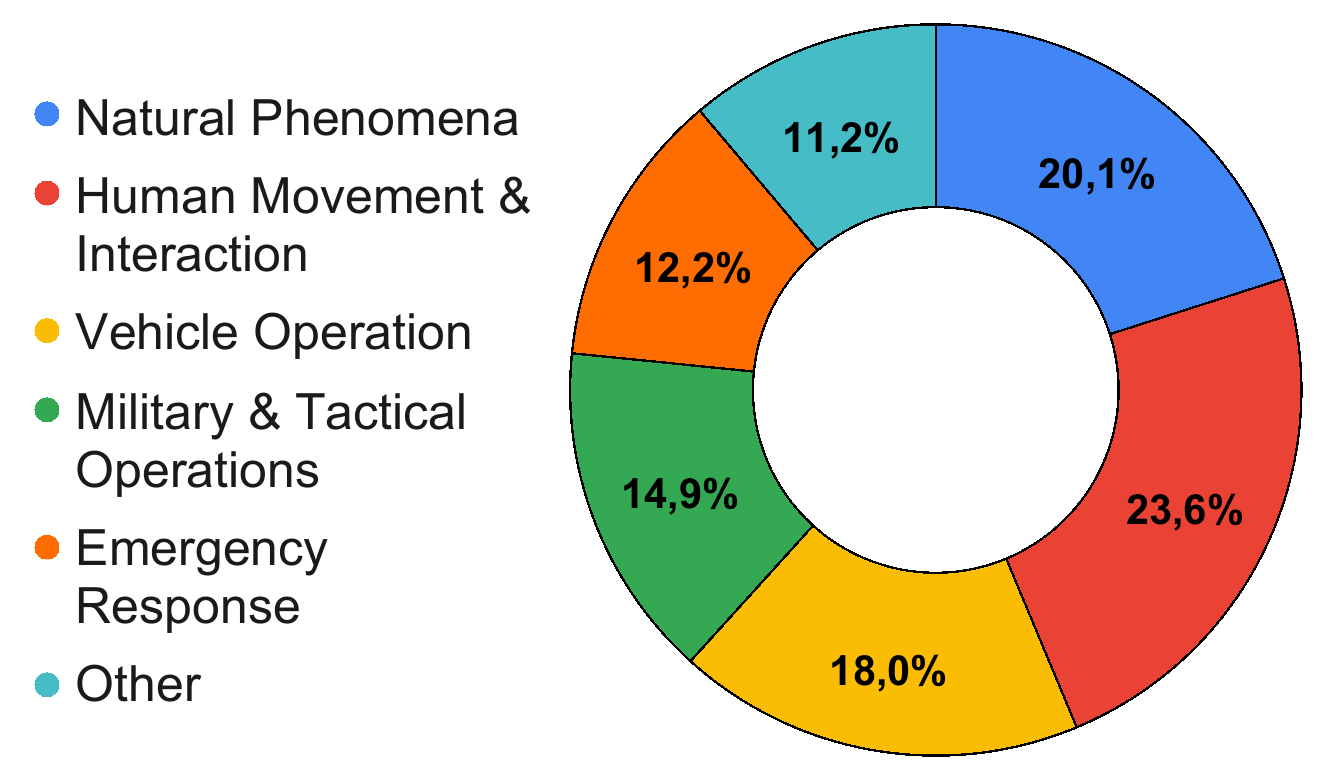}
        \label{fig:actions_dist}
    }
    \hfill
    \subfloat[Locations distribution]{
        \includegraphics[width=0.33\linewidth]{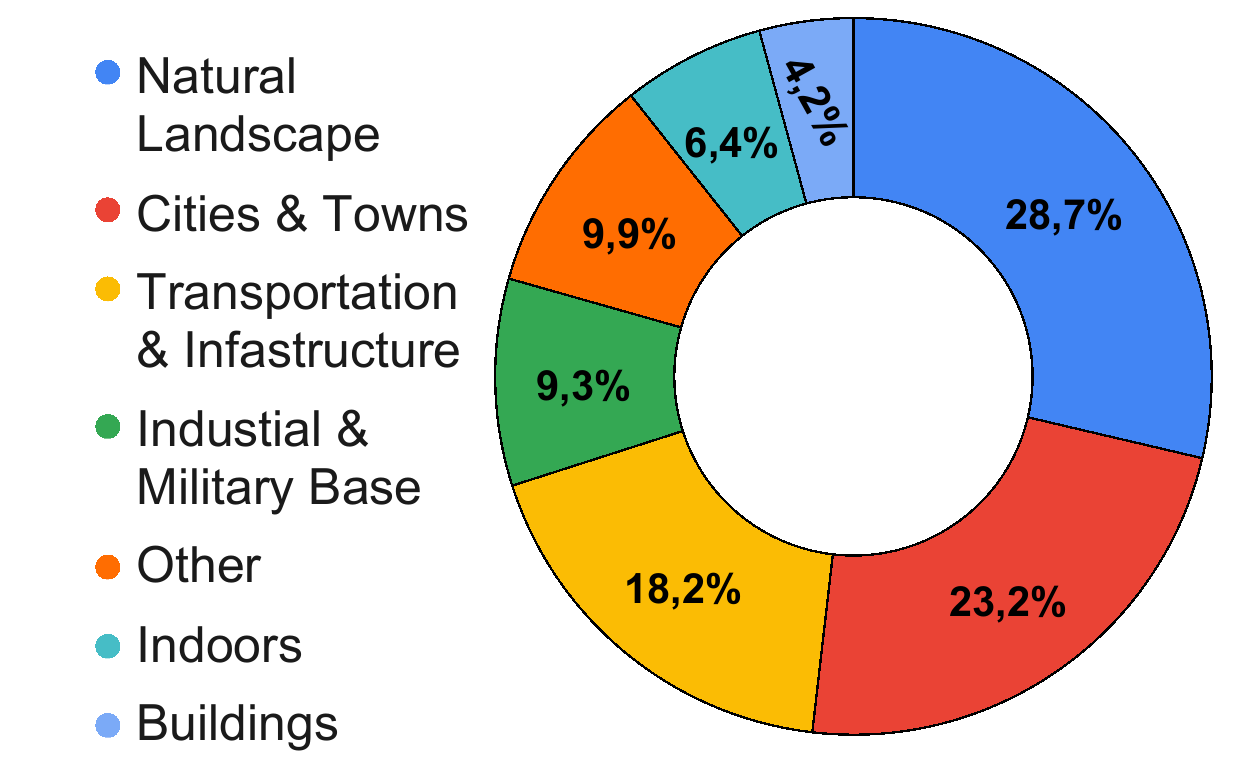}
        \label{fig:locations_dist}
    }
    \caption{Distribution of objects, actions, and locations in DecepTIV.}
    \label{fig:dataset_statistics}
\end{figure*}

\vspace{0.5mm}\noindent\textbf{Generation Pipeline for Fake Videos}. To generate synthetic videos that remain semantically aligned with real reference clips, we design a modular pipeline that conditions T2V and I2V generation on real video content, as illustrated in Fig. \ref{fig:fake_video_generation_pipeline}. Given a real reference video, we first use ExpansioNet-v2 \cite{hu2023exploiting} to extract an image-based caption from the middle frame, and VideoBLIP \cite{VideoBLIP} to obtain a video-based caption for the entire clip. %
These captions are combined using GPT-4o \cite{gpt4o} to produce a single, enriched prompt. \rev{We caption the middle frame, as it lies at the temporal centre of the clip and is therefore never more than half the clip duration away from any other frame. To verify that it provides a representative description of the clip, we captioned frames at $0\%$, $25\%$, $50\%$, $75\%$ and $100\%$ of all real clips and measured how well each caption describes the entire clip, as the average CLIP similarity between the caption and 16 frames sampled uniformly across the clip. The middle-frame caption describes the clip significantly better than the captions of the first and last frames ($p < 0.001$ and $p = 0.019$, respectively; two-sided Wilcoxon signed-rank test with Holm correction), and performs on par with those of the $25\%$ and $75\%$ frames ($p = 0.94$ and $p = 0.54$). This image-based caption complements the video-based caption: the latter describes the actions and dynamics of the clip but provides only a coarse description of its appearance, whereas the former provides a detailed description of the objects, their attributes and the scene.} Before feeding this prompt into the video generation model, we %
leverage GPT-4o to refine it by following the prompt enhancement guidelines provided by the developers of each generative model. %
Note that SVD is the only video generation model that creates videos using just a starting frame without any additional prompt guidance. For the I2V models, we extract the first, middle, and intermediate frames from real videos and use these as the starting scene for generating the fake videos. For most open-source methods, we generate the videos using the code provided on GitHub, except for CogV-T2V, CogV-I2V, SVD, and Wan2.1, for which we use their implementations from the Diffusers library \cite{Diffusers}. Furthermore, for the commercial models, Gen3, Luma, Veo3, and Sora2, we generate fake videos via their respective Python API libraries \cite{Runway_API, Luma_API,Veo3_API, Sora2_API}. Fig.~\ref{fig:deceptiv_examples} shows some example frames of synthetic videos generated using this pipeline. The strong content alignment between real and fake videos is visually evident, demonstrating the pipeline’s effectiveness in preserving semantic correlation. This minimizes the risk of detectors making decisions based on semantics, encouraging them to focus on  subtle artifacts of the AI-generated videos. Overall, our generation pipeline is modular and adaptable, making it suitable for integration with any current or future I2V/T2V model.

\vspace{1mm}\noindent\textbf{Video Quality in DecepTIV.} Fig.~\ref{fig:comparison_of_video_samples} provides a qualit\-ative comparison between synthetic video frames in our dataset and frames from the existing datasets of  Vahdati \emph{et al}.~\cite{vahdati2024beyond}, GenVideo~\cite{chen2024demamba}, and GenVidBench~\cite{ni2025genvidbench} (videos from the dataset of Chang \emph{et al.}~\cite{chang2024matters} are not shown, as the dataset is not publicly available). Notably, the latter datasets contain cartoonish characters in unrealistic scenes (\emph{e.g.} ``a dinosaur in a car'') and landscape videos tend to have low visual fidelity, resembling paintings rather than real-world footage.
Additionally, fake videos produced by commercial models include visible watermarks, which may be trivially exploited by detectors, thereby biasing detection performance. In contrast, the fake videos in DecepTIV depict realistic, high-quality scenes with rich content \rev{and contain no visible watermarks, as all commercial videos were generated with paid API access. We further verified that the open-source generators, which provide all training videos, do not embed any type of watermark in their outputs. Although some commercial providers may embed invisible watermarks, all commercial generators are used exclusively for testing, so detectors cannot learn to exploit them.}

To quantitatively evaluate the quality and real-world suitability of DecepTIV against competing datasets, we compute standard video quality metrics, including Fréchet Video Distance (FVD) \cite{unterthiner2018towards} and CLIP-Score \cite{radford2021learning}. We further investigate the quality of the generated videos by calculating three disentangled metrics proposed in the VBench benchmark for video generative models \cite{huang2024vbench}. Specifically, we evaluate \textbf{(1)} Background Consistency, which measures the temporal consistency of the background scenes by calculating CLIP \cite{radford2021learning} feature similarity across frames; \textbf{(2)} Subject Consistency, which measures how consistent the appearance of an object is throughout the video, by calculating DINO \cite{caron2021emerging} feature similarity across frames; and \textbf{(3)} Motion Smoothness, which measures the smoothness of ``movement and motion'' by utilizing the motion priors in the video frame interpolation model \cite{li2023amt}. The above metrics are presented in Table \ref{table:video_quality_metrics_all_datasets}. We observe that  DecepTIV achieves by far the lowest FVD among all datasets, indicating a close alignment between the distributions of real and fake videos, a crucial property for enabling detectors to capture subtle pattern differences between authentic and synthetic samples. In terms of CLIP-Score, DecepTIV is only surpassed by the dataset of Vahdati \emph{et al}., which we attribute to the greater difficulty of aligning textual descriptions with complex, realistic scenes compared to simpler, cartoon-like ones. Lastly, DecepTIV attains the highest scores in terms of Background Consistency and Motion Smoothness, demonstrating a high level of temporal coherence of background scenes and smoothness of movements within videos. For Subject Consistency, DecepTIV ranks third, just below GenVidBench \cite{ni2025genvidbench}, likely because the scenes in DecepTIV are considerably more complex and realistic, often featuring multiple subjects and dynamic interactions. These factors, while enhancing realism, inherently introduce more intra-frame variability than the simpler and more homogeneous scenes seen in other datasets, slightly lowering the Subject Consistency score. These comparisons highlight that 
DecepTIV is a more suitable and relevant dataset for real-world synthetic video detection. 

Although the videos in our dataset lie in three high-sensitivity domains: Firefighter, Soldier, and Weather, the internal distribution of objects, actions and events, and locations reveals a high degree of semantic diversity. To demonstrate this, we leverage GPT-4o \cite{gpt4o} to categorize the input prompts into predefined categories in terms of these three dimensions (as shown in Fig. \ref{fig:dataset_statistics}). In terms of objects, the significant presence of `People' ($37.8\%$) and `Vehicles' ($32.8\%$) ensures the dataset is highly relevant for evaluating high-sensitivity forensic scenarios, such as the synthesis of human movement and rigid-body vehicular motion. However, the inclusion of `Buildings', `Plants', `Equipment', and `Animals' also makes it suitable for assessing general-scene coherence and environmental rendering. Regarding actions and events, the distribution is remarkably balanced. This balance demonstrates that DecepTIV captures both specialized forensic phenomena, including `Military $\&$ Tactical Operations' ($14.9\%$) and `Emergency Response' ($12.2\%$), and general-purpose temporal dynamics, such as `Human Movement $\&$ Interaction' ($23.6\%$) and `Natural Phenomena' ($20.1\%$). Lastly, the location distribution, dominated by `Natural Landscapes' ($28.7\%$), `Cities $\&$ Towns' ($23.2\%$) and `Transportation $\&$ Infrastructure' ($18.2\%$), proves that our dataset situates foreground actions and objects within complex, realistic environments.

\vspace{0.5mm}\noindent\textbf{Benchmark Details}.~In addition to the DecepTIV dataset, we also introduce a benchmark and propose evaluation protocols to test for different aspects of modern synthetic-content detectors. The proposed evaluation protocol is designed to replicate four common real-world detection scenarios: (1) in-generator, (2) cross-generator, (3) perturbed video, and (4) cross-dataset evaluations. The DecepTIV dataset contains videos generated by 15 different T2V and I2V generation models. For benchmarking, we partition these generators into a training set containing six generators and a disjoint test set containing the remaining nine generators (the exact splits are shown in Table~\ref{table:table_statistics}). Detectors are trained exclusively on videos generated by the training generators, while videos from the test generators are reserved for evaluation.

Below, we describe the four evaluation protocols used in our benchmark: 

\begin{enumerate}
    \item \textbf{In-Generator Protocol}: The in-generator evaluation simulates an idealized scenario where the generative model used to create synthetic videos is known. For each generator in the training set, detectors are trained only on videos produced by that generator and evaluated on videos from the same generator. No other generators are used during training. This experiment measures the upper-bound performance of detection methods when the generator distribution seen during training matches that of the test data.
    \item \textbf{Cross-Generator Evaluation}: This protocol assesses the generalization capabilities of a detector, as in real-world detection scenarios, the source of synthetic videos is rarely known. To simulate this realistic setting, detectors are trained either on videos from \textbf{a single generator} or \textbf{jointly on videos from all six training generators}. They are then evaluated on videos generated by the unseen generators.
    \item \textbf{Perturbed Video Protocol}: This setting focuses on assessing detector robustness under adversarial conditions. \rev{Following established robustness benchmarks \cite{jiang2020deeperforensics,ImagenetC}, the perturbations cover a range of degradations from mild to severe, to stress-test the detectors.} AI-generated videos are rarely shared in their original form. Before being posted online, they often undergo a variety of post-processing operations, either due to platform constraints (\emph{e.g.}, compression) or as deliberate attempts to conceal generation traces (\emph{e.g.}, blurring or added overlays). Such perturbations can obscure important forensic cues, making detection substantially more difficult. To simulate this realistic and adversarial scenario, we consider 15 types of perturbations applied at randomly chosen levels. For clarity of presentation, we group the perturbations into three categories according to the type of effect they introduce on videos: \textbf{(1)} Augmentations: Gaussian blurring, Gaussian noise, changes in contrast, brightness and saturation, JPEG compression, video compression, resolution change and image rotation; \textbf{(2)} Distractors: random text, logos, shape overlays, and small occluding blocks; \textbf{(3)} Temporal tamperings: frame rate change and random frame drop, which disrupt the temporal coherence of videos. For each video in the base testing set, a \textbf{single} perturbation is randomly applied from the 15 available options. The resulting perturbed dataset is provided in a separate folder from the base dataset and enables evaluation of detector performance across a wide range of realistic perturbations. Note that in this protocol, detectors are trained on \textbf{clean videos from the six training generators}, while evaluation is performed on \textbf{perturbed videos generated by the nine unseen testing generators}.  The range of perturbation parameters, as well as visual examples and explanations of each perturbation, are provided in Appendix~\ref{sec:perturbation_details}.
    \item \textbf{Cross-Dataset Protocol}: Lastly, the cross-dataset setting investigates whether detectors trained solely on DecepTIV can generalize to synthetic videos from external datasets. This evaluation is particularly relevant given the growing diversity of video generation models and their ability to produce content across different domains. Specifically, detectors trained on DecepTIV are evaluated on the external datasets of Vahdati \emph{et al}.~\cite{vahdati2024beyond}, GenVideo~\cite{chen2024demamba}, and GenVidBench~\cite{ni2025genvidbench}. We additionally perform the \textbf{reverse} experiment, where detectors are trained on these external datasets and evaluated on DecepTIV. In-depth details of these cross-dataset experiments are given in Appendix~\ref{sec:cross_dataset_experiment}.
\end{enumerate}

To score performance, our evaluation protocol uses the following metrics: class-wise accuracy (ACC), F1-score, area under the ROC curve (AUC), as well as plotting Precision-Recall (PR) curves. We also advocate using the Equal Error Rate (EER) and Average Precision (AP), which, for our study, are provided as additional metrics in Appendix~\ref{sec:additional_evaluations}. Note that for all threshold-dependent evaluation metrics, predictions are binarized using a threshold of $0.5$. 

Overall, our evaluation protocol addresses key aspects of real-world fake video detection,  including performance on known generators, cross-generator and cross-dataset generalization, and robustness to post-processing,  providing a rigorous and exhaustive framework for evaluating detector performance. We note that a reference implementation of the evaluation protocols is distributed with the dataset, which allows for easy reproducibility of all aspects of the evaluations presented later in the experimental section. %

\section{TuneTIV} \label{sec:tunetiv_detector}

To establish a reference point for comparisons, we introduce a strong baseline detector for the DecepTIV dataset and benchmark. This baseline, termed TuneTIV, builds on a CLIP-ViT backbone fine-tuned via Visual Prompt Tuning, enabling robust adaptation to diverse T2V/I2V generation artifacts.

\begin{figure}[t]
    \centering
    \includegraphics[width=1.0\columnwidth]{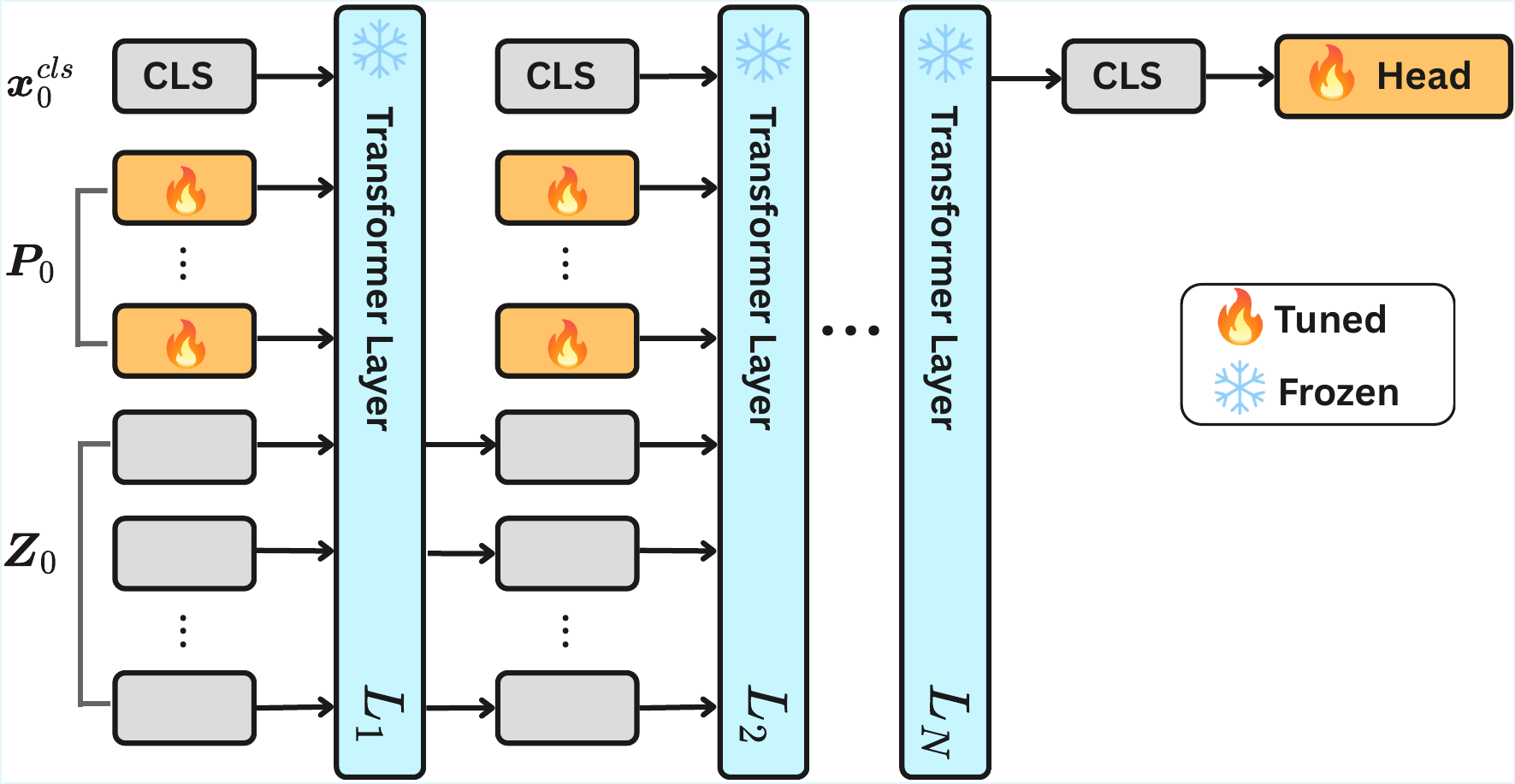}\vspace{-1mm}
    \caption{%
    Overview of Visual Prompt Tuning used in TuneTIV.}
    \label{fig:clip_VPT_diagram}\vspace{-3mm}
\end{figure}

\begin{figure*}
    \centering
    \includegraphics[width=1.0\linewidth]{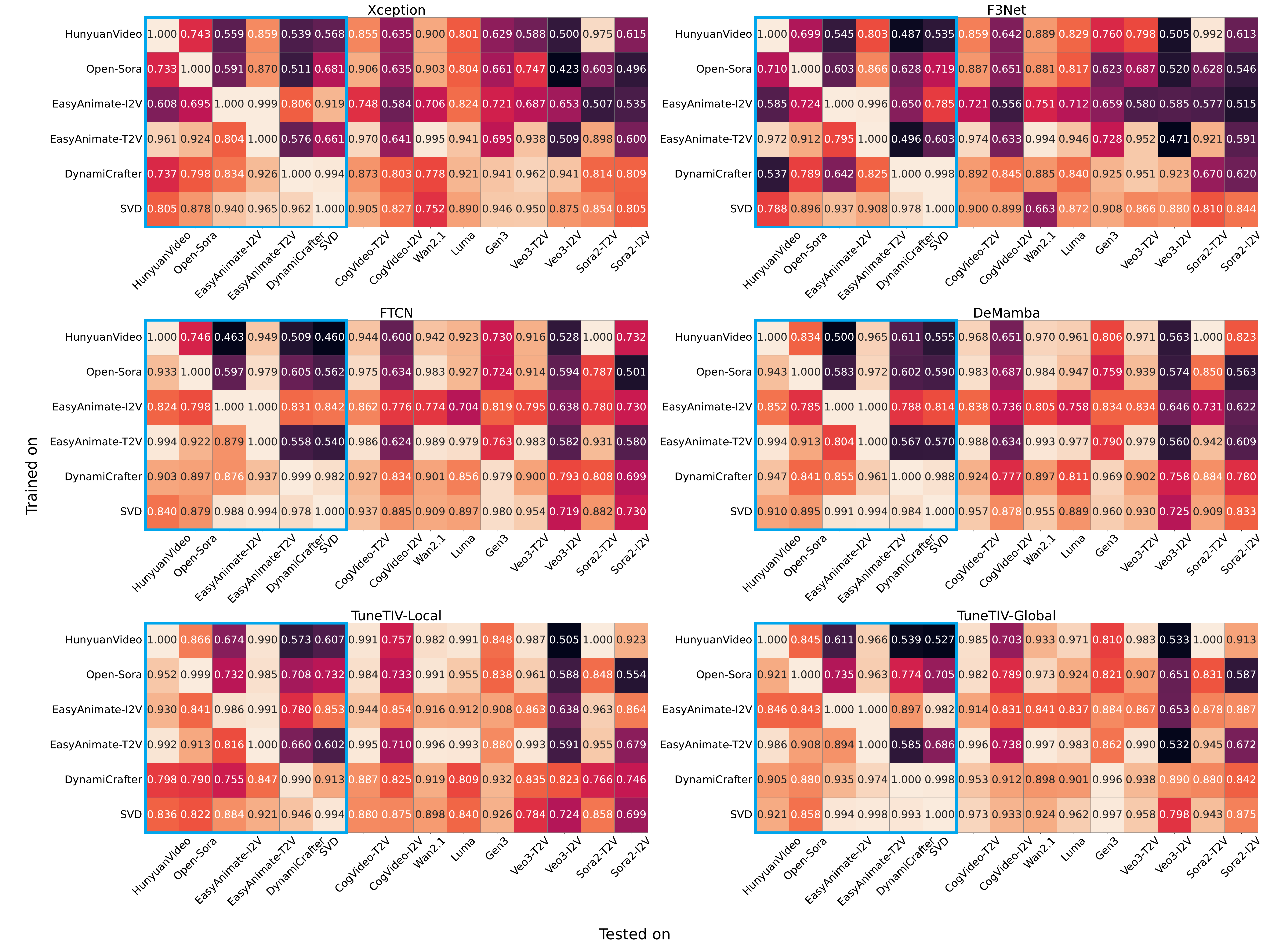}
    \caption{In and Cross-generator evaluation performance (in terms of AUC) of $6$ detectors, visualized as heatmaps. In these experiments, detectors are trained on videos from a single generative model. Rows denote the generators used for training, while columns denote the generators used for testing. \rev{The blue box highlights the $6\times6$ matrix of the training generators.}}
    \label{fig:heatmap_auc}
\end{figure*}

\begin{table*}[t]
\caption{Performance of detectors under the cross-generator scenario, where detectors are trained on videos from all generators in the training set. The Avg. columns denote the average of the AUC, F1 scores, and fake class accuracies.\vspace{-1.5mm}}
\label{table:cross_generator_evaluation}
\centering
\resizebox{1.0\linewidth}{!}{
\begin{threeparttable}
\renewcommand{\arraystretch}{1.00}
\begin{tabular}{llllllllllllll|l}
\toprule
\textbf{Model}                             & \textbf{Architecture}                                                                    & \textbf{Type}                       & \textbf{Metric}               & \textbf{CogV-T2V}               & \textbf{CogV-I2V}               & \textbf{Wan2.1}                 & \textbf{Luma}                   & \textbf{Gen3}                   & \textbf{Veo3-T2V}          & \textbf{Veo3-I2V}          & \textbf{Sora2-T2V}          & \textbf{Sora2-I2V}         & \textbf{Avg.}               & \textbf{Real}               \\ \midrule
\multirow{3}{*}{EfficientNet-B4 \cite{tan2019efficientnet}}  & \multirow{3}{*}{CNN} & \multirow{3}{*}{Image} & AUC & $0.972$ & $0.858$ & $0.988$ & $0.855$ & $0.885$ & $0.858$ & $0.717$ & $0.978$ & $0.903$ & $0.890$ & - \\
 & & & F1 & $0.793$ & $0.187$ & $0.929$ & $0.256$ & $0.236$ & $0.299$ & $0.082$ & $0.814$ & $0.302$ & $0.433$ & - \\
 & & & ACC & $0.661$ & $0.104$ & $0.876$ & $0.154$ & $0.122$ & $0.185$ & $0.043$ & $0.694$ & $0.180$ & $0.335$ & $\mathbf{0.989}$ \\ \midrule
\multirow{3}{*}{MesoInception4 \cite{afchar2018mesonet}} & \multirow{3}{*}{CNN} & \multirow{3}{*}{Image} & AUC & $0.835$ & $0.572$ & $0.928$ & $0.757$ & $0.547$ & $0.612$ & $0.612$ & $0.725$ & $0.522$ & $0.679$ & - \\
 & & & F1 & $0.852$ & $0.621$ & $0.806$ & $0.733$ & $0.534$ & $0.607$ & $0.605$ & $0.714$ & $0.491$ & $0.663$ & - \\
 & & & ACC & $0.915$ & $0.555$ & $0.984$ & $0.844$ & $0.536$ & $0.634$ & $0.634$ & $0.809$ & $0.479$ & $0.710$ & $0.543$ \\ \midrule
\multirow{3}{*}{Xception \cite{rossler2019faceforensics++}} & \multirow{3}{*}{CNN} & \multirow{3}{*}{Image} & AUC & $0.980$ & $0.911$ & $0.983$ & $0.968$ & $0.979$ & $0.988$ & $0.946$ & $0.973$ & $0.899$ & $0.959$ & - \\
 & & & F1 & $0.892$ & $0.548$ & $0.922$ & $0.839$ & $0.900$ & $0.944$ & $0.790$ & $0.881$ & $0.527$ & $0.805$ & - \\
 & & & ACC & $0.814$ & $0.382$ & $0.874$ & $0.739$ & $0.837$ & $0.914$ & $0.667$ & $0.804$ & $0.366$ & $0.711$ & $0.978$ \\ \midrule
\multirow{3}{*}{SwinT \cite{liu2021swin}} & \multirow{3}{*}{\begin{tabular}[c]{@{}l@{}}Swin\\ Transformer\end{tabular}} & \multirow{3}{*}{Image} & AUC & $0.957$ & $0.767$ & $0.983$ & $0.891$ & $0.779$ & $0.903$ & $0.750$ & $0.935$ & $0.861$ & $0.869$ & - \\
 & & & F1 & $0.847$ & $0.270$ & $0.935$ & $0.589$ & $0.260$ & $0.667$ & $0.322$ & $0.777$ & $0.514$ & $0.576$ & - \\
 & & & ACC & $0.747$ & $0.159$ & $0.906$ & $0.431$ & $0.155$ & $0.516$ & $0.198$ & $0.656$ & $0.357$ & $0.458$ & $0.968$ \\ \midrule
\multirow{3}{*}{UniversalFD \cite{ojha2023towards}} & \multirow{3}{*}{CLIP-ViT} & \multirow{3}{*}{Image} & AUC & $0.976$ & $0.857$ & $0.984$ & $0.990$ & $0.943$ & $0.975$ & $0.753$ & $0.987$ & $0.779$ & $0.916$ & - \\
 & & & F1 & $0.941$ & $0.787$ & $0.916$ & $0.921$ & $0.877$ & $0.914$ & $0.623$ & $0.924$ & $0.629$ & $0.837$ & - \\
 & & & ACC & $0.921$ & $0.751$ & $0.911$ & $0.917$ & $0.876$ & $0.910$ & $0.688$ & $0.919$ & $0.694$ & $\mathbf{0.843}$ & $0.858$ \\ \midrule
\multirow{3}{*}{F3Net \cite{qian2020thinking}} & \multirow{3}{*}{CNN} & \multirow{3}{*}{Frequency} & AUC & $0.975$ & $0.921$ & $0.973$ & $0.957$ & $0.952$ & $0.969$ & $0.931$ & $0.979$ & $0.902$ & $0.951$ & - \\
 & & & F1 & $0.939$ & $0.744$ & $0.919$ & $0.870$ & $0.861$ & $0.914$ & $0.819$ & $0.933$ & $0.697$ & $\mathbf{0.855}$ & - \\
 & & & ACC & $0.908$ & $0.609$ & $0.895$ & $0.811$ & $0.798$ & $0.887$ & $0.732$ & $0.922$ & $0.565$ & $0.792$ & $0.946$ \\ \midrule
\multirow{3}{*}{SPSL \cite{liu2021spatial}} & \multirow{3}{*}{CNN} & \multirow{3}{*}{Frequency} & AUC & $0.959$ & $0.888$ & $0.966$ & $0.938$ & $0.951$ & $0.953$ & $0.909$ & $0.973$ & $0.946$ & $0.943$ & - \\
 & & & F1 & $0.921$ & $0.574$ & $0.936$ & $0.806$ & $0.895$ & $0.878$ & $0.725$ & $0.962$ & $0.864$ & $0.840$ & - \\
 & & & ACC & $0.866$ & $0.409$ & $0.906$ & $0.695$ & $0.834$ & $0.806$ & $0.585$ & $0.954$ & $0.784$ & $0.760$ & $0.970$ \\ \midrule
\multirow{2}{*}{AEROBLADE$^{\dagger}$ \cite{ricker2024aeroblade}} & \multirow{2}{*}{Diffusion} & \multirow{2}{*}{AD} & \multirow{2}{*}{AUC} & \multirow{2}{*}{$0.426$} & \multirow{2}{*}{$0.404$} & \multirow{2}{*}{$0.461$} & \multirow{2}{*}{$0.592$} & \multirow{2}{*}{$0.533$} & \multirow{2}{*}{$0.451$} & \multirow{2}{*}{$0.466$} & \multirow{2}{*}{$0.491$} & \multirow{2}{*}{$0.501$} & \multirow{2}{*}{$0.481$} & \multirow{2}{*}{-} \\
 & & & & & & & & & & & & & & \\ \midrule
\multirow{2}{*}{\rev{STALL$^{\dagger}$ \cite{ben2026training}}} & \multirow{2}{*}{\rev{DINOv3 ViT}} & \multirow{2}{*}{\rev{AD}} & \multirow{2}{*}{\rev{AUC}} & \multirow{2}{*}{\rev{$0.783$}} & \multirow{2}{*}{\rev{$0.479$}} & \multirow{2}{*}{\rev{$0.702$}} & \multirow{2}{*}{\rev{$0.763$}} & \multirow{2}{*}{\rev{$0.543$}} & \multirow{2}{*}{\rev{$0.740$}} & \multirow{2}{*}{\rev{$0.498$}} & \multirow{2}{*}{\rev{$0.725$}} & \multirow{2}{*}{\rev{$0.546$}} & \multirow{2}{*}{\rev{$0.642$}} & \multirow{2}{*}{\rev{-}} \\
 & & & & & & & & & & & & & & \\ \midrule
\multirow{3}{*}{FTCN \cite{zheng2021exploring}} & \multirow{3}{*}{\begin{tabular}[c]{@{}l@{}}Temporal\\ Transformer\end{tabular}} & \multirow{3}{*}{Video} & AUC & $0.997$ & $0.965$ & $0.971$ & $0.910$ & $0.988$ & $0.952$ & $0.812$ & $0.991$ & $0.932$ & $0.946$ & - \\
 & & & F1 & $0.982$ & $0.821$ & $0.851$ & $0.545$ & $0.933$ & $0.717$ & $0.499$ & $0.943$ & $0.555$ & $0.761$ & - \\
 & & & ACC & $0.980$ & $0.707$ & $0.764$ & $0.387$ & $0.903$ & $0.576$ & $0.343$ & $0.919$ & $0.397$ & $0.664$ & $0.969$ \\ \midrule
\multirow{3}{*}{TALL \cite{xu2023tall}} & \multirow{3}{*}{\begin{tabular}[c]{@{}l@{}}Swin\\ Transformer\end{tabular}} & \multirow{3}{*}{Video} & AUC & \rev{$0.945$} & \rev{$0.873$} & \rev{$0.962$} & \rev{$0.927$} & \rev{$0.916$} & \rev{$0.825$} & \rev{$0.878$} & \rev{$0.894$} & \rev{$0.785$} & \rev{$0.889$} & - \\
 & & & F1 & \rev{$0.916$} & \rev{$0.858$} & \rev{$0.878$} & \rev{$0.850$} & \rev{$0.836$} & \rev{$0.744$} & \rev{$0.797$} & \rev{$0.826$} & \rev{$0.676$} & \rev{$0.820$} & - \\
 & & & ACC & \rev{$0.940$} & \rev{$0.836$} & \rev{$0.960$} & \rev{$0.907$} & \rev{$0.888$} & \rev{$0.726$} & \rev{$0.813$} & \rev{$0.862$} & \rev{$0.631$} & \rev{$0.840$} & \rev{$0.774$} \\ \midrule
\multirow{3}{*}{UNITE \cite{kundu2025towards}} & \multirow{3}{*}{\begin{tabular}[c]{@{}l@{}}Video\\ Transformer\end{tabular}} & \multirow{3}{*}{Video} & AUC & $0.895$ & $0.746$ & $0.912$ & $0.850$ & $0.758$ & $0.782$ & $0.755$ & $0.899$ & $0.637$ & $0.804$ & - \\
 & & & F1 & $0.872$ & $0.707$ & $0.840$ & $0.778$ & $0.671$ & $0.695$ & $0.671$ & $0.810$ & $0.511$ & $0.728$ & - \\
 & & & ACC & $0.887$ & $0.627$ & $0.938$ & $0.826$ & $0.660$ & $0.690$ & $0.655$ & $0.881$ & $0.448$ & $0.735$ & $0.705$ \\ \midrule
\multirow{3}{*}{DeMamba \cite{chen2024demamba}} & \multirow{3}{*}{Mamba} & \multirow{3}{*}{Video} & AUC & $0.992$ & $0.931$ & $0.994$ & $0.870$ & $0.987$ & $0.896$ & $0.694$ & $0.993$ & $0.956$ & $0.924$ & - \\
 & & & F1 & $0.977$ & $0.749$ & $0.969$ & $0.536$ & $0.950$ & $0.590$ & $0.379$ & $0.967$ & $0.794$ & $0.768$ & - \\
 & & & ACC & $0.973$ & $0.610$ & $0.974$ & $0.379$ & $0.938$ & $0.433$ & $0.242$ & $0.969$ & $0.682$ & $0.689$ & $0.964$ \\ \midrule
 \multirow{3}{*}{\rev{SAGA BIN-L \cite{kundu2026saga}}} & \multirow{3}{*}{\rev{\begin{tabular}[c]{@{}l@{}}Video\\ Transformer\end{tabular}}} & \multirow{3}{*}{\rev{Video}} & \rev{AUC} & \rev{$0.967$} & \rev{$0.833$} & \rev{$0.983$} & \rev{$0.980$} & \rev{$0.941$} & \rev{$0.924$} & \rev{$0.821$} & \rev{$0.941$} & \rev{$0.810$} & \rev{$0.911$} & \rev{-} \\
 & & & \rev{F1} & \rev{$0.927$} & \rev{$0.610$} & \rev{$0.942$} & \rev{$0.932$} & \rev{$0.835$} & \rev{$0.782$} & \rev{$0.611$} & \rev{$0.823$} & \rev{$0.510$} & \rev{$0.775$} & \rev{-} \\
 & & & \rev{ACC} & \rev{$0.900$} & \rev{$0.457$} & \rev{$0.964$} & \rev{$0.945$} & \rev{$0.779$} & \rev{$0.695$} & \rev{$0.477$} & \rev{$0.757$} & \rev{$0.372$} & \rev{$0.705$} & \rev{$0.917$} \\ \midrule
\multirow{3}{*}{TuneTIV-Local} & \multirow{3}{*}{CLIP-ViT} & \multirow{3}{*}{Image} & AUC & $0.992$ & $0.915$ & $0.995$ & $0.986$ & $0.973$ & $0.967$ & $0.821$ & $0.982$ & $0.790$ & $0.936$ & - \\
 & & & F1 & $0.969$ & $0.790$ & $0.963$ & $0.935$ & $0.911$ & $0.915$ & $0.621$ & $0.938$ & $0.521$ & $0.840$ & - \\
 & & & ACC & $0.969$ & $0.673$ & $0.984$ & $0.930$ & $0.887$ & $0.892$ & $0.477$ & $0.935$ & $0.374$ & $0.791$ & $0.941$ \\ \midrule
\multirow{3}{*}{TuneTIV-Global} & \multirow{3}{*}{CLIP-ViT} & \multirow{3}{*}{Image} & AUC & $0.999$ & $0.985$ & $0.998$ & $0.967$ & $0.999$ & $0.958$ & $0.881$ & $0.998$ & $0.971$ & $\mathbf{0.973}$ & - \\
 & & & F1 & $0.991$ & $0.879$ & $0.974$ & $0.766$ & $0.984$ & $0.773$ & $0.543$ & $0.983$ & $0.797$ & $0.854$ & - \\
 & & & ACC & $0.995$ & $0.793$ & $0.973$ & $0.636$ & $0.992$ & $0.645$ & $0.382$ & $0.989$ & $0.679$ & $0.787$ & $0.976$ \\ \bottomrule
\end{tabular}
\begin{tablenotes}
\item[$\dagger$] \rev{For the AD detectors:} AEROBLADE \rev{and STALL} only AUC scores are provided, as the choice of a threshold is non-trivial.
\end{tablenotes}
\end{threeparttable}}\vspace{-2.5mm}
\end{table*}
\vspace{1mm}\noindent\textbf{Preliminaries}. A standard Vision Transformer (ViT) with $N$ layers first divides an input image into $m$ fixed-size patches, each of which is linearly projected into a $d$-dimensional embedding. With positional encodings added, the initial patch embeddings are denoted as $\bm{z}^{i}_0 \in \mathbb{R}^{d}$, where $1 \leq i \leq m$. 
We define the collection of patch embeddings input to the $(j+1)^{\textrm{th}}$ ViT layer $L_{j+1}$ as $\bm{Z}_j = \{\bm{z}^{i}_j \in \mathbb{R}^{d} \mid 1 \leq i \leq m \}$. Including the additional classification token \verb|[CLS]|, the forward pass through the ViT is given by:

\begin{align}
    [\bm{x}_j^{cls}, \bm{Z}_j] &= L_j ([\bm{x}^{cls}_{j-1}, \bm{Z}_{j-1}]), \;\;\; \;\; j= 1, \ldots, N \\
    \bm{y} &= Head(\bm{x}^{cls}_N),\vspace{-0.0mm}
\end{align}

\noindent where $[\,\cdot, \cdot\,]$ denotes concatenation along the  sequence dimension, $L_j(\cdot)$ is the $j^{\textrm{th}}$ ViT layer, $\bm{x}_j^{cls}$ represents the classification token output of layer $j$, and $Head(\cdot)$ denotes the classification head applied to the final \verb|[CLS]| token $\bm{x}_N^{cls}$, producing the predicted class probability distribution.

\vspace{1mm}\noindent\textbf{Visual Prompt Tuning for Fake Video Detection}. The concept of prompting originates from Natural Language Processing (NLP), where it involves designing input instructions to guide a pretrained large language model (LLM) in performing a specific task \cite{liu2023pre}. Prompt Tuning in NLP \cite{lester-etal-2021-power} extends this idea by allowing a frozen pretrained language model to adapt to new tasks through the optimization of a small set of learnable prompt embeddings. This idea has been later adopted by the vision community, where Visual Prompt Tuning (VPT) \cite{jia2022visual} has emerged as a parameter-efficient alternative to full fine-tuning of large-scale pretrained  ViTs, by introducing a small number of learnable visual prompts to steer model behavior. 

Motivated by the success of VPT in downstream computer vision tasks such as image recognition \cite{jia2022visual}, segmentation \cite{liu2022prompt}, and captioning \cite{zhu2023prompt}, we adopt this technique for the task of fake video detection. Fig.~\ref{fig:clip_VPT_diagram} provides an overview of VPT. 
Given a pretrained ViT, we introduce a set of $n$ learnable continuous embeddings (visual prompts) of dimension $d$, which are inserted into the Transformer layers. 
We define the collection of visual prompts input to the $(j+1)^{\textrm{th}}$ ViT layer $L_{j+1}$ as $\bm{P}_j = \{\bm{p}^{k}_j \in \mathbb{R}^{d} \mid 1 \leq k \leq n\}$. 
The modified forward pass through the ViT is then given by:

\begin{align}
    [\bm{x}_j^{cls}, \bm{Z}_j] &= L_j ([\bm{x}^{cls}_{j-1}, \bm{P}_{j-1},   \bm{Z}_{j-1}]), \;\; j= 1, \ldots, N \\
    \bm{y} &= Head(\bm{x}^{cls}_N),\vspace{-0.5mm}
\end{align}

\noindent where the visual prompts from the previous layer are discarded as new ones are added in each subsequent layer. During training, only the visual prompts and the classification head are updated, while all Transformer layers are frozen. 
Following this formulation, we introduce two versions of TuneTIV: 
\textbf{TuneTIV-Global}, which introduces learned visual prompts at every Transformer layer, and \textbf{TuneTIV-Local}, which introduces them only at the first layer. These two variants were chosen according to previous work \cite{jia2022visual}.

\section{Evaluation and Analysis} \label{sec:evaluation_and_analysis}

\noindent\textbf{Baseline Detectors}.~We use 14 existing fake media detectors,  selected based on two main criteria.~First, well-established detectors in the research community that have been published in recent top-tier venues and are highly cited.~Second, detectors that cover a diverse set of architectures and approaches, including image-based, frequency-based, Anomaly Detection (AD), and temporal-based detectors.~Specifically, we employ the image-based detectors EfficientNet-B4 \cite{tan2019efficientnet}, MesoInception4 \cite{afchar2018mesonet}, Xception \cite{chollet2017xception}, Swin-Transformer (SwinT) \cite{liu2021swin} and UniversalFakeDetect (UniversalFD) \cite{ojha2023towards}; the frequency-based detectors F3Net \cite{qian2020thinking} and SPSL \cite{liu2021spatial}; the AD detectors AEROBLADE \cite{ricker2024aeroblade} \rev{and STALL \cite{ben2026training}}; and the temporal-based detectors FTCN \cite{zheng2021exploring}, TALL \cite{xu2023tall}, UNITE \cite{kundu2025towards}, DeMamba \cite{chen2024demamba} \rev{and SAGA \cite{kundu2026saga}. For SAGA, we evaluate its binary real/fake level (BIN-L).} Including both TuneTIV variants (Local and Global) brings the total number of detectors benchmarked on DecepTIV to \rev{16}.
\begin{table*}[t]
\caption{Effect of perturbations on detector performance, under the cross-generator scenario. The Avg. column denotes the average of the AUC, F1 scores, and
fake class accuracies. The red numbers indicate the decrease in performance due to the perturbations, while the green numbers indicate gains in performance.\vspace{-1.5mm}}
\label{table:perturbed_video_evaluation}
\centering
\resizebox{1.0\linewidth}{!}{
\begin{threeparttable}
\renewcommand{\arraystretch}{1.0}
\begin{tabular}{ll*{10}{>{\rc}l}|>{\rc}l}

\toprule
\textbf{Model} & \textbf{Metric} & {\color{black}\textbf{CogV-T2V}} & {\color{black}\textbf{CogV-I2V}} & {\color{black}\textbf{Wan2.1}} & {\color{black}\textbf{Luma}} & {\color{black}\textbf{Gen3}} & {\color{black}\textbf{Veo3-T2V}} & {\color{black}\textbf{Veo3-I2V}} & {\color{black}\textbf{Sora2-T2V}} & {\color{black}\textbf{Sora2-I2V}} & {\color{black}\textbf{Avg.}} & {\color{black}\textbf{Real}} \\ \midrule
\multirow{3}{*}{EfficientNet-B4 \cite{tan2019efficientnet}}  & AUC & $0.824$ & $0.648$ & $0.908$ & $0.630$ & $0.598$ & $0.553$ & $0.513$ & $0.840$ & $0.722$ & $0.693$ \textcolor{red!60!black}{\scriptsize$-0.197$} & - \\
 & F1 & $0.694$ & $0.338$ & $0.844$ & $0.342$ & $0.263$ & $0.264$ & $0.266$ & $0.686$ & $0.418$ & $0.457$ \textcolor{green!60!black}{\scriptsize$+0.024$} & - \\
 & ACC & $0.572$ & $0.219$ & $0.839$ & $0.237$ & $0.174$ & $0.175$ & $0.176$ & $0.599$ & $0.305$ & $0.366$ \textcolor{green!60!black}{\scriptsize$+0.031$} & $0.852$ \textcolor{red!60!black}{\scriptsize$-0.137$} \\ \midrule
\multirow{3}{*}{MesoInception4 \cite{afchar2018mesonet}} & AUC & $0.732$ & $0.550$ & $0.848$ & $0.687$ & $0.501$ & $0.560$ & $0.565$ & $0.675$ & $0.510$ & $0.625$ \textcolor{red!60!black}{\scriptsize$-0.054$}  & - \\
 & F1 & $0.769$ & $0.585$ & $0.768$ & $0.662$ & $0.452$ & $0.518$ & $0.535$ & $0.649$ & $0.476$ & $0.602$ \textcolor{red!60!black}{\scriptsize$-0.061$} & - \\
 & ACC & $0.754$ & $0.499$ & $0.876$ & $0.695$ & $0.414$ & $0.492$ & $0.515$ & $0.675$ & $0.443$ & $0.596$ \textcolor{red!60!black}{\scriptsize$-0.114$} & $0.594$ \textcolor{green!60!black}{\scriptsize$+0.051$} \\ \midrule
\multirow{3}{*}{Xception \cite{rossler2019faceforensics++}} & AUC & $0.818$ & $0.609$ & $0.900$ & $0.764$ & $0.731$ & $0.723$ & $0.715$ & $0.805$ & $0.703$ & $0.752$ \textcolor{red!60!black}{\scriptsize$-0.207$} & - \\
 & F1 & $0.324$ & $0.068$ & $0.595$ & $0.359$ & $0.311$ & $0.351$ & $0.275$ & $0.536$ & $0.243$ & $0.340$ \textcolor{red!60!black}{\scriptsize$-0.465$} & - \\
 & ACC & $0.196$ & $0.036$ & $0.433$ & $0.224$ & $0.188$ & $0.218$ & $0.163$ & $0.374$ & $0.141$ & $0.219$ \textcolor{red!60!black}{\scriptsize$-0.492$} & $0.978$ \textcolor{black}{\scriptsize$\pm0.000$} \\ \midrule
\multirow{3}{*}{SwinT \cite{liu2021swin}} & AUC & $0.855$ & $0.656$ & $0.938$ & $0.677$ & $0.521$ & $0.558$ & $0.572$ & $0.816$ & $0.767$ & $0.707$ \textcolor{red!60!black}{\scriptsize$-0.162$} & - \\
 & F1 & $0.527$ & $0.117$ & $0.781$ & $0.181$ & $0.026$ & $0.075$ & $0.119$ & $0.488$ & $0.339$ & $0.295$ \textcolor{red!60!black}{\scriptsize$-0.281$} & - \\
 & ACC & $0.364$ & $0.063$ & $0.661$ & $0.102$ & $0.014$ & $0.040$ & $0.065$ & $0.333$ & $0.211$ & $0.206$ \textcolor{red!60!black}{\scriptsize$-0.252$} & $0.968$ \textcolor{black}{\scriptsize$\pm0.000$} \\ \midrule
\multirow{3}{*}{UniversalFD \cite{ojha2023towards}} & AUC & $0.838$ & $0.586$ & $0.883$ & $0.875$ & $0.732$ & $0.845$ & $0.585$ & $0.914$ & $0.635$ & $0.766$ \textcolor{red!60!black}{\scriptsize$-0.150$} & - \\
 & F1 & $0.787$ & $0.398$ & $0.809$ & $0.807$ & $0.591$ & $0.755$ & $0.374$ & $0.852$ & $0.478$ & $\mathbf{0.650}$ \textcolor{red!60!black}{\scriptsize$-0.187$} & - \\
 & ACC & $0.703$ & $0.269$ & $0.793$ & $0.790$ & $0.492$ & $0.707$ & $0.268$ & $0.866$ & $0.368$ & $0.584$ \textcolor{red!60!black}{\scriptsize$-0.259$} & $0.833$ \textcolor{red!60!black}{\scriptsize$-0.025$} \\ \midrule
\multirow{3}{*}{F3Net \cite{qian2020thinking}} & AUC & $0.835$ & $0.663$ & $0.904$ & $0.777$ & $0.675$ & $0.703$ & $0.658$ & $0.835$ & $0.700$  & $0.750$ \textcolor{red!60!black}{\scriptsize$-0.201$} & - \\
 & F1 & $0.517$ & $0.178$ & $0.701$ & $0.466$ & $0.356$ & $0.393$ & $0.296$ & $0.642$ & $0.360$ & $0.434$ \textcolor{red!60!black}{\scriptsize$-0.421$} & - \\
 & ACC & $0.357$ & $0.100$ & $0.565$ & $0.318$ & $0.227$ & $0.255$ & $0.182$ & $0.495$ & $0.230$ & $0.303$ \textcolor{red!60!black}{\scriptsize$-0.489$} & $0.954$ \textcolor{green!60!black}{\scriptsize$+0.008$} \\ \midrule
\multirow{3}{*}{SPSL \cite{liu2021spatial}} & AUC & $0.840$ & $0.699$ & $0.900$ & $0.732$ & $0.715$ & $0.660$ & $0.606$ & $0.863$ & $0.797$ & $0.757$ \textcolor{red!60!black}{\scriptsize$-0.186$} & - \\
 & F1 & $0.550$ & $0.191$ & $0.711$ & $0.371$ & $0.280$ & $0.195$ & $0.129$ & $0.642$ & $0.457$ & $0.392$ \textcolor{red!60!black}{\scriptsize$-0.448$} & - \\
 & ACC & $0.383$ & $0.107$ & $0.562$ & $0.232$ & $0.166$ & $0.110$ & $0.070$ & $0.481$ & $0.302$ & $0.268$ \textcolor{red!60!black}{\scriptsize$-0.492$} & $\mathbf{0.981}$ \textcolor{green!60!black}{\scriptsize$+0.011$} \\ \midrule
\multirow{2}{*}{AEROBLADE$^{\dagger}$  \cite{ricker2024aeroblade}} & \multirow{2}{*}{AUC} & \multirow{2}{*}{$0.446$} & \multirow{2}{*}{$0.440$} & \multirow{2}{*}{$0.461$} & \multirow{2}{*}{$0.483$} & \multirow{2}{*}{$0.453$} & \multirow{2}{*}{$0.456$} & \multirow{2}{*}{$0.458$} & \multirow{2}{*}{$0.457$} & \multirow{2}{*}{$0.497$} & \multirow{2}{*}{$0.463$ \textcolor{red!60!black}{\scriptsize$-0.018$}} & \multirow{2}{*}{-} \\
 & & & & & & & & & & & & \\ \midrule
\multirow{2}{*}{\rev{STALL$^{\dagger}$ \cite{ben2026training}}} & \multirow{2}{*}{\rev{AUC}} & \multirow{2}{*}{$0.701$} & \multirow{2}{*}{$0.496$} & \multirow{2}{*}{$0.665$} & \multirow{2}{*}{$0.738$} & \multirow{2}{*}{$0.541$} & \multirow{2}{*}{$0.713$} & \multirow{2}{*}{$0.503$} & \multirow{2}{*}{$0.696$} & \multirow{2}{*}{$0.546$} & \multirow{2}{*}{$0.622$ \textcolor{red!60!black}{\scriptsize$-0.020$}} & \multirow{2}{*}{-} \\
 & & & & & & & & & & & & \\ \midrule
\multirow{3}{*}{FTCN \cite{zheng2021exploring}} & AUC & $0.938$ & $0.803$ & $0.866$ & $0.655$ & $0.761$ & $0.646$ & $0.564$ & $0.901$ & $0.800$ & $0.770$ \textcolor{red!60!black}{\scriptsize$-0.176$} & - \\
 & F1 & $0.760$ & $0.397$ & $0.591$ & $0.166$ & $0.422$ & $0.126$ & $0.131$ & $0.705$ & $0.443$ & $0.416$ \textcolor{red!60!black}{\scriptsize$-0.345$} & - \\
 & ACC & $0.621$ & $0.251$ & $0.431$ & $0.093$ & $0.275$ & $0.069$ & $0.072$ & $0.560$ & $0.293$ & $0.296$ \textcolor{red!60!black}{\scriptsize$-0.368$} & $0.971$ \textcolor{green!60!black}{\scriptsize$+0.002$} \\ \midrule
\multirow{3}{*}{TALL \cite{xu2023tall}} & AUC & $0.732$ & $0.609$ & $0.815$ & $0.742$ & $0.707$ & $0.603$ & $0.668$ & $0.708$ & $0.615$ & $0.689$ \textcolor{red!60!black}{\scriptsize$-0.200$} & - \\
 & F1 & $0.663$ & $0.434$ & $0.716$ & $0.616$ & $0.559$ & $0.466$ & $0.512$ & $0.564$ & $0.427$ & $0.551$ \textcolor{red!60!black}{\scriptsize$-0.269$} & - \\
 & ACC & $0.542$ & $0.302$ & $0.660$ & $0.527$ & $0.462$ & $0.360$ & $0.408$ & $0.464$ & $0.323$ & $0.450$ \textcolor{red!60!black}{\scriptsize$-0.390$} & $0.817$ \textcolor{green!60!black}{\scriptsize$+0.043$} \\ \midrule
\multirow{3}{*}{UNITE \cite{kundu2025towards}} & AUC & $0.776$ & $0.574$ & $0.803$ & $0.748$ & $0.605$ & $0.702$ & $0.611$ & $0.827$ & $0.561$ & $0.690$ \textcolor{red!60!black}{\scriptsize$-0.114$} & - \\
 & F1 & $0.789$ & $0.588$ & $0.745$ & $0.694$ & $0.547$ & $0.656$ & $0.569$ & $0.755$ & $0.491$ & $0.648$ \textcolor{red!60!black}{\scriptsize$-0.080$} & - \\
 & ACC & $0.781$ & $0.499$ & $0.829$ & $0.742$ & $0.531$ & $0.681$ & $0.556$ & $0.845$ & $0.458$ & $\mathbf{0.658}$ \textcolor{red!60!black}{\scriptsize$-0.077$} & $0.605$ \textcolor{red!60!black}{\scriptsize$-0.100$} \\ \midrule
\multirow{3}{*}{DeMamba \cite{chen2024demamba}} & AUC & $0.923$ & $0.730$ & $0.947$ & $0.671$ & $0.770$ & $0.646$ & $0.458$ & $0.909$ & $0.760$ & $0.757$ \textcolor{red!60!black}{\scriptsize$-0.167$} & - \\
 & F1 & $0.776$ & $0.393$ & $0.855$ & $0.215$ & $0.547$ & $0.109$ & $0.086$ & $0.764$ & $0.457$ & $0.467$ \textcolor{red!60!black}{\scriptsize$-0.301$} & - \\
 & ACC & $0.656$ & $0.254$ & $0.800$ & $0.129$ & $0.404$ & $0.062$ & $0.048$ & $0.662$ & $0.318$ & $0.370$ \textcolor{red!60!black}{\scriptsize$-0.319$} & $0.929$ \textcolor{red!60!black}{\scriptsize$-0.035$} \\ \midrule
\multirow{3}{*}{\rev{SAGA BIN-L \cite{kundu2026saga}}} & \rev{AUC} & $0.808$ & $0.599$ & $0.902$ & $0.782$ & $0.706$ & $0.711$ & $0.586$ & $0.860$ & $0.702$ & $0.740$ \textcolor{red!60!black}{\scriptsize$-0.171$} & - \\
 & \rev{F1} & $0.724$ & $0.403$ & $0.822$ & $0.673$ & $0.532$ & $0.517$ & $0.377$ & $0.753$ & $0.495$ & $0.589$ \textcolor{red!60!black}{\scriptsize$-0.186$} & - \\
 & \rev{ACC} & $0.618$ & $0.275$ & $0.821$ & $0.597$ & $0.429$ & $0.410$ & $0.273$ & $0.710$ & $0.389$ & $0.502$ \textcolor{red!60!black}{\scriptsize$-0.203$} & $0.824$ \textcolor{red!60!black}{\scriptsize$-0.093$} \\ \midrule
\multirow{3}{*}{TuneTIV-Local} & AUC & $0.823$ & $0.586$ & $0.879$ & $0.802$ & $0.748$ & $0.755$ & $0.612$ & $0.899$ & $0.631$ & $0.748$ \textcolor{red!60!black}{\scriptsize$-0.188$} & - \\
 & F1 & $0.682$ & $0.316$ & $0.786$ & $0.637$ & $0.569$ & $0.567$ & $0.368$ & $0.805$ & $0.424$ & $0.573$ \textcolor{red!60!black}{\scriptsize$-0.267$} & - \\
 & ACC & $0.551$ & $0.200$ & $0.731$ & $0.528$ & $0.450$ & $0.446$ & $0.255$ & $0.761$ & $0.305$ & $0.470$ \textcolor{red!60!black}{\scriptsize$-0.321$} & $0.871$ \textcolor{red!60!black}{\scriptsize$-0.070$} \\ \midrule
\multirow{3}{*}{TuneTIV-Global} & AUC & $0.935$ & $0.771$ & $0.932$ & $0.721$ & $0.774$ & $0.665$ & $0.520$ & $0.887$ & $0.748$ & $\mathbf{0.772}$ \textcolor{red!60!black}{\scriptsize$-0.201$} & - \\
 & F1 & $0.852$ & $0.538$ & $0.835$ & $0.358$ & $0.586$ & $0.262$ & $0.103$ & $0.774$ & $0.569$ & $0.542$ \textcolor{red!60!black}{\scriptsize$-0.312$} & - \\
 & ACC & $0.762$ & $0.378$ & $0.753$ & $0.229$ & $0.436$ & $0.159$ & $0.057$ & $0.664$ & $0.418$ & $0.428$ \textcolor{red!60!black}{\scriptsize$-0.359$} & $0.949$ \textcolor{red!60!black}{\scriptsize$-0.027$} \\   \\ \bottomrule
\end{tabular}
\begin{tablenotes}
\item[$\dagger$] \rev{For the AD detectors:} AEROBLADE \rev{and STALL} only AUC scores are provided, as the choice of a threshold is non-trivial.
\end{tablenotes}
\end{threeparttable}}\vspace{-3mm}
\end{table*}

\vspace{0.5mm}\noindent\textbf{Experimental Setup}.~We train all detectors using the Adam optimizer and binary cross-entropy loss. Each detector is trained for 10 epochs, except for TALL and UNITE, which are trained for 20 epochs. The learning rate is chosen as $2 \cdot 10^{-4}$ for UNITE, \rev{SAGA}, and all of the image and frequency detectors, $2 \cdot 10^{-6}$ for FTCN and DeMamba, and $10^{-5}$ for TALL. \rev{For both TuneTIV variants and UniversalFD, we use the CLIP ViT-B/16 backbone, which consists of $N = 12$ Transformer layers, and set the number of visual prompts to $n = 5$. Ablation studies on $n$ and $N$ are provided in Appendix~\ref{sec:additional_evaluations}.} Where available, we leverage backbones pre-trained on ImageNet. Note that our aim is to keep the training configurations as uniform as possible to improve consistency and performance evaluation fairness, while also ensuring that the individual detectors converge. During training, we select the model checkpoint that achieves the highest AUC on the validation set.  We ensure that an equal number of frames are sampled from real and fake videos.
Lastly, during inference, for the non-temporal detectors, we sample 10 frames and calculate the average model prediction across these frames to obtain the video-level prediction. For the temporal-based detectors, we sample 1 video clip (consisting of 8 frames) except for TALL, where we sample 2 video clips (consisting of 4 frames). For exhaustive details on detector training configurations, please refer to Appendix~\ref{sec:detector_details}. %

\vspace{0.5mm}\noindent\textbf{Protocol 1 -- In-Generator Evaluation Results}.~The in-generator evaluation results correspond to the entries of the heatmaps in Fig.~\ref{fig:heatmap_auc}, where the same generator is used for both training and testing. These cells occur where the generator label in a given row matches the generator label of the corresponding column. These experiments indicate that most detectors achieve near-perfect performance when trained and tested on the same generators. These findings align with prior research, which has consistently shown that detection becomes substantially easier when the manipulation method has been seen during training \cite{rossler2019faceforensics++, zhu2023genimage, vahdati2024beyond}.

\vspace{0.5mm}\noindent\textbf{Protocol 2 -- Cross-Generator Evaluation Results}.~ The cross-generator generalization performance of detectors trained on a single generative model is shown in the heatmap entries of Fig.~\ref{fig:heatmap_auc}, where the training and testing generators differ. The results indicate that detectors trained on videos from a given generative model mostly fail to generalize to videos from unknown models. Furthermore, in a few cases, highlighted with darker colors, AUC performance can be as low as $0.4-0.5$, indicating that the detectors have no discriminative capabilities between real and fake videos. \rev{These failures occur for all detectors, regardless of their architecture, and largely reflect the single-generator training regime, which exposes each detector to the artifacts of only one generator.} Another important observation is that detectors trained on videos generated by I2V models such as EasyAnimate-I2V, DynamiCrafter, and SVD demonstrate superior generalization performance on unseen generators than detectors trained on T2V videos. We believe that the reason for this is that I2V models use frames from real videos to generate the subsequent frames. This inherently leads to the generated videos being very semantically similar to their real counterparts, and therefore, using these videos for training, encourages the detectors to learn subtle forensic artifacts in order to distinguish real from fake videos.

\begin{figure*}[t]
    \centering
    \includegraphics[width=1.00\linewidth]{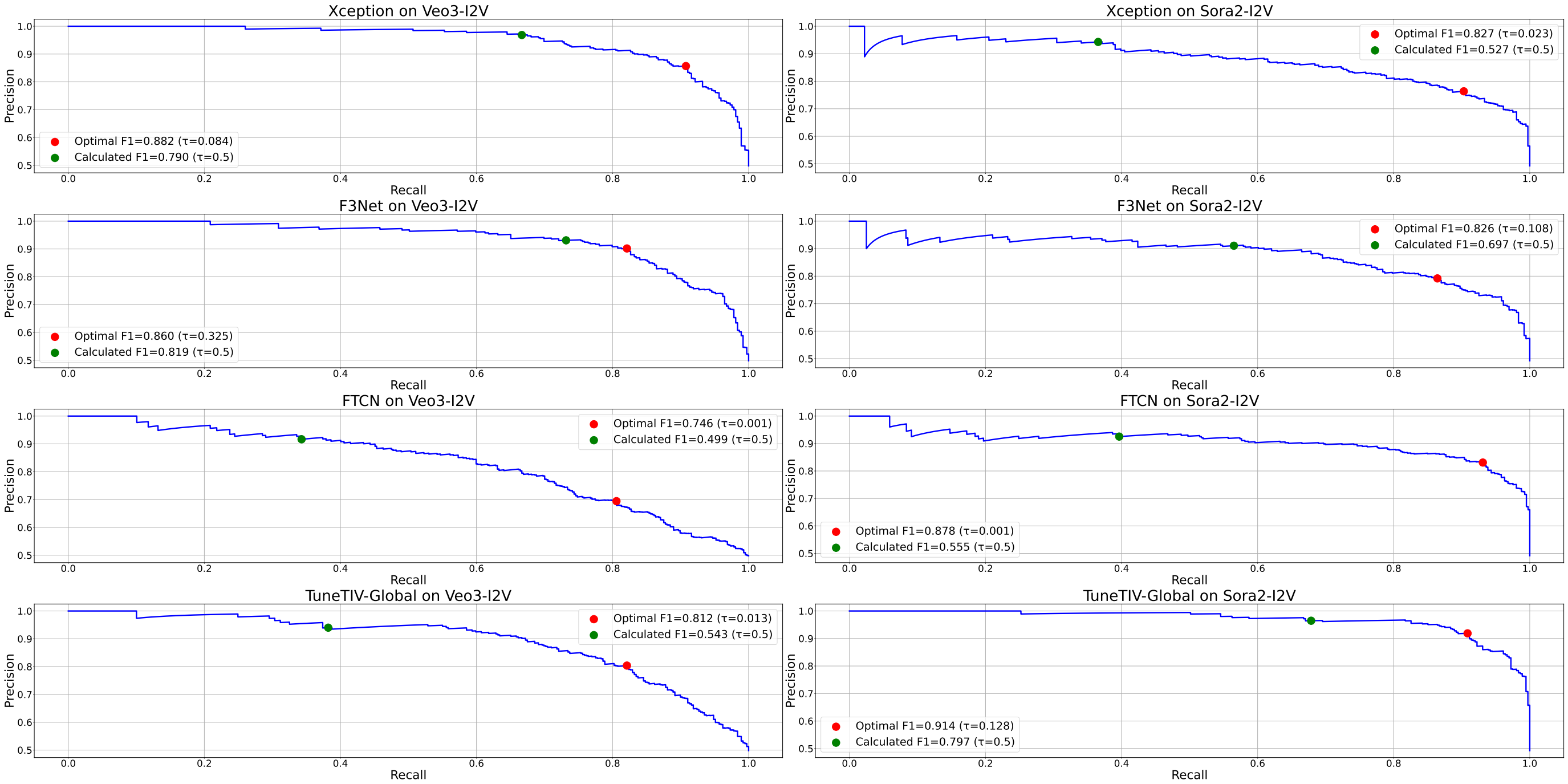}\vspace{-1mm}
    \caption{PR curves of Xception, F3Net, FTCN and TuneTIV-Global on Veo3-I2V and Sora2-I2V. \rev{For each curve, we show the operating point at the fixed threshold $\tau = 0.5$, which is used for all reported metrics, and, for analysis purposes only, the optimal operating point that maximizes the F1 score. The optimal threshold requires labeled data from the target distribution and is not used in any comparison between detectors.}}
    \label{fig:pr_curves}\vspace{-4mm}
\end{figure*}

The cross-generator evaluation results of detectors trained on all $6$ generators from the training set are shown in Table \ref{table:cross_generator_evaluation}. The experiments highlight the benefit of training on fake videos from multiple sources, as many detectors achieve high AUC, indicating that they can rank fake videos above real ones. However, we observe that the practical classification performance of detectors, in terms of accuracy and F1 score, is often poor, e.g., EfficientNet-B4 and FTCN achieve strong AUCs, but their F1 scores and fake class accuracies are $\{0.433$, $0.335\}$ and $\{0.761$, $0.664\}$, respectively. For certain generators like CogV-I2V, Luma, and Veo3-I2V, fake video detection accuracy falls to extremely low levels (lower than $50\%$), indicating that some detectors consistently misclassify fake videos as real. These findings suggest that detectors trained on known generators may overfit to specific forensic artifacts and struggle to generalize to novel generative methods. It also reveals a deeper issue: the default decision threshold (\emph{e.g.}, $\tau = 0.5$) often leads to overly conservative predictions, where fake videos are frequently misclassified as real. To further investigate this issue, \rev{Fig. \ref{fig:pr_curves} shows, for selected detectors and testing generators, both the operating point at $\tau = 0.5$ and the optimal operating point that maximizes the F1 score. Note that this analysis is used only to quantify the calibration gap, and all other reported metrics and comparisons use the fixed threshold of $ \tau= 0.5$.} We observe that in a lot of cases, tuning the threshold can improve the F1 scores by $20-30\%$, but this assumes access to labeled validation data from the target distribution, which is unrealistic in most practical settings. Moreover, every testing generative method has a different optimal classification threshold (\emph{e.g.}, $\tau = 0.013$ and $\tau = 0.128$ for TuneTIV-Global tested on Veo3-I2V and Sora2-I2V, respectively), making it quite challenging to set an optimal threshold that would generalize well to videos from all generators. This highlights the need to develop robust detectors for T2V/I2V media that can circumvent this thresholding issue.

\begin{figure}
    \centering
    \includegraphics[width=0.8\linewidth]{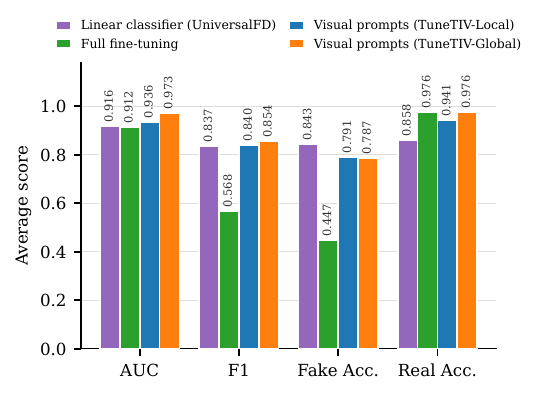}
    \caption{\rev{Comparison of strategies for adapting the same CLIP ViT-B/16 backbone under the cross-generator scenario. Results are averaged over the testing generators.}}
    \label{fig:clip_adaption}
\end{figure}

Overall, under the cross-generator protocol, our baseline method, TuneTIV-Global, achieves the highest AUC score, demonstrating superior generalization capabilities compared to other detectors. Interestingly, UniversalFD achieves the highest fake-class accuracy. \rev{To separate the contribution of the backbone from that of the detector design, we compare different strategies for adapting the same CLIP ViT-B/16 backbone: training only a linear classifier on the frozen backbone (UniversalFD), fully fine-tuning all backbone parameters, and learning visual prompts on the frozen backbone (TuneTIV). With the backbone held fixed, TuneTIV-Local and TuneTIV-Global achieve average AUCs of $0.936$ and $0.973$, respectively, compared with $0.916$ for the linear classifier and $0.912$ for full fine-tuning (see Fig. \ref{fig:clip_adaption}). The higher fake-class accuracy of UniversalFD stems from a more lenient operating point at the fixed threshold of $0.5$, which comes at the cost of a substantially lower real-class accuracy ($0.858$, compared with $0.941$ and $0.976$ for TuneTIV-Local and TuneTIV-Global). Moreover, full fine-tuning yields the weakest performance, indicating that updating all backbone parameters leads to overfitting to the training generators. These results show that, for a given architecture, limiting the number of trainable parameters helps mitigate overfitting, and that visual prompts allow TuneTIV to exploit the representational strength of the CLIP-ViT backbone while preserving generalization.} Overall, these results highlight the value of our dataset and evaluation protocols. By including a diverse set of generation methods and enforcing rigorous cross-generator evaluations, our benchmark reveals generalization failures that remain hidden under traditional in-distribution testing.

\begin{figure}[t]
    \centering
    \includegraphics[width=1.00 \linewidth]{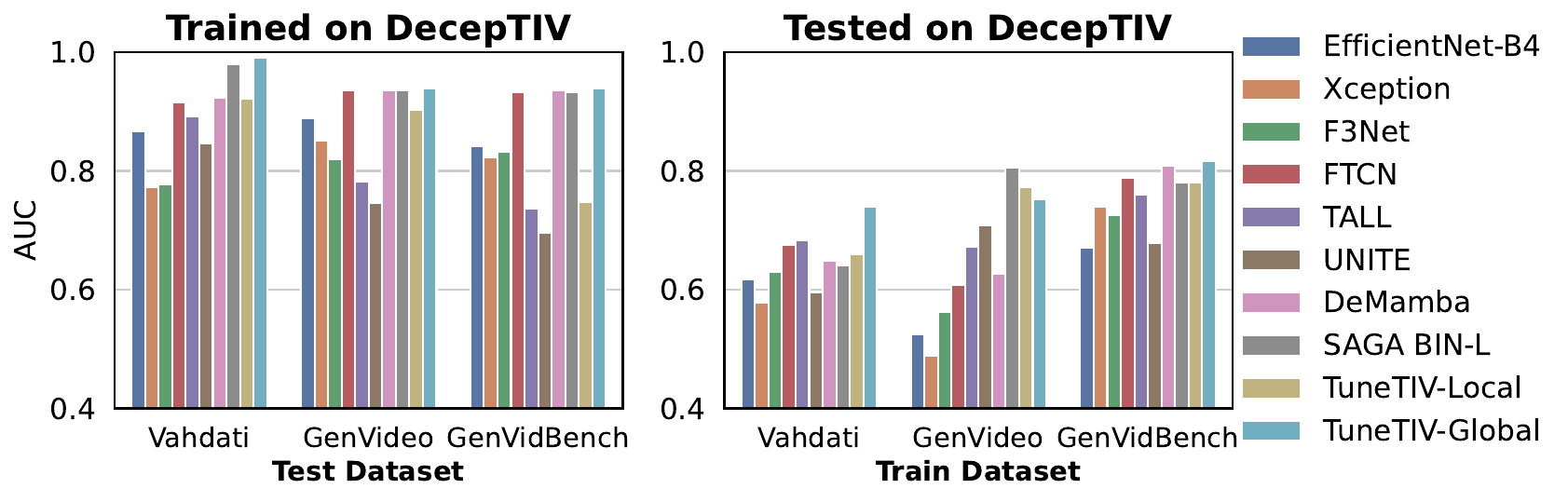}\vspace{-1.5mm}
    \caption{ \textbf{Left}: Average AUC performance of detectors trained on DecepTIV and tested on the external datasets of Vahdati \emph{et al}. \cite{vahdati2024beyond}, GenVideo \cite{chen2024demamba} and GenVidBench \cite{ni2025genvidbench}. \textbf{Right}: Average AUC performance of detectors trained on the datasets of Vahdati \emph{et al}., GenVideo and GenVidBench, and tested on DecepTIV.}
    \label{fig:cross_dataset_auc_trained_and_tested_on_deceptiv}\vspace{-2mm}
\end{figure}

\begin{figure*}[t]
    \centering
    \includegraphics[width=1.\linewidth]{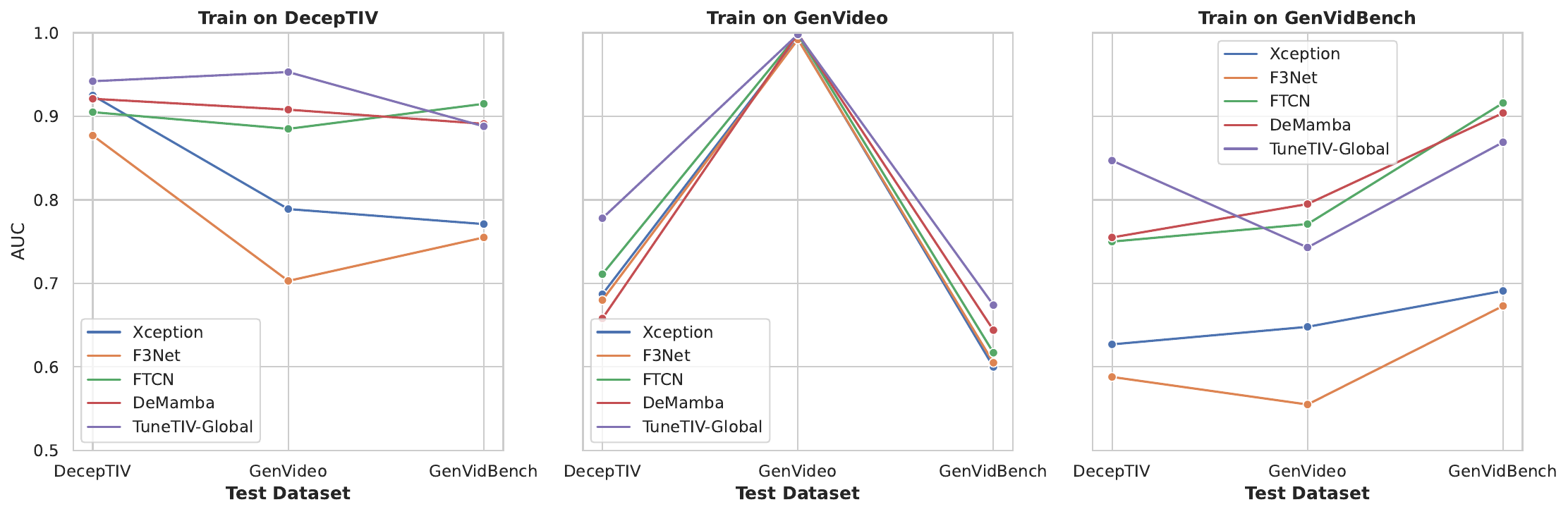}\vspace{-1mm}
    \caption{Average AUC performance of detectors trained only on SVD fake videos from DecepTIV, GenVideo, and GenVidBench, respectively. The detectors are tested on videos from all generative methods included in each dataset.}
    \label{fig:svd_experiment}\vspace{-4mm}
\end{figure*}

\begin{figure}[t]
    \centering
    \includegraphics[width=1.00\columnwidth]{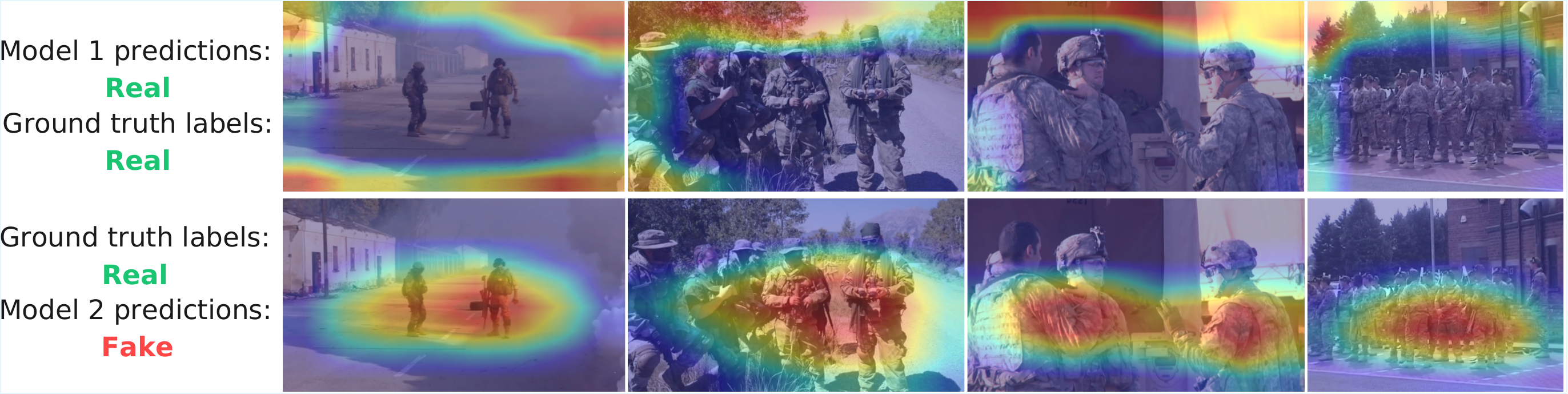}\vspace{-1mm}
    \caption{Grad-CAM visualizations.}
    \label{fig:grad_cam}\vspace{-1mm}
\end{figure}

\vspace{0.5mm}\noindent\textbf{Protocol 3 -- Perturbed Video Evaluation Results}. Table \ref{table:perturbed_video_evaluation} presents the performance of detectors under the perturbed video setting.
Results show that perturbations substantially degrade performance: detectors experience AUC drops of \rev{$11$–$21\%$}, and decreases in F1 score and fake-class accuracy of up to \rev{$20$–$49\%$}. Our baseline, TuneTIV-Global, retains the highest AUC score (\rev{$0.772$}, a drop of \rev{$0.201$}), demonstrating greater robustness to perturbations than other detectors, but its fake accuracy decreases to \rev{$0.428$} (a drop of \rev{$0.359$}) and its F1-score to \rev{$0.542$} (a drop of \rev{$0.312$}). In contrast, UniversalFD and UNITE achieve the highest F1 scores and fake class accuracy (\rev{$0.650$} and \rev{$0.658$}, respectively), indicating stronger classification stability under perturbations. These results highlight the robustness gap in current detection models and underscore the value of our perturbed dataset as a benchmark. Additional fine-grained experiments, included in Appendix~\ref{sec:perturbation_details}, further analyze detector performance across increasing levels of each individual perturbation type.

\vspace{0.5mm}\noindent\textbf{Protocol 4 -- Cross-Dataset Experiments.} We assess the ability of detectors trained solely on DecepTIV to generalize to synthetic videos from external datasets. This evaluation is particularly relevant given the growing diversity of video generation models and their ability to produce content across different domains. To this end, we evaluate \rev{$10$ detectors} trained on DecepTIV on the external datasets of Vahdati \emph{et al}. \cite{vahdati2024beyond}, GenVideo \cite{chen2024demamba}, and GenVidBench \cite{ni2025genvidbench}. We also perform the reverse experiment, training the same detectors on the external datasets and evaluating them on DecepTIV. Fig. \ref{fig:cross_dataset_auc_trained_and_tested_on_deceptiv} reports the average AUC achieved by each detector in these settings. Detectors trained on DecepTIV show excellent generalization to all external datasets, demonstrating the ability to handle semantic content not present in DecepTIV. In particular, the best-performing detector, TuneTIV-Global, achieves AUCs of $0.990$, $0.939$, and $0.939$ on the datasets of Vahdati \emph{et al}., GenVideo, and GenVidBench, respectively. \rev{SAGA also generalizes well to the external datasets (AUCs of $0.980$, $0.935$, and $0.932$), while TALL and UNITE generalize moderately well ($0.892$, $0.782$ and $0.736$, and $0.846$, $0.746$ and $0.695$, respectively).} In contrast, detectors trained on the external datasets perform significantly worse on DecepTIV, with the best models barely surpassing $0.800$ AUC. These results underscore the importance of training on content-correlated fake and real samples for developing robust fake-video detectors, a requirement satisfied by our generation pipeline. Additional details on these cross-dataset experiments are provided in Appendix~\ref{sec:cross_dataset_experiment}.

We conduct an additional cross-dataset experiment to demonstrate that the strong generalization capabilities of detectors trained on DecepTIV are not simply a result of training on newer generation methods, but rather stem from the content correlation imposed between real and fake videos. Specifically, we train detectors using fake videos generated by SVD, the only generative method shared across DecepTIV, GenVideo, and GenVidBench, and evaluate their cross-dataset generalization performance. The results, shown in Fig. \ref{fig:svd_experiment}, clearly demonstrate that detectors trained on SVD videos from DecepTIV generalize well to both external datasets. In particular, TuneTIV-Global achieves AUC scores of $0.925$, $0.953$, and $0.888$ on DecepTIV, GenVideo, and GenVidBench, respectively, indicating a stable cross-dataset generalization trend. In contrast, detectors trained on SVD videos from GenVideo achieve near-perfect performance on GenVideo but experience a substantial performance drop on the other two datasets, suggesting that the models have overfitted to the training distribution and thus fail to generalize. A similar pattern is observed for detectors trained on GenVidBench, where the best performance is achieved on GenVidBench while performance decreases on the other two datasets, although less severely than in the GenVideo case. Overall, these results provide strong evidence that the cross-dataset generalization of models trained on DecepTIV is not driven by the inclusion of newer generative methods, but rather by the content correlation between real and fake videos, an important property that is absent in the competing datasets.

\begin{table}[]

\caption{Effect of content correlation on the in-generator scenario. Each row considers a different combination of categories for the fake and training videos, while the AUC scores are reported on the full test set containing all three categories.\vspace{-1.5mm}}
\label{table:content_correlation}
\centering
\resizebox{1.00\columnwidth}{!}{
\begin{tabular}{llllllllll}
\midrule
\multirow{4}{*}{\begin{tabular}[c]{@{}l@{}}\textbf{Fake training}\\ \textbf{videos cat.}\end{tabular}} & \multirow{4}{*}{\begin{tabular}[c]{@{}l@{}}\textbf{Real training}\\ \textbf{videos cat.}\end{tabular}} & \multirow{4}{*}{\textbf{Model}} & \multicolumn{7}{l}{\multirow{2}{*}{\textbf{Test set AUC (Test Categories: Firefighter, Weather, Soldier)}}}                                                                         \\
                                                                                     &                                                                                      &                        & \multicolumn{7}{l}{}                                                                                                                                                       \\ \cline{4-10} 
                                                                                     &                                                                                      &                        & \multirow{2}{*}{HunV} & \multirow{2}{*}{OpenS} & \multirow{2}{*}{EA-I2V} & \multirow{2}{*}{EA-T2V} & \multirow{2}{*}{DynaC} & \multirow{2}{*}{SVD} & \multirow{2}{*}{Avg.} \\
                                                                                     &                                                                                      &                        &                       &                        &                         &                         &                        &                      &                       \\ \midrule
\multirow{3}{*}{Firefighter}                                                         & \multirow{3}{*}{Firefighter}                                                         & Xception               & $0.965 $                & $0.936$                  & $0.948 $                  & $0.983  $                 & $0.970   $               & $0.983 $               & $\mathbf{0.964}$        \\
                                                                                     &                                                                                      & FTCN                   & $0.998 $                & $0.990  $                & $0.992  $                 & $0.998 $                  & $0.995$                  & $0.997 $               & $\mathbf{0.995}  $      \\
                                                                                     &                                                                                      & TuneTIV-Global         & $0.997$                 & $0.982$                  & $0.997$                   & $0.999$                   & $0.997$                  & $0.998$                & $\mathbf{0.995} $       \\ \midrule
\multirow{3}{*}{Firefighter}                                                         & \multirow{3}{*}{Weather}                                                             & Xception               & $0.678$                 & $0.645$                  & $0.560$                   & $0.674$                   & $0.576 $                 & $0.612 $               & $0.624  $               \\
                                                                                     &                                                                                      & FTCN                   & $0.615$                 & $0.629  $                & $0.540 $                  & $0.652 $                  & $0.574$                  & $0.590$                & $0.600 $                \\
                                                                                     &                                                                                      & TuneTIV-Global         & $0.775$                 & $0.757$                  & $0.715$                   & $0.831$                   & $0.711 $                 & $0.720$                 & $0.752$                 \\ \midrule
\multirow{3}{*}{Weather}                                                             & \multirow{3}{*}{Weather}                                                             & Xception               & $0.983$                 & $0.979$                  & $0.983 $                  & $0.994 $                  & $0.981   $               & $0.993  $              & $\mathbf{0.986}   $     \\
                                                                                     &                                                                                      & FTCN                   & $0.996   $              & $0.997 $                 & $0.998 $                  & $0.997$                   & $0.997$                  & $0.999$                & $\mathbf{0.997} $       \\
                                                                                     &                                                                                      & TuneTIV-Global         & $0.999  $               & $0.999 $                 & $0.999$                   & $0.999 $                  & $0.999$                  & $0.999$                & $\mathbf{0.999} $       \\ \midrule
\multirow{3}{*}{Weather}                                                             & \multirow{3}{*}{Soldier}                                                             & Xception               & $0.668 $                & $0.693$                  & $0.579 $                  & $0.690$                   & $0.585 $                 & $0.595 $               &$ 0.635 $                \\
                                                                                     &                                                                                      & FTCN                   & $0.539$                 & $0.573 $                 &$ 0.543$                   &$ 0.570  $                 & $0.539$                  & $0.533  $              & $0.550 $                \\
                                                                                     &                                                                                      & TuneTIV-Global         & $0.662 $                & $0.689 $                 & $0.609$                   & $0.716$                   & $0.600$                  & $0.627$                &$ 0.650$                 \\ \midrule
\multirow{3}{*}{Soldier}                                                             & \multirow{3}{*}{Soldier}                                                             & Xception               & $0.984$                 & $0.969  $                &$ 0.930 $                  & $0.977$                   & $0.965  $                &$ 0.977  $              & $\mathbf{0.967}   $     \\
                                                                                     &                                                                                      & FTCN                   & $0.998$                 & $0.993$                  & $0.999$                   & $0.999 $                  & $0.998$                  &$ 0.999 $               & $\mathbf{0.998}   $     \\
                                                                                     &                                                                                      & TuneTIV-Global         & $0.999$                 & $0.996 $                 & $0.999$                   & $0.999$                   & $0.999 $                 &$ 0.999  $              & $\mathbf{0.999}$        \\ \midrule
\multirow{3}{*}{Soldier}                                                             & \multirow{3}{*}{Firefighter}                                                         & Xception               & $0.777$                 & $0.742$                  & $0.629$                   & $0.820 $                  & $0.594$                  & $0.610  $              &$ 0.695 $                \\
                                                                                     &                                                                                      & FTCN                   & $0.614$                 & $0.617 $                 & $0.596  $                 & $0.707  $                 & $0.554 $                 & $0.555$                &$ 0.607 $                \\
                                                                                     &                                                                                      & TuneTIV-Global         & $0.768$                 & $0.729 $                 & $0.643 $                  & $0.805$                   & $0.661$                  & $0.668$                & $0.712 $                \\ \midrule

\end{tabular}}\vspace{-1mm}
\end{table}

\vspace{0.5mm}\noindent\textbf{Effect of Content~Correlation}.~To directly assess the impact of content correlation between real and fake videos, we examine an extreme case where their content is entirely uncorrelated. Specifically, we train Xception, FTCN, and TuneTIV-Global on real videos from one category (\emph{e.g.}, firefighter) and fake videos from others (\emph{e.g.}, weather or soldier). As shown in Table \ref{table:content_correlation}, this mismatch leads to AUC drops of around $30\%$, demonstrating that lack of correlation severely hinders performance.~Conversely, models trained on content-correlated data perform strongly and generalize well to test videos spanning all categories. Fig. \ref{fig:grad_cam} provides further insights via Grad-CAM \cite{selvaraju2017grad} visualizations of two Xception variants: Model 1, trained on real and fake \emph{soldier} videos (content-correlated), and Model 2, trained on real \emph{firefighter} and fake \emph{soldier} videos (uncorrelated). Model 1 correctly classifies all real frames by attending to multiple regions indicative of subtle forensic cues. In contrast, Model 2 misclassifies all real frames as fake, fixating primarily on soldier crowds. These results clearly show that when real and fake content are uncorrelated, the model resorts to semantic biases, \emph{e.g.} classifying “soldier” content as fake, rather than detecting genuine artifacts. These results further highlight the necessity of content-correlated videos for training reliable detectors.

\vspace{0.5mm}\noindent\rev{\textbf{Effect of Video Encoding}.~Although most real and fake videos in DecepTIV are encoded with H.264 at similar quality settings, their encoding is not fully identical, since they originate from different sources (Table~\ref{table:video_properties} in Appendix~\ref{sec:generator_details}). To verify that detectors do not exploit residual differences in coding properties, we follow the practice of FaceForensics++ \cite{rossler2019faceforensics++} and create an encoding-matched version of DecepTIV, in which all real and fake videos are re-encoded with an identical pipeline (libx264, preset medium, CRF 23). We then repeat the cross-generator evaluation for Xception, F3Net, FTCN, DeMamba, and TuneTIV-Global under two settings, using the same training configuration and checkpoint selection as in Table \ref{table:cross_generator_evaluation}: training and testing on the re-encoded videos, and training on the original videos and testing on the re-encoded ones. As shown in Table \ref{table:encoding}, the effect of re-encoding depends on the detector: the average AUC decreases by only $0.042$ for TuneTIV-Global and by $0.054$ and $0.065$ for DeMamba and FTCN, with larger decreases for Xception and F3Net ($0.108$ and $0.117$). The reduction is concentrated on the I2V generators, whose content is closest to that of the real videos, while performance on the T2V generators is largely preserved. The reduction is largest for Xception and F3Net. Since compression is known to hide manipulation traces and degrade detection performance \cite{rossler2019faceforensics++}, this suggests that these two detectors rely more strongly on such traces than the other detectors. Notably, for these detectors, models trained on the original videos outperform models retrained on the re-encoded videos when tested on re-encoded data, which is inconsistent with a learned coding shortcut and indicates that the reduction stems mainly from compression attenuating generation traces. TuneTIV-Global remains the best-performing detector in both settings, with an average AUC decrease of only $0.042$ under matched encoding. We release the encoding-matched version of DecepTIV alongside the original dataset.}

\begin{table*}[t]
\centering
\caption{\rev{Performance (AUC) of detectors under the cross-generator scenario using the encoding-matched (c23) version of DecepTIV, where all real and fake videos are re-encoded with an identical pipeline (libx264, CRF 23). Detectors are trained on videos from all generators in the training set. Values in red denote the change in average AUC with respect to training and testing on the original videos (Table \ref{table:cross_generator_evaluation}).}}
\label{table:encoding}
\resizebox{1.0\textwidth}{!}{%
\rc
\begin{tabular}{llcccccccccc}
\toprule
Train $\rightarrow$ Test & Model & CogV-T2V & CogV-I2V & Wan2.1 & Luma & Gen3 & Veo3-T2V & Veo3-I2V & Sora2-T2V & Sora2-I2V & Avg. \\
\midrule
\multirow{5}{*}{c23 $\rightarrow$ c23}
 & Xception       & $0.944$ & $0.742$ & $0.985$ & $0.925$ & $0.785$ & $0.895$ & $0.658$ & $0.956$ & $0.767$ & $0.851$ {\textcolor{red!60!black}{\scriptsize $-0.108$}} \\
 & F3Net          & $0.913$ & $0.704$ & $0.975$ & $0.874$ & $0.756$ & $0.806$ & $0.765$ & $0.952$ & $0.759$ & $0.834$ {\textcolor{red!60!black}{\scriptsize $-0.117$}} \\
 & FTCN           & $0.984$ & $0.782$ & $0.981$ & $0.925$ & $0.942$ & $0.902$ & $0.585$ & $0.994$ & $0.838$ & $0.881$ {\textcolor{red!60!black}{\scriptsize $-0.065$}} \\
 & DeMamba        & $0.980$ & $0.754$ & $0.984$ & $0.880$ & $0.902$ & $0.866$ & $0.621$ & $0.975$ & $0.863$ & $0.870$ {\textcolor{red!60!black}{\scriptsize $-0.054$}} \\
 & TuneTIV-Global & $0.997$ & $0.879$ & $0.992$ & $0.962$ & $0.949$ & $0.921$ & $0.753$ & $0.993$ & $0.933$ & $\mathbf{0.931}$ {\textcolor{red!60!black}{\scriptsize $-0.042$}} \\
\midrule
\multirow{5}{*}{original $\rightarrow$ c23}
 & Xception       & $0.958$ & $0.793$ & $0.971$ & $0.932$ & $0.910$ & $0.959$ & $0.890$ & $0.943$ & $0.837$ & $0.910$ {\textcolor{red!60!black}{\scriptsize $-0.049$}} \\
 & F3Net          & $0.948$ & $0.811$ & $0.954$ & $0.910$ & $0.826$ & $0.906$ & $0.854$ & $0.942$ & $0.831$ & $0.887$ {\textcolor{red!60!black}{\scriptsize $-0.064$}} \\
 & FTCN           & $0.995$ & $0.906$ & $0.947$ & $0.820$ & $0.937$ & $0.861$ & $0.679$ & $0.977$ & $0.888$ & $0.889$ {\textcolor{red!60!black}{\scriptsize $-0.057$}} \\
 & DeMamba        & $0.984$ & $0.826$ & $0.988$ & $0.770$ & $0.953$ & $0.764$ & $0.553$ & $0.984$ & $0.909$ & $0.859$ {\textcolor{red!60!black}{\scriptsize $-0.065$}} \\
 & TuneTIV-Global & $0.997$ & $0.924$ & $0.992$ & $0.898$ & $0.984$ & $0.852$ & $0.726$ & $0.993$ & $0.920$ & $\mathbf{0.921}$ {\textcolor{red!60!black}{\scriptsize $-0.052$}} \\
\bottomrule
\end{tabular}%
}
\end{table*}

\section{Conclusions and Ethical Considerations} \label{sec:conclusions}

\noindent\textbf{Conclusions}.~In this paper, we introduced \textbf{DecepTIV}, a large-scale fake video detection dataset containing videos generated by SOTA T2V/I2V models.~Unlike existing datasets, our generation pipeline produces realistic and security-relevant fake videos based on real video content, crucial for training reliable detectors, and remains adaptable to emerging T2V/I2V models. We evaluated \rev{14 existing detectors} on DecepTIV across four  real-world settings, showing that detecting T2V/I2V videos is still challenging in cross-generator and perturbed scenarios, underscoring the dataset’s relevance. Cross-dataset experiments showed that detectors trained on DecepTIV generalize well to external domains. \rev{While DecepTIV currently covers three semantic categories, these results suggest that training on content-correlated real and fake videos is adequate for generalizing to unseen semantic categories. Moreover, our generation pipeline allows the dataset to be readily extended to new categories in future work.} Finally, our baseline TuneTIV outperformed all other detectors across nearly all experiments.

\vspace{1mm}\noindent\textbf{Ethics Statement}. { The dataset was created in accordance with YouTube’s fair use guidelines\footnote{https://support.google.com/youtube/answer/9783148}. From each video, only short segments ($\sim$ $10s$) were extracted, and used in a transformative manner, solely for non-commercial research purposes.~The clips are drawn from factual or publicly available content and do not affect the copyright holders’ ability to monetize or distribute their original material. \rev{Nevertheless, a subset of the real videos contains identifiable individuals whose consent to the use of their images for training fake video detectors has not been collected, which may affect the usability of these videos in light of AI and data protection regulations. To limit the use of the real videos, the dataset is released under a CC BY-NC 4.0 license that restricts its use to non-commercial research.}}

\appendices

\section{Generator Details, \rev{Hyperparameters and Video Properties}}
\label{sec:generator_details}

To aid in the reproducibility of the video generations, we provide the hyperparameters of the implemented generators, the specific versions used and their date of release in Table \ref{table:hyperparameters_and_versions_of_generators}. Due to the complexity and number of model-specific hyperparameters, only the main sampling parameters are reported here. For full details, please refer to the associated configuration files in the public repositories of EasyAnimate-T2V/I2V \cite{xu2024easyanimate}, Open-Sora \cite{opensora}, HunyuanVideo \cite{kong2024hunyuanvideo}, and DynamiCrafter \cite{xing2024dynamicrafter}. The remaining generators are implemented either through the diffusers library \cite{Diffusers}  (SVD \cite{blattmann2023stable}, CogVideo-T2V/I2V \cite{hong2022cogvideo}, and Wan2.1 \cite{wang2025wan}) or through their respective Python APIs (Gen3 \cite{Runway-Gen3}, Luma \cite{Luma}, Veo3 \cite{Veo3} and Sora2 \cite{Sora_2}). \rev{In addition, Table \ref{table:video_properties} reports the properties of all real and fake videos. Real clips were re-encoded with libx264 (CRF 22) during clip extraction, while fake videos were written by each open-source generator’s default video writer or kept as returned by the commercial APIs.}

\begin{table}[tb]
\caption{Generator hyperparameters, the respective versions used, and their date of release.}
\label{table:hyperparameters_and_versions_of_generators}

\resizebox{0.85\columnwidth}{!}{
\centering
\begin{tabular}{l|ll|lll}
\toprule
\textbf{Generator}       & \textbf{Version}                & \begin{tabular}[c]{@{}l@{}}\textbf{Date} \\ \textbf{Released}\end{tabular} & \begin{tabular}[c]{@{}l@{}}\textbf{Inference} \\ \textbf{Steps}\end{tabular} & \begin{tabular}[c]{@{}l@{}}\textbf{Guidance} \\ \textbf{Scale}\end{tabular} & \textbf{Seed} \\ \midrule
EasyAnimate-T2V \cite{xu2024easyanimate} & EasyAnimateV5.1-12B    & 21/1/2025                                                & 50                                                         & 6.0                                                       & 143  \\
EasyAnimate-I2V \cite{xu2024easyanimate} & EasyAnimateV5.1-12B    & 21/1/2025                                                & 50                                                         & 6.0                                                       & 143  \\
SVD \cite{blattmann2023stable}             & SVD-XT                 & 21/11/2023                                               & 25                                                         & -                                                         & 42   \\
Open-Sora \cite{opensora}       & Open-Sora 1.2          & 17/6/2024                                                & 50                                                         & 7.0                                                       & 1024 \\
HunyuanVideo \cite{kong2024hunyuanvideo}    & Hunyuan-Video-t2v-720p & 3/12/2024                                                & 30                                                         & 6.0                                                       & 42   \\
DynamiCrafter \cite{xing2024dynamicrafter}   & DynamiCrafter1024      & 5/2/2024                                                 & 50                                                         & 7.5                                                       & 123  \\
CogVideo-T2V \cite{hong2022cogvideo}    & CogVideoX-5B           & 27/8/2024                                                & 50                                                         & 6.0                                                       & 42   \\
CogVideo-I2V \cite{hong2022cogvideo}    & CogVideoX-5B-I2V       & 19/9/2024                                                & 50                                                         & 6.0                                                       & 42   \\
Wan2.1 \cite{wang2025wan}          & Wan2.1-T2V-1.3B        & 3/3/2025                                                 & 50                                                         & 5.0                                                       & 42   \\
Gen3 \cite{Runway-Gen3}            & Gen3a\_Turbo           & 16/9/2024                                                & -                                                          & -                                                         & -    \\
Luma \cite{Luma}            & Ray-Flash-2            & 15/1/2025                                                & -                                                          & -                                                         & -    \\  
Veo3-T2V \cite{Veo3}        & Veo-3.1-fast-generate-preview & 15/10/2025                                               & -                                                          & -                                                         & -    \\
Veo3-I2V \cite{Veo3}         & Veo-3.1-fast-generate-preview & 15/10/2025                                               & -                                                          & -                                                         & -    \\
Sora2-T2V \cite{Sora_2}       & Sora 2                        & 30/9/2025                                                & -                                                          & -                                                         & -    \\
Sora2-I2V \cite{Sora_2}       & Sora 2                        & 30/9/2025                                                & -                                                          & -                                                         & -    \\ \bottomrule
\end{tabular}}
\end{table}

\begin{table}[t]
\centering
\caption{\rev{Properties of the real and fake videos in DecepTIV. All videos are stored in MP4 containers.}}
\label{table:video_properties}
\resizebox{0.85\columnwidth}{!}{%
\rc
\begin{tabular}{lcccc}
\toprule
Video source & Codec & Quality setting & Resolution & FPS \\
\midrule
Real  & H.264 & CRF 22 & 480p--1080p & 15--30 \\

HunyuanVideo & H.264 & CRF 23 & $624 \times 832$ & 24 \\
Open-Sora & MPEG-4 Part 2 / H.264 & -- / 1024\,kbps & $848 \times 480$ & 24 \\
EasyAnimate-T2V & H.264 & CRF 23 & $1008 \times 576$ & 16 \\
EasyAnimate-I2V & H.264 & CRF 23 & $1008 \times 576$ & 16 \\
DynamiCrafter & H.264 & CRF 10 & $1024 \times 576$ & 8 \\
SVD & H.264 & CRF 23 & $1024 \times 576$ & 8 \\
CogVideo-T2V & H.264 & CRF 23 & $720 \times 480$ & 8 \\
CogVideo-I2V & H.264 & CRF 23 & $720 \times 480$ & 8 \\
Wan2.1 & H.264 & CRF 23 & $832 \times 480$ & 15 \\
Luma & H.264 & CRF 18 & $1280 \times 720$ & 24 \\
Gen3 & H.264 & CRF 18 & $1280 \times 768$ & 24 \\
Veo3-T2V / I2V & H.264 & Provider default$^{*}$ & $1280 \times 720$ & 24 \\
Sora2-T2V / I2V & H.264 & CRF 15 / CRF 23 & $720 \times 1280$ & 30 \\
\bottomrule
\end{tabular}%
}
\vspace{2pt}
\begin{flushleft}
\footnotesize\rc
$^{*}$ Encoded by Google's own H.264 encoder, which does not expose its quality settings.
\end{flushleft}
\end{table}

\section{Detector Implementation Details}
\label{sec:detector_details}

\begin{table*}[t]
\caption{Training configurations and implementation details for the detectors used in our experiments.}
\label{table:detector_implementation_details}
\centering
\resizebox{0.85\linewidth}{!}{
\begin{tabular}{lllllll}
\toprule
Training Config.        & FTCN \cite{zheng2021exploring}, DeMamba \cite{chen2024demamba}                                                   & TALL \cite{xu2023tall}                                                        & UNITE \cite{kundu2025towards}  & \rev{SAGA \cite{kundu2026saga}}                                                  & UniversalFD \cite{ojha2023towards}                                                    & \begin{tabular}[c]{@{}l@{}}Other Detectors \cite{tan2019efficientnet,afchar2018mesonet,chollet2017xception,liu2021swin,liu2021spatial,qian2020thinking},\\ TuneTIV Variants\end{tabular}                                                  \\ \midrule
Input Image Resolution  & {[}224,224{]}        & {[}224,224{]}    & {[}224,224{]}        & \rev{{[}224,224{]}}     & {[}224,224{]}        & {[}256,256{]}                                                                \\
Weight Initialization   & ImageNet Pre-trained & \rev{ImageNet-22K Pre-trained}           & ImageNet Pre-trained & \rev{WebLI Pre-trained} & ImageNet Pre-trained & ImageNet Pre-trained                                                         \\
Optimizer               & Adam                 & Adam             & Adam                 & \rev{Adam}              & Adam                 & Adam                                                                         \\
Loss                    & BCE                  & BCE              & BCE                  & \rev{BCE}               & BCE                  & BCE                                                                          \\
Base Learning Rate      & 2e-6                 & 1e-5             & 2e-4                 & \rev{2e-4}              & 2e-4                 & 2e-4                                                                         \\
Optimizer Momentum      & B1=0.9, B2=0.999     & B1=0.9, B2=0.999 & B1=0.9, B2=0.999     & \rev{B1=0.9, B2=0.999}  & B1=0.9, B2=0.999     & B1=0.9, B2=0.999                                                             \\
Batch Size              & 16                   & 16               & 16                   & \rev{16}                & 32                   & 32                                                                           \\
Training Epochs         & 10                   & 20               & 20                   & \rev{10}                & 10                   & 10                                                                           \\
Learning Rate Scheduler & None                 & None             & None                 & \rev{None}              & None                 & None                                                                         \\                  \bottomrule
\end{tabular}}
\end{table*}

Additional detector implementation details and training configurations, are given in Table \ref{table:detector_implementation_details}. 
For full details on model specific parameters, please refer to the configuration files in the public repositories of EfficientNet-B4 \cite{tan2019efficientnet}, MesoInception4 \cite{afchar2018mesonet}, Xception \cite{chollet2017xception}, UniversalFD \cite{ojha2023towards}, F3Net \cite{qian2020thinking}, SPSL \cite{liu2021spatial}, AEROBLADE \cite{ricker2024aeroblade}, \rev{STALL \cite{ben2026training}}, FTCN \cite{zheng2021exploring}, TALL \cite{xu2023tall}, DeMamba \cite{chen2024demamba}. The code for the detectors UNITE \rev{and SAGA} is not publicly available and has been therefore implemented by us. Note that for Swin-Transformer, we use the model implementation provided in the Timm Library \cite{timm}. \rev{For the detector STALL, we use the real training videos of DecepTIV as the reference real distribution.}

\section{Extra Details and Experiments on Perturbed Videos}
\label{sec:perturbation_details}

\begin{figure}[tb]
    \centering
    \includegraphics[width=0.80\columnwidth]{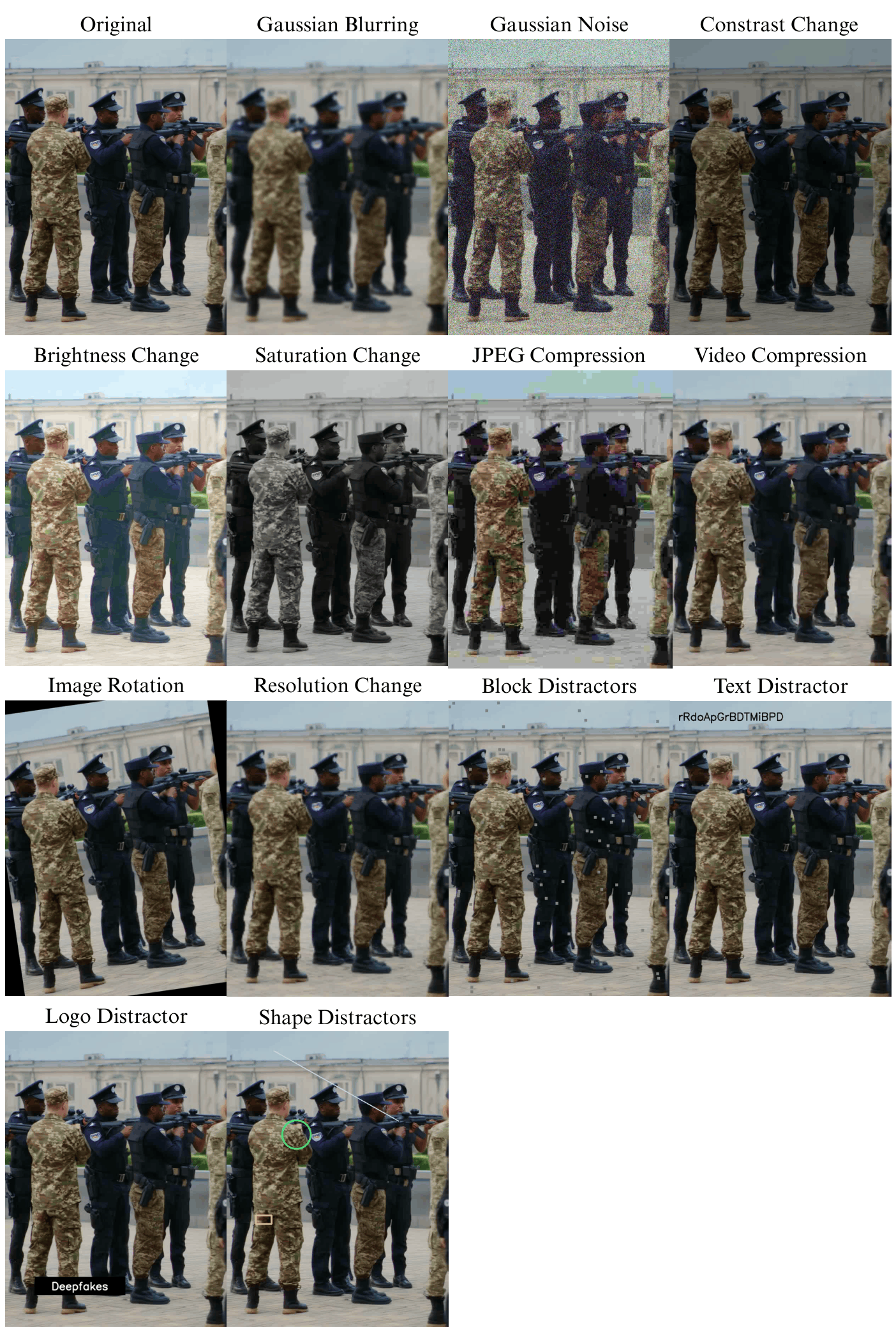}
    
    \caption{Visualizations of the perturbations applied in the DecepTIV dataset. The temporal perturbations: random frame drop and frame rate change are not shown in this figure.}
    \label{fig:perturbations}
\end{figure}

\begin{figure*}
    \centering
    \includegraphics[width=0.8\linewidth]{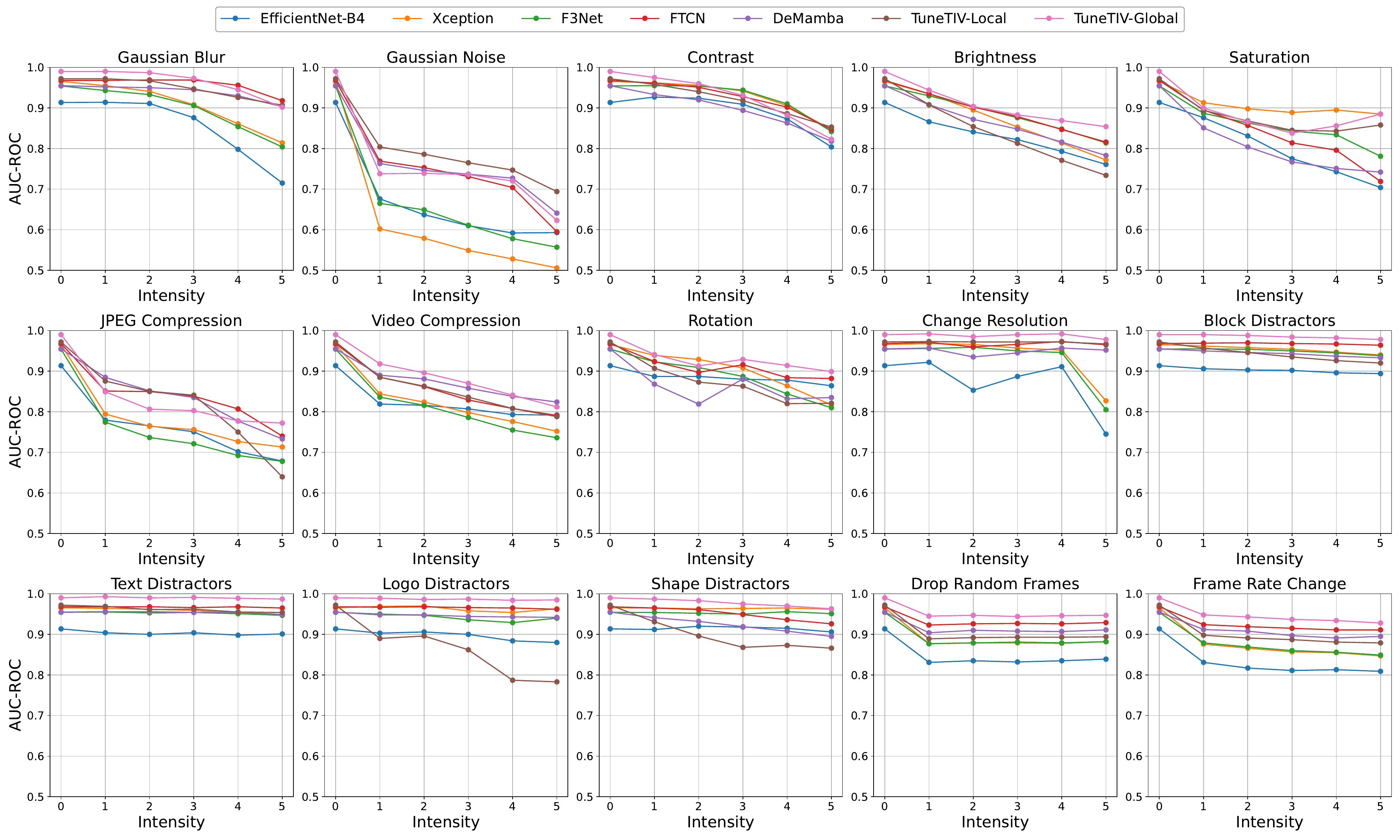}
    \caption{AUC performance of detectors under increasing levels of a given perturbation.}
    \label{fig:fine_grained_pert_all_AUC}
\end{figure*}

\noindent\textbf{Extra Details on Perturbed Dataset}.~Below,  we provide comprehensive implementation details on the perturbations used to construct the perturbed version of our dataset. The intensity of each perturbation is controlled by relevant distortion parameters, which are sampled randomly from predefined ranges to introduce variability across videos. Furthermore, visual examples of the perturbations are shown in Fig. \ref{fig:perturbations}.
\begin{itemize}
\item \textbf{Gaussian Blur:} We apply a Gaussian blur with a square kernel of size $k \times k$, where $k$ is an odd integer randomly chosen from the range $[15, 22]$. The standard deviation $\sigma$ is set to $k / 6$, \rev{following DeeperForensics-1.0 \cite{jiang2020deeperforensics}}.

\item \textbf{Gaussian Noise:} Additive Gaussian noise is applied to the YCbCr representation of each frame. Noise is sampled from a normal distribution scaled by a random standard deviation in the range $[0.001, 0.05]$, and added to all channels before converting back to RGB.

\item \textbf{Contrast:} The contrast of each frame is adjusted by scaling pixel values by a factor uniformly sampled from the interval $[0.475, 0.600]$.

\item \textbf{Brightness:} \rev{Brightness is increased in the HSV color space by adding a random integer in the range $[90, 120]$ to the V channel, following ImageNet-C \cite{ImagenetC}. Decreases in brightness are covered by the contrast perturbation.}

\item \textbf{Saturation:} Saturation is adjusted in the YCbCr space by scaling the chrominance channels (Cb and Cr) using a random factor from $[0.1, 0.3]$.

\item \textbf{JPEG Compression:} \rev{Each frame is encoded and decoded with the JPEG codec using OpenCV’s imencode and imdecode functions \cite{OpenCV}, with a quality factor randomly selected from the range $[7, 25]$, following ImageNet-C \cite{ImagenetC}.}

\item \textbf{Video Compression :} We apply H.264 compression using FFmpeg \cite{ffmpeg} with a constant rate factor (CRF) randomly selected from the range $[35, 40]$.

\item \textbf{Rotation:} Frames are rotated by a random angle between $[10,  20]$ using OpenCV's \texttt{warpAffine} function \cite{OpenCV}.

\item \textbf{Change of Resolution:} Each frame is downscaled by a factor randomly selected from the range $[0.25, 0.40]$, and then upscaled back to its original dimensions.

\item \textbf{Block Distractors:} Small $8 \times 8$ pixel gray blocks are added to random positions in each frame. The number of blocks is set equal to a random integer between $[48,  80]$.

\item \textbf{Text Distractors:} A random text string is overlaid onto the frames at a random position. The number of text elements is randomly chosen from the range $[7, 35]$.

\item \textbf{Logo Distractors:} A logo image is overlaid at a random position in the frames. The logo size is proportional to a parameter sampled in $[40, 120]$.

\item \textbf{Shape Distractors:} Random geometric shapes (\emph{e.g.}, circles, rectangles, and lines) are drawn on the frames at a random position. The number of such shapes is sampled from $[6, 10]$.

\item \textbf{Drop Random Frames:} A fraction of frames from the original video is removed to simulate temporal discontinuities. The drop fraction is randomly selected from the range $[0.1, 0.5]$, and the remaining frames are kept in their original order.

\item \textbf{Frame Rate Change:} The frame rate of the video is altered by duplicating each frame a fixed number of times. The duplication factor is randomly sampled from the range $[4, 10]$, effectively slowing down the video and introducing temporal redundancy.
\end{itemize}
The first eight perturbations are categorized as Augmentations, the next four as Distractors, and the final two as Temporal Tamperings. To construct the perturbed dataset, augmentations are applied $80\%$ of the time, while distractors and temporal tamperings are applied $10\%$ of the time each.

\vspace{0.5mm}\noindent\textbf{Fine-Grained Perturbation Experiments}.~In this subsection, we present additional fine-grained perturbation experiments, analyzing detector performance across five levels of increasing perturbation intensity. This setting allows us to quantify which perturbations affect performance the most. The distortion parameters corresponding to each level (from mild to severe) for every perturbation are as follows: Gaussian Blur [$7$, $9$, $13$, $17$, $21$], Gaussian Noise [$0.001$, $0.002$, $0.005$, $0.01$, $0.05$], Contrast [$0.85$, $0.725$, $0.6$, $0.475$, $0.35$], Brightness [$30$, $60$, $90$, $120$, $150$], Saturation [$0.4$, $0.3$, $0.2$, $0.1$, $0.0$], JPEG Compression \rev{[$25$, $18$, $15$, $10$, $7$]}, Video Compression [$30$, $32$, $35$, $38$, $40$], Rotation [$5$, $10$, $15$, $20$, $25$], Change of Resolution [$0.8$, $0.65$, $0.40$, $0.35$, $0.20$], Block Distractors [$16$, $32$, $48$, $64$, $80$], Text Distractors [$7$, $14$, $21$, $28$, $35$], Logo Distractors [$40$, $60$, $80$, $100$, $120$], Shape Distractors [$2$, $4$, $6$, $8$, $10$], Drop Random Frames [$0.1$, $0.2$, $0.3$, $0.4$, $0.5$], and Frame Rate Change [$2$, $4$, $6$, $8$, $10$]. Note that these ranges are wider than those reported for the perturbed dataset. This choice is intentional, as here we aim to stress-test the detectors under challenging perturbations. 

Fig. \ref{fig:fine_grained_pert_all_AUC} presents the results of the fine-grained perturbation experiments. We observe that Gaussian noise leads to the most significant degradation in performance, whereas the distractor-based perturbations have a negligible effect. Temporal perturbations cause a minor performance drop at the lowest intensity level, but further increases in perturbation intensity do not result in additional degradation. Overall, these results provide valuable insights into the robustness of synthetic video detection under specific perturbation types.

\section{Additional Evaluation Results}
\label{sec:additional_evaluations}

\begin{table*}[]
\caption{Additional performance metrics (EER and AP) of detectors under the cross-generator scenario, where detectors are trained on videos from all
generators in the training set. The Avg. columns denote the average of the EER and AP scores.}
\label{table:cross_generator_evaluation_extra}
\centering
\resizebox{0.70\textwidth}{!}{
\begin{tabular}{llllllllllllll}
\toprule
\textbf{Model} & \textbf{Architecture} & \textbf{Type} & \textbf{Metric} & \textbf{CogV-T2V} & \textbf{CogV-I2V} & \textbf{Wan2.1} & \textbf{Luma} & \textbf{Gen3} & \textbf{Veo3-T2V} & \textbf{Veo3-I2V} & \textbf{Sora2-T2V} & \textbf{Sora2-I2V} & \textbf{Avg.} \\ \midrule
\multirow{2}{*}{EfficientNet-B4 \cite{tan2019efficientnet}} & \multirow{2}{*}{CNN} & \multirow{2}{*}{Image} & EER & $0.081$ & $0.210$ & $0.055$ & $0.229$ & $0.181$ & $0.218$ & $0.335$ & $0.071$ & $0.176$ & $0.173$ \\
& & & AP & $0.985$ & $0.901$ & $0.990$ & $0.838$ & $0.855$ & $0.849$ & $0.684$ & $0.977$ & $0.877$ & $0.884$ \\ \midrule
\multirow{2}{*}{MesoInception4 \cite{afchar2018mesonet}} & \multirow{2}{*}{CNN} & \multirow{2}{*}{Image} & EER & $0.247$ & $0.448$ & $0.151$ & $0.289$ & $0.459$ & $0.411$ & $0.398$ & $0.337$ & $0.488$ & $0.359$ \\
& & & AP & $0.901$ & $0.697$ & $0.928$ & $0.719$ & $0.513$ & $0.583$ & $0.581$ & $0.695$ & $0.500$ & $0.680$ \\ \midrule
\multirow{2}{*}{Xception \cite{chollet2017xception}} & \multirow{2}{*}{CNN} & \multirow{2}{*}{Image} & EER & $0.070$ & $0.161$ & $0.069$ & $0.101$ & $0.074$ & $0.056$ & $0.120$ & $0.086$ & $0.190$ & $0.103$ \\
& & & AP & $0.989$ & $0.939$ & $0.982$ & $0.965$ & $0.975$ & $0.988$ & $0.950$ & $0.974$ & $0.879$ & $0.960$ \\ \midrule
\multirow{2}{*}{SwinT \cite{liu2021swin}} & \multirow{2}{*}{\begin{tabular}[c]{@{}l@{}}Swin\\ Transformer\end{tabular}} & \multirow{2}{*}{Image} & EER & $0.121$ & $0.298$ & $0.066$ & $0.197$ & $0.309$ & $0.190$ & $0.321$ & $0.151$ & $0.226$ & $0.209$ \\
& & & AP & $0.977$ & $0.848$ & $0.984$ & $0.885$ & $0.741$ & $0.906$ & $0.745$ & $0.936$ & $0.850$ & $0.875$ \\ \midrule
\multirow{2}{*}{UniversalFD \cite{ojha2023towards}} & \multirow{2}{*}{CLIP-ViT} & \multirow{2}{*}{Image} & EER & $0.081$ & $0.214$ & $0.059$ & $0.046$ & $0.127$ & $0.086$ & $0.308$ & $0.058$ & $0.281$ & $0.140$ \\
& & & AP & $0.989$ & $0.917$ & $0.986$ & $0.991$ & $0.946$ & $0.978$ & $0.778$ & $0.987$ & $0.772$ & $0.927$ \\ \midrule
\multirow{2}{*}{F3Net \cite{qian2020thinking}} & \multirow{2}{*}{CNN} & \multirow{2}{*}{Frequency} & EER & $0.075$ & $0.154$ & $0.085$ & $0.100$ & $0.109$ & $0.081$ & $0.144$ & $0.075$ & $0.183$ & $0.112$ \\
& & & AP & $0.985$ & $0.943$ & $0.972$ & $0.953$ & $0.947$ & $0.967$ & $0.935$ & $0.979$ & $0.882$ & $0.951$ \\ \midrule
\multirow{2}{*}{SPSL \cite{liu2021spatial}} & \multirow{2}{*}{CNN} & \multirow{2}{*}{Frequency} & EER & $0.078$ & $0.179$ & $0.064$ & $0.120$ & $0.097$ & $0.085$ & $0.085$ & $0.045$ & $0.097$ & $0.094$ \\
& & & AP & $0.968$ & $0.915$ & $0.965$ & $0.930$ & $0.947$ & $0.949$ & $0.903$ & $0.972$ & $0.940$ & $0.943$ \\ \midrule
\multirow{2}{*}{AEROBLADE \cite{ricker2024aeroblade}} & \multirow{2}{*}{Diffusion} & \multirow{2}{*}{AD} & EER & $0.568$ & $0.577$ & $0.535$ & $0.432$ & $0.481$ & $0.521$ & $0.504$ & $0.576$ & $0.553$ & $0.527$ \\
& & & AP & $0.699$ & $0.668$ & $0.570$ & $0.590$ & $0.546$ & $0.601$ & $0.598$ & $0.588$ & $0.542$ & $0.600$ \\ \midrule
\multirow{2}{*}{\rev{STALL \cite{ben2026training}}} & \multirow{2}{*}{\rev{DINOv3 ViT}} & \multirow{2}{*}{\rev{AD}} & \rev{EER} & \rev{$0.282$} & \rev{$0.512$} & \rev{$0.360$} & \rev{$0.306$} & \rev{$0.469$} & \rev{$0.331$} & \rev{$0.511$} & \rev{$0.343$} & \rev{$0.465$} & \rev{$0.398$} \\
& & & \rev{AP} & \rev{$0.881$} & \rev{$0.665$} & \rev{$0.716$} & \rev{$0.763$} & \rev{$0.534$} & \rev{$0.755$} & \rev{$0.511$} & \rev{$0.738$} & \rev{$0.528$} & \rev{$0.676$} \\ \midrule
\multirow{2}{*}{FTCN \cite{zheng2021exploring}} & \multirow{2}{*}{\begin{tabular}[c]{@{}l@{}}Temporal\\ Transformer\end{tabular}} & \multirow{2}{*}{Video} & EER & $0.022$ & $0.089$ & $0.083$ & $0.176$ & $0.053$ & $0.118$ & $0.263$ & $0.039$ & $0.133$ & $0.108$ \\
& & & AP & $0.999$ & $0.980$ & $0.969$ & $0.898$ & $0.986$ & $0.942$ & $0.831$ & $0.990$ & $0.907$ & $0.945$ \\ \midrule
\multirow{2}{*}{TALL \cite{xu2023tall}} & \multirow{2}{*}{\begin{tabular}[c]{@{}l@{}}Swin\\ Transformer\end{tabular}} & \multirow{2}{*}{Video} & EER & \rev{$0.121$} & \rev{$0.211$} & \rev{$0.112$} & \rev{$0.142$} & \rev{$0.168$} & \rev{$0.255$} & \rev{$0.209$} & \rev{$0.175$} & \rev{$0.283$} & \rev{$0.186$} \\
 & & & AP & \rev{$0.971$} & \rev{$0.925$} & \rev{$0.963$} & \rev{$0.929$} & \rev{$0.906$} & \rev{$0.813$} & \rev{$0.882$} & \rev{$0.902$} & \rev{$0.767$} & \rev{$0.896$} \\ \midrule
\multirow{2}{*}{UNITE \cite{kundu2025towards}} & \multirow{2}{*}{\begin{tabular}[c]{@{}l@{}}Video\\ Transformer\end{tabular}} & \multirow{2}{*}{Video} & EER & $0.186$ & $0.324$ & $0.179$ & $0.225$ & $0.322$ & $0.305$ & $0.319$ & $0.192$ & $0.397$ & $0.272$ \\
& & & AP & $0.941$ & $0.843$ & $0.906$ & $0.849$ & $0.749$ & $0.779$ & $0.767$ & $0.899$ & $0.621$ & $0.817$ \\ \midrule
\multirow{2}{*}{DeMamba \cite{chen2024demamba}} & \multirow{2}{*}{Mamba} & \multirow{2}{*}{Video} & EER & $0.037$ & $0.139$ & $0.039$ & $0.217$ & $0.051$ & $0.177$ & $0.378$ & $0.033$ & $0.109$ & $0.131$ \\
& & & AP & $0.995$ & $0.960$ & $0.993$ & $0.854$ & $0.986$ & $0.881$ & $0.722$ & $0.993$ & $0.944$ & $0.925$ \\ \midrule
\multirow{2}{*}{\rev{SAGA BIN-L \cite{kundu2026saga}}} & \multirow{2}{*}{\rev{\begin{tabular}[c]{@{}l@{}}Video\\ Transformer\end{tabular}}} & \multirow{2}{*}{\rev{Video}} & \rev{EER} & \rev{$0.089$} & \rev{$0.239$} & \rev{$0.057$} & \rev{$0.072$} & \rev{$0.130$} & \rev{$0.145$} & \rev{$0.257$} & \rev{$0.129$} & \rev{$0.261$} & \rev{$0.153$} \\
& & & \rev{AP} & \rev{$0.978$} & \rev{$0.892$} & \rev{$0.978$} & \rev{$0.974$} & \rev{$0.934$} & \rev{$0.899$} & \rev{$0.816$} & \rev{$0.927$} & \rev{$0.774$} & \rev{$0.908$} \\ \midrule
\multirow{2}{*}{TuneTIV-Local} & \multirow{2}{*}{CLIP-ViT} & \multirow{2}{*}{Image} & EER & $0.039$ & $0.145$ & $0.035$ & $0.065$ & $0.078$ & $0.078$ & $0.250$ & $0.066$ & $0.280$ & $0.115$ \\
& & & AP & $0.996$ & $0.952$ & $0.995$ & $0.986$ & $0.974$ & $0.974$ & $0.841$ & $0.984$ & $0.792$ & $0.944$ \\ \midrule
\multirow{2}{*}{TuneTIV-Global} & \multirow{2}{*}{CLIP-ViT} & \multirow{2}{*}{Image} & EER & $0.014$ & $0.057$ & $0.023$ & $0.100$ & $0.016$ & $0.125$ & $0.196$ & $0.013$ & $0.086$ & $\textbf{0.070}$ \\
& & & AP & $0.999$ & $0.991$ & $0.998$ & $0.965$ & $0.999$ & $0.959$ & $0.892$ & $0.998$ & $0.969$ & $\textbf{0.975}$ \\ \bottomrule
\end{tabular}}
\end{table*}
\begin{table*}[]
\caption{Additional performance metrics (EER and AP) of detectors under perturbed video cross-generator scenario. The Avg. columns denote the average of the EER and AP scores. The red numbers indicate the decrease in performance due to the
perturbations.}
\label{table:perturbed_video_evaluation_extra}
\centering
\resizebox{0.70\linewidth}{!}{
\begin{tabular}{ll*{10}{>{\rc}l}}
\toprule
\textbf{Model} & \textbf{Metric} & {\color{black}\textbf{CogV-T2V}} & {\color{black}\textbf{CogV-I2V}} & {\color{black}\textbf{Wan2.1}} & {\color{black}\textbf{Luma}} & {\color{black}\textbf{Gen3}} & {\color{black}\textbf{Veo3-T2V}} & {\color{black}\textbf{Veo3-I2V}} & {\color{black}\textbf{Sora2-T2V}} & {\color{black}\textbf{Sora2-I2V}} & {\color{black}\textbf{Avg.}} \\ \midrule
\multirow{2}{*}{EfficientNet-B4 \cite{tan2019efficientnet}} & EER & $0.245$ & $0.377$ & $0.153$ & $0.416$ & $0.418$ & $0.461$ & $0.489$ & $0.238$ & $0.333$ & $0.348$ \textcolor{red!60!black}{\scriptsize$+0.175$}  \\
                                 & AP  & $0.862$ & $0.730$ & $0.886$ & $0.563$ & $0.525$ & $0.514$ & $0.490$ & $0.777$ & $0.661$ & $0.668$ \textcolor{red!60!black}{\scriptsize$-0.216$}  \\ \midrule
\multirow{2}{*}{MesoInception4 \cite{afchar2018mesonet}}  & EER & $0.304$ & $0.459$ & $0.210$ & $0.343$ & $0.503$ & $0.464$ & $0.455$ & $0.351$ & $0.498$ & $0.399$ \textcolor{red!60!black}{\scriptsize$+0.040$}  \\
                                 & AP  & $0.858$ & $0.694$ & $0.870$ & $0.687$ & $0.499$ & $0.569$ & $0.554$ & $0.677$ & $0.510$ & $0.658$ \textcolor{red!60!black}{\scriptsize$-0.022$}  \\ \midrule
\multirow{2}{*}{Xception \cite{chollet2017xception}}        & EER & $0.268$ & $0.418$ & $0.191$ & $0.311$ & $0.342$ & $0.368$ & $0.335$ & $0.282$ & $0.347$ & $0.318$ \textcolor{red!60!black}{\scriptsize$+0.215$}  \\
                                 & AP  & $0.886$ & $0.740$ & $0.902$ & $0.774$ & $0.741$ & $0.751$ & $0.730$ & $0.831$ & $0.711$ & $0.785$ \textcolor{red!60!black}{\scriptsize$-0.175$}  \\ \midrule
\multirow{2}{*}{SwinT \cite{liu2021swin}}           & EER & $0.239$ & $0.392$ & $0.134$ & $0.390$ & $0.474$ & $0.444$ & $0.418$ & $0.284$ & $0.322$ & $0.344$ \textcolor{red!60!black}{\scriptsize$+0.135$}  \\
                                 & AP  & $0.913$ & $0.758$ & $0.939$ & $0.653$ & $0.494$ & $0.531$ & $0.574$ & $0.821$ & $0.753$ & $0.715$ \textcolor{red!60!black}{\scriptsize$-0.160$}  \\ \midrule
\multirow{2}{*}{UniversalFD \cite{ojha2023towards}}     & EER & $0.220$ & $0.433$ & $0.187$ & $0.186$ & $0.327$ & $0.238$ & $0.433$ & $0.161$ & $0.392$ & $0.286$ \textcolor{red!60!black}{\scriptsize$+0.146$}  \\
                                 & AP  & $0.901$ & $0.721$ & $0.891$ & $0.866$ & $0.719$ & $0.833$ & $0.585$ & $0.911$ & $0.613$ & $0.782$ \textcolor{red!60!black}{\scriptsize$-0.145$}  \\ \midrule
\multirow{2}{*}{F3Net \cite{qian2020thinking}}           & EER & $0.258$ & $0.388$ & $0.183$ & $0.314$ & $0.391$ & $0.364$ & $0.391$ & $0.277$ & $0.355$   & $0.325$ \textcolor{red!60!black}{\scriptsize$+0.213$} \\
                                 & AP  & $0.901$ & $0.775$ & $0.907$ & $0.791$ & $0.693$ & $0.725$ & $0.672$ & $0.856$ & $0.709$ & $0.781$ \textcolor{red!60!black}{\scriptsize$-0.170$}  \\ \midrule
\multirow{2}{*}{SPSL \cite{liu2021spatial}}            & EER & $0.260$ & $0.353$ & $0.210$ & $0.336$ & $0.350$ & $0.382$ & $0.428$ & $0.226$ & $0.284$ & $0.314$ \textcolor{red!60!black}{\scriptsize$+0.220$}  \\
                                 & AP  & $0.914$ & $0.807$ & $0.913$ & $0.755$ & $0.719$ & $0.668$ & $0.607$ & $0.883$ & $0.803$ & $0.785$ \textcolor{red!60!black}{\scriptsize$-0.158$}  \\ \midrule
\multirow{2}{*}{AEROBLADE \cite{ricker2024aeroblade}}       & EER & $0.564$ & $0.559$ & $0.532$ & $0.494$ & $0.522$ & $0.521$ & $0.536$ & $0.578$ & $0.573$ & $0.542$ \textcolor{red!60!black}{\scriptsize$+0.015$}  \\
                                 & AP  & $0.693$ & $0.683$ & $0.582$ & $0.524$ & $0.515$ & $0.578$ & $0.585$ & $0.588$ & $0.525$ & $0.586$ \textcolor{red!60!black}{\scriptsize$-0.014$}  \\ \midrule
\multirow{2}{*}{\rev{STALL \cite{ben2026training}}}       & \rev{EER} & $0.352$ & $0.502$ & $0.383$ & $0.319$ & $0.468$ & $0.350$ & $0.499$ & $0.364$ & $0.465$ & $0.411$ \textcolor{red!60!black}{\scriptsize$+0.013$}  \\
                                 & \rev{AP}  & $0.819$ & $0.671$ & $0.673$ & $0.710$ & $0.522$ & $0.707$ & $0.508$ & $0.686$ & $0.511$ & $0.645$ \textcolor{red!60!black}{\scriptsize$-0.031$}  \\ \midrule
\multirow{2}{*}{FTCN \cite{zheng2021exploring}}            & EER & $0.126$ & $0.255$ & $0.200$ & $0.336$ & $0.318$ & $0.350$ & $0.456$ & $0.176$ & $0.266$  & $\textbf{0.276}$ \textcolor{red!60!black}{\scriptsize$+0.168$}  \\
                                 & AP  & $0.968$ & $0.879$ & $0.871$ & $0.681$ & $0.756$ & $0.638$ & $0.558$ & $0.909$ & $0.789$ & $0.783$ \textcolor{red!60!black}{\scriptsize$-0.162$} \\ \midrule
\multirow{2}{*}{TALL \cite{xu2023tall}} & EER & $0.333$ & $0.421$ & $0.256$ & $0.328$ & $0.343$ & $0.414$ & $0.379$ & $0.343$ & $0.419$ & $0.359$ \textcolor{red!60!black}{\scriptsize$+0.173$} \\
 & AP & $0.855$ & $0.747$ & $0.833$ & $0.763$ & $0.710$ & $0.621$ & $0.682$ & $0.738$ & $0.612$ & $0.729$ \textcolor{red!60!black}{\scriptsize$-0.167$} \\ \midrule
\multirow{2}{*}{UNITE \cite{kundu2025towards}}           & EER & $0.302$ & $0.448$ & $0.273$ & $0.329$ & $0.431$ & $0.360$ & $0.428$ & $0.263$ & $0.458$ & $0.366$ \textcolor{red!60!black}{\scriptsize$+0.094$} \\
                                 & AP  & $0.864$ & $0.721$ & $0.783$ & $0.750$ & $0.594$ & $0.706$ & $0.614$ & $0.820$ & $0.544$ & $0.711$ \textcolor{red!60!black}{\scriptsize$-0.106$} \\ \midrule
\multirow{2}{*}{DeMamba \cite{chen2024demamba}}         & EER & $0.171$ & $0.333$ & $0.124$ & $0.371$ & $0.326$ & $0.394$ & $0.539$ & $0.192$ & $0.324$ & $0.308$ \textcolor{red!60!black}{\scriptsize$+0.177$} \\
                                 & AP  & $0.955$ & $0.830$ & $0.949$ & $0.633$ & $0.779$ & $0.581$ & $0.469$ & $0.915$ & $0.757$ & $0.763$ \textcolor{red!60!black}{\scriptsize$-0.162$} \\ \midrule
\multirow{2}{*}{\rev{SAGA BIN-L \cite{kundu2026saga}}}         & \rev{EER} & $0.261$ & $0.423$ & $0.176$ & $0.280$ & $0.369$ & $0.344$ & $0.447$ & $0.220$ & $0.374$ & $0.322$ \textcolor{red!60!black}{\scriptsize$+0.169$} \\
                                 & \rev{AP}  & $0.862$ & $0.726$ & $0.879$ & $0.752$ & $0.682$ & $0.649$ & $0.564$ & $0.834$ & $0.656$ & $0.734$ \textcolor{red!60!black}{\scriptsize$-0.174$} \\ \midrule
\multirow{2}{*}{TuneTIV-Local}   & EER & $0.260$ & $0.430$ & $0.200$ & $0.275$ & $0.328$ & $0.323$ & $0.401$ & $0.180$ & $0.422$ & $0.313$ \textcolor{red!60!black}{\scriptsize$+0.198$} \\
                                 & AP  & $0.889$ & $0.723$ & $0.883$ & $0.791$ & $0.739$ & $0.744$ & $0.611$ & $0.903$ & $0.639$ & $0.769$ \textcolor{red!60!black}{\scriptsize$-0.175$} \\ \midrule
\multirow{2}{*}{TuneTIV-Global}  & EER & $0.135$ & $0.298$ & $0.130$ & $0.353$ & $0.330$ & $0.395$ & $0.483$ & $0.210$ & $0.340$ & $0.297$ \textcolor{red!60!black}{\scriptsize$+0.227$} \\
                                 & AP  & $0.966$ & $0.865$ & $0.936$ & $0.700$ & $0.789$ & $0.642$ & $0.505$ & $0.907$ & $0.779$ & $\textbf{0.788}$ \textcolor{red!60!black}{\scriptsize$-0.187$} \\ \bottomrule
\end{tabular}}
\end{table*}

In this section we provide extra evaluation metrics such as Equal Error Rate (EER) and Average Precision (AP). We also conduct ablation studies on the number of visual prompts $n$ \rev{and the number of Transformer layers $N$} used for our baselines.

Table \ref{table:cross_generator_evaluation_extra} summarizes the EER and AP scores for the cross-generator evaluation (detectors trained on all 6 generators from the training set), while Table \ref{table:perturbed_video_evaluation_extra} presents the same metrics under the perturbed video setting. The observed trends are consistent with those reported in Section~\ref{sec:evaluation_and_analysis}. In particular, perturbations applied to the testing videos significantly degrade performance: for most detectors, EER increases by more than $0.15$, and AP decreases by a similar margin. Overall, these additional results further underscore the importance of our perturbed dataset and evaluation protocol in promoting the development of more robust detection models.

\begin{figure*}
    \centering
    \includegraphics[width=1.0\linewidth]{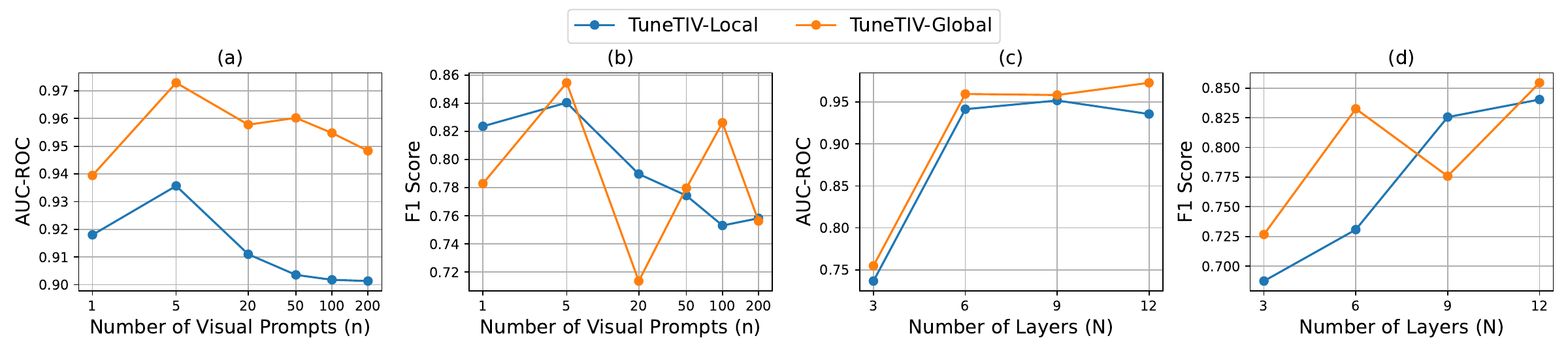}
    \caption{\rev{Effect of the number of visual prompts $n$ (a, b) and the number of Transformer layers $N$ (c, d) on the average generalization performance of TuneTIV-Local and TuneTIV-Global. (a), (c): AUC-ROC; (b), (d): F1 score.}}
    \label{fig:ablation_studies}
\end{figure*}

In the first ablation study, we vary the number of visual prompts $n \in \{1, 5, 20, 50, 100, 200\}$ for both TuneTIV variants in the cross-generator scenario (\rev{Fig. \ref{fig:ablation_studies} (a) and (b)}). For both variants, $n = 5$ yields the highest AUC and F1 score, while larger values reduce generalization, particularly in terms of F1 score. We therefore adopt $n = 5$ in all experiments. Interestingly, TuneTIV-Global achieves a higher AUC than TuneTIV-Local for every $n$, despite having more trainable parameters, which might intuitively increase the risk of overfitting. We hypothesize that this is because inserting visual prompts at every Transformer layer allows the detector to acquire hierarchical, task-specific cues that interact with intermediate representations via self-attention.

\rev{We further vary the number of Transformer layers $N \in \{3, 6, 9, 12\}$, using only the first $N$ pretrained layers of the CLIP ViT-B/16 backbone with $n = 5$ (Fig. \ref{fig:ablation_studies} (c) and (d)). With 3 layers, performance drops substantially, whereas from 6 layers onwards the AUC remains stable for both variants and the F1 score is more sensitive to $N$. The full backbone ($N = 12$) yields the highest F1 score for both variants and the highest AUC for TuneTIV-Global, and is used in all experiments. TuneTIV-Global outperforms TuneTIV-Local in AUC for every N, consistent with our hypothesis above.}

\section{Cross-Dataset Generalization Experiment}\label{sec:cross_dataset_experiment}

In this section, we provide additional details and more comprehensive experimental results for our cross-dataset generalization experiments. As described in Section~\ref{sec:evaluation_and_analysis}, we evaluate detectors trained on DecepTIV against fake and real videos from three external datasets: Vahdati \emph{et al.} \cite{vahdati2024beyond}, GenVideo \cite{chen2024demamba}, and GenVidBench \cite{ni2025genvidbench}.

For each dataset, we use the fake videos of all generators included in its test set (listed in Tables \ref{table:DecepTIV_tested_on_Vahdati}, \ref{table:DecepTIV_tested_on_GenVideo}, \ref{table:DecepTIV_tested_on_GenVidBench}), together with its real videos, which are sourced from Video-ACID \cite{hosler2019video}, MSR-VTT \cite{xu2016msr} and Vript \cite{yang2024vript}, respectively.

For this experiment, we train EfficientNet-B4 \cite{tan2019efficientnet}, Xception \cite{chollet2017xception}, F3Net \cite{qian2020thinking}, FTCN \cite{zheng2021exploring}, \rev{TALL \cite{xu2023tall}, UNITE \cite{kundu2025towards}}, DeMamba \cite{chen2024demamba}, \rev{SAGA \cite{kundu2026saga}}, TuneTIV-Local, and TuneTIV-Global using all six generators in the DecepTIV training set. For testing, we randomly sample $400$ fake videos from each generator and $400$ real videos for Vahdati \emph{et al}., and $700$ videos of each class for GenVideo and GenVidBench.

\begin{table}[t]
\caption{Performance of detectors trained on \emph{DecepTIV} and tested on the dataset of Vahdati \emph{et al}. The Avg. columns denote the average of the AUC, F1 scores, and fake class accuracies.}
\label{table:DecepTIV_tested_on_Vahdati}
\centering
\resizebox{0.9\columnwidth}{!}{
\begin{tabular}{lllllllll|l}

\toprule
\textbf{Model}                   & \textbf{Metric} & \textbf{CogV} & \textbf{Luma} & \textbf{Pika} & \textbf{SVD} & \textbf{VC} & \textbf{VC-v2} & \textbf{Avg.}  & \textbf{Real}                               \\ \midrule
\multirow{3}{*}{EfficientNet-B4 \cite{tan2019efficientnet}} & AUC & $0.857$ & $0.817$ & $0.809$ & $0.916$ & $0.852$ & $0.952$ & $0.867$ & - \\
                                 & F1  & $0.801$ & $0.268$ & $0.609$ & $0.837$ & $0.365$ & $0.792$ & $0.612$ & - \\
                                 & ACC & $0.838$ & $0.714$ & $0.752$ & $0.955$ & $0.816$ & $0.990$ & $0.844$ & $0.748$ \\ \midrule
\multirow{3}{*}{Xception \cite{chollet2017xception}}        & AUC & $0.175$ & $0.789$ & $0.927$ & $0.947$ & $0.814$ & $0.981$ & $0.772$ & - \\
                                 & F1  & $0.098$ & $0.237$ & $0.654$ & $0.806$ & $0.300$ & $0.735$ & $0.472$ & - \\
                                 & ACC & $0.070$ & $0.821$ & $0.979$ & $0.987$ & $0.842$ & $1.000$ & $0.783$ & $0.642$ \\ \midrule
\multirow{3}{*}{F3Net \cite{qian2020thinking}}           & AUC & $0.159$ & $0.792$ & $0.949$ & $0.956$ & $0.825$ & $0.983$ & $0.777$ & - \\
                                 & F1  & $0.066$ & $0.260$ & $0.691$ & $0.828$ & $0.327$ & $0.759$ & $0.488$ & - \\
                                 & ACC & $0.045$ & $0.821$ & $1.000$ & $0.994$ & $0.842$ & $1.000$ & $0.784$ & $0.685$ \\ \midrule
\multirow{3}{*}{FTCN \cite{zheng2021exploring}}            & AUC & $0.959$ & $0.872$ & $0.923$ & $0.992$ & $0.763$ & $0.978$ & $0.915$ & - \\
                                 & F1  & $0.905$ & $0.343$ & $0.738$ & $0.910$ & $0.135$ & $0.865$ & $0.649$ & - \\
                                 & ACC & $0.948$ & $0.643$ & $0.830$ & $0.994$ & $0.184$ & $0.990$ & $0.765$ & $\textbf{0.853}$ \\ \midrule
\multirow{3}{*}{\rev{TALL \cite{xu2023tall}}} & \rev{AUC} & \rev{$0.891$} & \rev{$0.712$} & \rev{$0.932$} & \rev{$0.913$} & \rev{$0.966$} & \rev{$0.937$} & \rev{$0.892$} & \rev{-} \\
 & \rev{F1} & \rev{$0.771$} & \rev{$0.214$} & \rev{$0.638$} & \rev{$0.786$} & \rev{$0.328$} & \rev{$0.708$} & \rev{$0.574$} & \rev{-} \\
 & \rev{ACC} & \rev{$0.953$} & \rev{$0.786$} & \rev{$0.986$} & \rev{$0.983$} & \rev{$1.000$} & \rev{$0.980$} & \rev{$0.948$} & \rev{$0.480$} \\ \midrule
\multirow{3}{*}{\rev{UNITE \cite{kundu2025towards}}}            & \rev{AUC} & \rev{$0.923$} & \rev{$0.684$} & \rev{$0.860$} & \rev{$0.871$} & \rev{$0.880$} & \rev{$0.857$} & \rev{$0.846$} & \rev{-} \\
                                 & \rev{F1}  & \rev{$0.759$} & \rev{$0.201$} & \rev{$0.574$} & \rev{$0.745$} & \rev{$0.276$} & \rev{$0.649$} & \rev{$0.534$} & \rev{-} \\
                                 & \rev{ACC} & \rev{$0.993$} & \rev{$0.857$} & \rev{$0.936$} & \rev{$0.963$} & \rev{$0.947$} & \rev{$0.934$} & \rev{$0.939$} & \rev{$0.377$} \\ \midrule
\multirow{3}{*}{DeMamba \cite{chen2024demamba}}         & AUC & $0.963$ & $0.884$ & $0.903$ & $0.993$ & $0.815$ & $0.981$ & $0.923$ & - \\
                                 & F1  & $0.919$ & $0.400$ & $0.749$ & $0.901$ & $0.331$ & $0.848$ & $0.691$ & - \\
                                 & ACC & $0.995$ & $0.857$ & $0.887$ & $1.000$ & $0.553$ & $0.990$ & $0.880$ & $0.830$ \\ \midrule
\multirow{3}{*}{\rev{SAGA BIN-L \cite{kundu2026saga}}}         & \rev{AUC} & \rev{$0.982$} & \rev{$0.944$} & \rev{$0.989$} & \rev{$0.989$} & \rev{$0.990$} & \rev{$0.984$} & \rev{$0.980$} & \rev{-} \\
                                 & \rev{F1}  & \rev{$0.894$} & \rev{$0.431$} & \rev{$0.805$} & \rev{$0.894$} & \rev{$0.533$} & \rev{$0.851$} & \rev{$0.734$} & \rev{-} \\
                                 & \rev{ACC} & \rev{$1.000$} & \rev{$0.929$} & \rev{$1.000$} & \rev{$1.000$} & \rev{$1.000$} & \rev{$1.000$} & \rev{$0.988$} & \rev{$0.787$} \\ \midrule
\multirow{3}{*}{TuneTIV-Local}   & AUC & $0.935$ & $0.824$ & $0.973$ & $0.871$ & $0.970$ & $0.956$ & $0.922$ & - \\
                                 & F1  & $0.759$ & $0.179$ & $0.533$ & $0.696$ & $0.235$ & $0.616$ & $0.503$ & - \\
                                 & ACC & $0.990$ & $0.964$ & $1.000$ & $0.958$ & $1.000$ & $1.000$ & $0.985$ & $0.383$ \\ \midrule
\multirow{3}{*}{TuneTIV-Global}  & AUC & $0.983$ & $0.975$ & $0.990$ & $0.999$ & $0.991$ & $0.999$ & $\textbf{0.990}$ & - \\
                                 & F1  & $0.921$ & $0.448$ & $0.800$ & $0.900$ & $0.514$ & $0.852$ & $\textbf{0.739}$ & - \\
                                 & ACC & $1.000$ & $1.000$ & $0.993$ & $1.000$ & $0.974$ & $1.000$ & $\textbf{0.994}$ & $0.828$ \\ \bottomrule
\end{tabular}}
\end{table}

\begin{table}[t]
\caption{Performance of detectors trained on \emph{DecepTIV} and tested on GenVideo. The Avg. columns denote the average of the AUC, F1 scores, and fake class accuracies.}
\label{table:DecepTIV_tested_on_GenVideo}
\centering
\resizebox{0.9\linewidth}{!}{
\begin{tabular}{llllllllllll|l}
\toprule
\textbf{Model}                    & \textbf{Metric} & \textbf{\begin{tabular}[c]{@{}l@{}}Morph\\ Studio\end{tabular}} & \textbf{Gen2} & \textbf{HotShot} & \textbf{Lavie} & \textbf{Show-1} & \textbf{\begin{tabular}[c]{@{}l@{}}Moon\\ Valley\end{tabular}} & \textbf{VC} & \textbf{\begin{tabular}[c]{@{}l@{}}Model\\ Scope\end{tabular}} & \textbf{\begin{tabular}[c]{@{}l@{}}Wild\\ Scrape\end{tabular}} & \textbf{Avg.}  & \textbf{Real}  \\ \midrule
\multirow{3}{*}{EfficientNet-B4 \cite{tan2019efficientnet}}  & AUC             & $0.996$ & $0.804$ & $0.912$ & $0.947$ & $0.874$ & $0.937$ & $0.988$ & $0.652$ & $0.887$ & $0.889$ & - \\
                                  & F1              & $0.936$ & $0.682$ & $0.834$ & $0.886$ & $0.766$ & $0.869$ & $0.932$ & $0.489$ & $0.816$ & $0.801$ & - \\
                                  & ACC             & $0.999$ & $0.587$ & $0.813$ & $0.903$ & $0.706$ & $0.885$ & $0.991$ & $0.367$ & $0.783$ & $0.782$ & $\textbf{0.864}$ \\ \midrule
\multirow{3}{*}{Xception \cite{chollet2017xception}}         & AUC             & $0.977$ & $0.902$ & $0.650$ & $0.841$ & $0.782$ & $0.974$ & $0.975$ & $0.796$ & $0.765$ & $0.851$ & - \\
                                  & F1              & $0.860$ & $0.811$ & $0.594$ & $0.765$ & $0.720$ & $0.845$ & $0.854$ & $0.723$ & $0.710$ & $0.765$ & - \\
                                  & ACC             & $0.990$ & $0.894$ & $0.554$ & $0.813$ & $0.737$ & $0.987$ & $0.977$ & $0.743$ & $0.721$ & $0.824$ & $0.689$ \\ \midrule
\multirow{3}{*}{F3Net \cite{qian2020thinking}}            & AUC             & $0.960$ & $0.872$ & $0.613$ & $0.787$ & $0.734$ & $0.959$ & $0.968$ & $0.732$ & $0.749$ & $0.819$ & - \\
                                  & F1              & $0.768$ & $0.735$ & $0.598$ & $0.700$ & $0.691$ & $0.756$ & $0.768$ & $0.675$ & $0.671$ & $0.707$ & - \\
                                  & ACC             & $0.981$ & $0.914$ & $0.671$ & $0.847$ & $0.830$ & $0.997$ & $0.981$ & $0.801$ & $0.794$ & $0.869$ & $0.427$ \\ \midrule
\multirow{3}{*}{FTCN \cite{zheng2021exploring}}             & AUC             & $0.999$ & $0.948$ & $0.831$ & $0.969$ & $0.966$ & $0.986$ & $0.997$ & $0.848$ & $0.874$ & $0.935$ & - \\
                                  & F1              & $0.899$ & $0.867$ & $0.753$ & $0.883$ & $0.882$ & $0.881$ & $0.898$ & $0.774$ & $0.803$ & $0.849$ & - \\
                                  & ACC             & $1.000$ & $0.937$ & $0.739$ & $0.969$ & $0.966$ & $0.986$ & $0.999$ & $0.773$ & $0.821$ & $0.910$ & $0.776$ \\ \midrule
\multirow{3}{*}{\rev{TALL \cite{xu2023tall}}} & \rev{AUC} & \rev{$0.902$} & \rev{$0.658$} & \rev{$0.579$} & \rev{$0.795$} & \rev{$0.872$} & \rev{$0.903$} & \rev{$0.920$} & \rev{$0.775$} & \rev{$0.637$} & \rev{$0.782$} & \rev{-} \\
 & \rev{F1} & \rev{$0.729$} & \rev{$0.651$} & \rev{$0.599$} & \rev{$0.708$} & \rev{$0.729$} & \rev{$0.716$} & \rev{$0.733$} & \rev{$0.697$} & \rev{$0.609$} & \rev{$0.686$} & \rev{-} \\
 & \rev{ACC} & \rev{$0.977$} & \rev{$0.821$} & \rev{$0.729$} & \rev{$0.933$} & \rev{$0.976$} & \rev{$0.995$} & \rev{$0.984$} & \rev{$0.910$} & \rev{$0.774$} & \rev{$0.900$} & \rev{$0.297$} \\ \midrule
\multirow{3}{*}{\rev{UNITE \cite{kundu2025towards}}}          & \rev{AUC}             & \rev{$0.822$} & \rev{$0.701$} & \rev{$0.621$} & \rev{$0.731$} & \rev{$0.745$} & \rev{$0.804$} & \rev{$0.801$} & \rev{$0.787$} & \rev{$0.703$} & \rev{$0.746$} & \rev{-} \\
                                  & \rev{F1}              & \rev{$0.717$} & \rev{$0.670$} & \rev{$0.651$} & \rev{$0.692$} & \rev{$0.698$} & \rev{$0.688$} & \rev{$0.710$} & \rev{$0.710$} & \rev{$0.658$} & \rev{$0.688$} & \rev{-} \\
                                  & \rev{ACC}             & \rev{$0.957$} & \rev{$0.861$} & \rev{$0.826$} & \rev{$0.906$} & \rev{$0.917$} & \rev{$0.941$} & \rev{$0.941$} & \rev{$0.941$} & \rev{$0.871$} & \rev{$0.907$} & \rev{$0.289$} \\ \midrule
\multirow{3}{*}{DeMamba \cite{chen2024demamba}}          & AUC             & $0.999$ & $0.966$ & $0.834$ & $0.960$ & $0.987$ & $0.997$ & $0.998$ & $0.799$ & $0.887$ & $0.936$ & - \\
                                  & F1              & $0.864$ & $0.857$ & $0.772$ & $0.844$ & $0.861$ & $0.851$ & $0.864$ & $0.724$ & $0.795$ & $0.826$ & - \\
                                  & ACC             & $1.000$ & $0.986$ & $0.826$ & $0.960$ & $0.994$ & $1.000$ & $1.000$ & $0.746$ & $0.867$ & $0.931$ & $0.686$ \\ \midrule
\multirow{3}{*}{\rev{SAGA BIN-L \cite{kundu2026saga}}}          & \rev{AUC}             & \rev{$0.955$} & \rev{$0.924$} & \rev{$0.922$} & \rev{$0.923$} & \rev{$0.940$} & \rev{$0.954$} & \rev{$0.952$} & \rev{$0.950$} & \rev{$0.899$} & \rev{$0.935$} & \rev{-} \\
                                  & \rev{F1}              & \rev{$0.903$} & \rev{$0.881$} & \rev{$0.884$} & \rev{$0.877$} & \rev{$0.894$} & \rev{$0.891$} & \rev{$0.902$} & \rev{$0.900$} & \rev{$0.850$} & \rev{$\textbf{0.887}$} & \rev{-} \\
                                  & \rev{ACC}             & \rev{$0.970$} & \rev{$0.926$} & \rev{$0.931$} & \rev{$0.919$} & \rev{$0.951$} & \rev{$0.967$} & \rev{$0.967$} & \rev{$0.964$} & \rev{$0.881$} & \rev{$0.942$} & \rev{$0.786$} \\ \midrule
\multirow{3}{*}{TuneTIV-Local} & AUC             & $0.985$ & $0.976$ & $0.686$ & $0.838$ & $0.824$ & $0.980$ & $0.979$ & $0.965$ & $0.884$ & $0.902$ & - \\
                                  & F1              & $0.826$ & $0.826$ & $0.635$ & $0.743$ & $0.746$ & $0.810$ & $0.826$ & $0.821$ & $0.777$ & $0.779$ & - \\
                                  & ACC             & $0.990$ & $0.989$ & $0.654$ & $0.831$ & $0.837$ & $0.989$ & $0.990$ & $0.979$ & $0.893$ & $0.906$ & $0.594$ \\ \midrule
\multirow{3}{*}{TuneTIV-Global}    & AUC             & $0.998$ & $0.972$ & $0.820$ & $0.959$ & $0.959$ & $0.994$ & $0.996$ & $0.917$ & $0.841$ & $\textbf{0.939}$ & - \\
                                  & F1              & $0.829$ & $0.821$ & $0.749$ & $0.816$ & $0.819$ & $0.813$ & $0.828$ & $0.797$ & $0.745$ & $0.802$ & - \\
                                  & ACC             & $0.999$ & $0.983$ & $0.844$ & $0.973$ & $0.979$ & $1.000$ & $0.997$ & $0.934$ & $0.839$ & $\textbf{0.950}$ & $0.589$ \\ \bottomrule
\end{tabular}}
\end{table}

\begin{table}[]
\caption{Performance of detectors trained on \emph{DecepTIV} and tested on GenVidBench. The Avg. columns denote the average of the AUC, F1 scores, and fake class accuracies.}
\label{table:DecepTIV_tested_on_GenVidBench}
\centering
\resizebox{0.9\linewidth}{!}{
\begin{tabular}{lllllllllll|l}
\toprule
\textbf{Model}                    & \textbf{Metric} & \textbf{Pika} & \textbf{VC-v2} & \textbf{\begin{tabular}[c]{@{}l@{}}Model\\ Scope\end{tabular}} & \textbf{\begin{tabular}[c]{@{}l@{}}T2V-\\ Zero\end{tabular}} & \textbf{MuseV} & \textbf{SVD} & \textbf{CogV} & \textbf{Mora} & \textbf{Avg.}  & \textbf{Real}  \\ \midrule
\multirow{3}{*}{EfficientNet-B4 \cite{tan2019efficientnet}}  & AUC             & $0.933$ & $0.934$ & $0.598$ & $0.891$ & $0.880$ & $0.806$ & $0.733$ & $0.952$ & $0.841$ & - \\
                                  & F1              & $0.885$ & $0.885$ & $0.269$ & $0.823$ & $0.835$ & $0.656$ & $0.510$ & $0.900$ & $0.720$ & - \\
                                  & ACC             & $0.948$ & $0.949$ & $0.186$ & $0.836$ & $0.856$ & $0.583$ & $0.409$ & $0.977$ & $0.718$ & $\textbf{0.806}$ \\ \midrule
\multirow{3}{*}{Xception \cite{chollet2017xception}}         & AUC             & $0.971$ & $0.977$ & $0.729$ & $0.911$ & $0.925$ & $0.919$ & $0.230$ & $0.917$ & $0.822$ & - \\
                                  & F1              & $0.900$ & $0.903$ & $0.588$ & $0.848$ & $0.884$ & $0.873$ & $0.019$ & $0.860$ & $0.734$ & - \\
                                  & ACC             & $0.983$ & $0.989$ & $0.500$ & $0.883$ & $0.950$ & $0.930$ & $0.011$ & $0.906$ & $0.769$ & $0.800$ \\ \midrule
\multirow{3}{*}{F3Net \cite{qian2020thinking}}            & AUC             & $0.949$ & $0.977$ & $0.773$ & $0.907$ & $0.915$ & $0.928$ & $0.297$ & $0.912$ & $0.832$ & - \\
                                  & F1              & $0.883$ & $0.886$ & $0.655$ & $0.842$ & $0.869$ & $0.873$ & $0.041$ & $0.852$ & $0.738$ & - \\
                                  & ACC             & $0.983$ & $0.989$ & $0.606$ & $0.903$ & $0.956$ & $0.963$ & $0.026$ & $0.923$ & $0.793$ & $0.757$ \\ \midrule
\multirow{3}{*}{FTCN \cite{zheng2021exploring}}             & AUC             & $0.997$ & $0.989$ & $0.815$ & $0.965$ & $0.975$ & $0.911$ & $0.842$ & $0.963$ & $0.932$ & - \\
                                  & F1              & $0.896$ & $0.896$ & $0.696$ & $0.891$ & $0.893$ & $0.847$ & $0.774$ & $0.888$ & $0.848$ & - \\
                                  & ACC             & $1.000$ & $1.000$ & $0.657$ & $0.990$ & $0.994$ & $0.904$ & $0.777$ & $0.984$ & $0.913$ & $0.769$ \\ \midrule
\multirow{3}{*}{\rev{TALL \cite{xu2023tall}}} & \rev{AUC} & \rev{$0.868$} & \rev{$0.888$} & \rev{$0.363$} & \rev{$0.902$} & \rev{$0.679$} & \rev{$0.890$} & \rev{$0.677$} & \rev{$0.620$} & \rev{$0.736$} & \rev{-} \\
 & \rev{F1} & \rev{$0.759$} & \rev{$0.758$} & \rev{$0.385$} & \rev{$0.766$} & \rev{$0.685$} & \rev{$0.767$} & \rev{$0.676$} & \rev{$0.641$} & \rev{$0.680$} & \rev{-} \\
 & \rev{ACC} & \rev{$0.956$} & \rev{$0.954$} & \rev{$0.373$} & \rev{$0.970$} & \rev{$0.814$} & \rev{$0.973$} & \rev{$0.797$} & \rev{$0.737$} & \rev{$0.822$} & \rev{$0.437$} \\ \midrule
\multirow{3}{*}{\rev{UNITE \cite{kundu2025towards}}}          & \rev{AUC}             & \rev{$0.842$} & \rev{$0.753$} & \rev{$0.565$} & \rev{$0.715$} & \rev{$0.633$} & \rev{$0.672$} & \rev{$0.748$} & \rev{$0.634$} & \rev{$0.695$} & \rev{-} \\
                                  & \rev{F1}              & \rev{$0.724$} & \rev{$0.698$} & \rev{$0.626$} & \rev{$0.689$} & \rev{$0.670$} & \rev{$0.693$} & \rev{$0.711$} & \rev{$0.655$} & \rev{$0.685$} & \rev{-} \\
                                  & \rev{ACC}             & \rev{$0.971$} & \rev{$0.919$} & \rev{$0.780$} & \rev{$0.900$} & \rev{$0.863$} & \rev{$0.909$} & \rev{$0.946$} & \rev{$0.853$} & \rev{$0.893$} & \rev{$0.287$} \\ \midrule
\multirow{3}{*}{DeMamba \cite{chen2024demamba}}          & AUC             & $0.999$ & $0.987$ & $0.771$ & $0.942$ & $0.979$ & $0.910$ & $0.950$ & $0.953$ & $0.936$ & - \\
                                  & F1              & $0.901$ & $0.901$ & $0.570$ & $0.887$ & $0.895$ & $0.838$ & $0.885$ & $0.880$ & $0.845$ & - \\
                                  & ACC             & $1.000$ & $0.999$ & $0.486$ & $0.971$ & $0.987$ & $0.879$ & $0.967$ & $0.957$ & $0.906$ & $0.781$ \\ \midrule
\multirow{3}{*}{\rev{SAGA BIN-L \cite{kundu2026saga}}}          & \rev{AUC}             & \rev{$0.981$} & \rev{$0.960$} & \rev{$0.914$} & \rev{$0.983$} & \rev{$0.831$} & \rev{$0.870$} & \rev{$0.966$} & \rev{$0.955$} & \rev{$0.932$} & \rev{-} \\
                                  & \rev{F1}              & \rev{$0.860$} & \rev{$0.854$} & \rev{$0.837$} & \rev{$0.861$} & \rev{$0.775$} & \rev{$0.807$} & \rev{$0.857$} & \rev{$0.850$} & \rev{$0.838$} & \rev{-} \\
                                  & \rev{ACC}             & \rev{$0.999$} & \rev{$0.986$} & \rev{$0.953$} & \rev{$1.000$} & \rev{$0.837$} & \rev{$0.896$} & \rev{$0.991$} & \rev{$0.979$} & \rev{$\textbf{0.955}$} & \rev{$0.677$} \\ \midrule
\multirow{3}{*}{TuneTIV-Local} & AUC             & $0.963$ & $0.852$ & $0.372$ & $0.750$ & $0.817$ & $0.776$ & $0.654$ & $0.801$ & $0.748$ & - \\
                                  & F1              & $0.795$ & $0.765$ & $0.356$ & $0.720$ & $0.759$ & $0.744$ & $0.676$ & $0.753$ & $0.696$ & - \\
                                  & ACC             & $0.993$ & $0.933$ & $0.326$ & $0.847$ & $0.921$ & $0.891$ & $0.769$ & $0.910$ & $0.824$ & $0.494$ \\ \midrule
\multirow{3}{*}{TuneTIV-Global}    & AUC             & $0.997$ & $0.991$ & $0.887$ & $0.956$ & $0.956$ & $0.916$ & $0.865$ & $0.946$ & $\textbf{0.939}$ & -\\
                                  & F1              & $0.910$ & $0.910$ & $0.816$ & $0.890$ & $0.901$ & $0.871$ & $0.781$ & $0.880$ & $\textbf{0.870}$ & - \\
                                  & ACC             & $0.999$ & $0.999$ & $0.824$ & $0.959$ & $0.980$ & $0.923$ & $0.766$ & $0.939$ & $0.923$ & $0.804$ \\ \bottomrule
\end{tabular}}
\end{table}

Tables \ref{table:DecepTIV_tested_on_Vahdati}, \ref{table:DecepTIV_tested_on_GenVideo}, and \ref{table:DecepTIV_tested_on_GenVidBench} report AUC, F1, real video accuracy, and fake video accuracy for all detectors and fake video sources. The results demonstrate strong generalization across all three external datasets. In particular, the detectors FTCN, DeMamba, and TuneTIV-Global achieve average AUC scores above $90\%$ across all datasets, indicating that detectors trained on content-correlated real and fake videos can effectively capture forensic signals that generalize across different scene types and generator domains.

\section{Limitations and Future Plans}
\label{sec:limitation_and_future_work}

The primary limitation of DecepTIV is its focused semantic scope, consisting of three categories: firefighter, weather, and soldier. While broad-domain generalization remains an open challenge, this selection is strategic rather than incidental. First, these categories represent high-risk domains for misinformation (e.g., natural disasters, military conflicts) where detection is most socially urgent. Second, they were selected to span distinct visual modalities required for robust forensic training: Soldier scenes capture complex human dynamics and crowd behaviors; Firefighter scenes introduce volumetric obscurant regions like smoke and fire; and Weather scenes test temporal consistency across fluid dynamics (rain, flood) and high-frequency textures. Our cross-dataset experiments confirm that training on these physically diverse modalities yields detectors that generalize effectively even to unrelated semantic classes in external datasets.

\rev{Generating the current dataset required approximately 3,200 GPU hours on NVIDIA L40 GPUs for the open-source generators, plus the cost of accessing the APIs of the commercial generators; adding an extra category with 1,000 real videos would thus require approximately 1,070 GPU hours, plus the corresponding API costs.}

\rev{Moreover, the individuals appearing in a subset of the real videos have not consented to the use of their images for training fake video detectors, which may affect the usability of these videos in light of AI and data protection regulations (see the Ethics Statement in Section~\ref{sec:conclusions}).}

Looking forward, we view DecepTIV as a modular benchmark; our proposed generation pipeline is designed to be extensible, allowing future iterations to rapidly incorporate emerging T2V/I2V architectures and expand semantic coverage as the generative landscape evolves.

\section{Societal Impacts}
\label{sec:societal_impacts}

As generative models continue to improve in fidelity, scale, and accessibility, the spread of misinformation through synthetic media has become an increasingly important threat. We hope that our work will help counteract this societal challenge by proposing a dataset, a generation pipeline, and evaluation protocols specifically designed to test detectors in terms of generalization and robustness. That said, the development and release of detection technologies can also carry risks. For example, our video generation pipeline could potentially be used to generate fake videos for malicious purposes. To mitigate this risk, we release both the dataset and accompanying code under a CC BY-NC 4.0 license, which restricts usage to non-commercial, research-focused applications only.

\section*{Acknowledgments}

This work was supported by the EPSRC through the Mathematics of Systems II Centre for Doctoral Training (EP/S022244/1); by the Spanish Ministry of Science, Innovation and Universities through the Agencia Estatal de Investigación ATRAE Programme (Grant ATR2024-154513); and by the ARIS Research Programme P2-0250 and ARIS Research Project J2-50065.

\bibliographystyle{IEEEtran}
\bibliography{bibliography}

@inproceedings{vahdati2024beyond,
  title={Beyond deepfake images: Detecting ai-generated videos},
  author={Vahdati, Danial Samadi and Nguyen, Tai D and Azizpour, Aref and Stamm, Matthew C},
  booktitle={Proceedings of the IEEE/CVF Conference on Computer Vision and Pattern Recognition Workshops},
  pages={4397--4408},
  year={2024}
}

@article{chen2024demamba,
  title={Demamba: Ai-generated video detection on million-scale genvideo benchmark},
  author={Chen, Haoxing and Hong, Yan and Huang, Zizheng and Xu, Zhuoer and Gu, Zhangxuan and Li, Yaohui and Lan, Jun and Zhu, Huijia and Zhang, Jianfu and Wang, Weiqiang and others},
  journal={arXiv preprint arXiv:2405.19707},
  year={2024}
}

@article{chang2024matters,
  title={What Matters in Detecting AI-Generated Videos like Sora?},
  author={Chang, Chirui and Liu, Zhengzhe and Lyu, Xiaoyang and Qi, Xiaojuan},
  journal={arXiv preprint arXiv:2406.19568},
  year={2024}
}

@article{thies2019dneuraltextures,
  title={Deferred neural rendering: Image synthesis using neural textures},
  author={Thies, Justus and Zollh{\"o}fer, Michael and Nie{\ss}ner, Matthias},
  journal={Acm Transactions on Graphics (TOG)},
  volume={38},
  number={4},
  pages={1--12},
  year={2019},
  publisher={ACM New York, NY, USA}
}

@inproceedings{shiohara2022SBI,
  title={Detecting deepfakes with self-blended images},
  author={Shiohara, Kaede and Yamasaki, Toshihiko},
  booktitle={Proceedings of the IEEE/CVF conference on computer vision and pattern recognition},
  pages={18720--18729},
  year={2022}
}

@inproceedings{qian2020thinking,
  title={Thinking in frequency: Face forgery detection by mining frequency-aware clues},
  author={Qian, Yuyang and Yin, Guojun and Sheng, Lu and Chen, Zixuan and Shao, Jing},
  booktitle={European conference on computer vision},
  pages={86--103},
  year={2020},
  organization={Springer}
}

@inproceedings{wang2023dire,
  title={Dire for diffusion-generated image detection},
  author={Wang, Zhendong and Bao, Jianmin and Zhou, Wengang and Wang, Weilun and Hu, Hezhen and Chen, Hong and Li, Houqiang},
  booktitle={Proceedings of the IEEE/CVF International Conference on Computer Vision},
  pages={22445--22455},
  year={2023}
}

@inproceedings{rossler2019faceforensics++,
  title={Faceforensics++: Learning to detect manipulated facial images},
  author={Rossler, Andreas and Cozzolino, Davide and Verdoliva, Luisa and Riess, Christian and Thies, Justus and Nie{\ss}ner, Matthias},
  booktitle={Proceedings of the IEEE/CVF international conference on computer vision},
  pages={1--11},
  year={2019}
}

@inproceedings{he2021forgerynet,
  title={Forgerynet: A versatile benchmark for comprehensive forgery analysis},
  author={He, Yinan and Gan, Bei and Chen, Siyu and Zhou, Yichun and Yin, Guojun and Song, Luchuan and Sheng, Lu and Shao, Jing and Liu, Ziwei},
  booktitle={Proceedings of the IEEE/CVF conference on computer vision and pattern recognition},
  pages={4360--4369},
  year={2021}
}

@article{zhu2023genimage,
  title={Genimage: A million-scale benchmark for detecting ai-generated image},
  author={Zhu, Mingjian and Chen, Hanting and Yan, Qiangyu and Huang, Xudong and Lin, Guanyu and Li, Wei and Tu, Zhijun and Hu, Hailin and Hu, Jie and Wang, Yunhe},
  journal={Advances in Neural Information Processing Systems},
  volume={36},
  year={2023}
}

@article{yan2024df40,
  title={DF40: Toward Next-Generation Deepfake Detection},
  author={Yan, Zhiyuan and Yao, Taiping and Chen, Shen and Zhao, Yandan and Fu, Xinghe and Zhu, Junwei and Luo, Donghao and Yuan, Li and Wang, Chengjie and Ding, Shouhong and others},
  journal={Advances in Neural Information Processing Systems},
  volume = {37},
  year={2024}
}

@article{yan2023deepfakebench,
 title={DeepfakeBench: A Comprehensive Benchmark of Deepfake Detection},
 author = {Yan, Zhiyuan and Zhang, Yong and Yuan, Xinhang and Lyu, Siwei and Wu, Baoyuan},
 journal={Advances in Neural Information Processing Systems},
 volume = {36},
 year = {2023}
}

@misc{Sora_2,
  title = {Sora 2 is here.},
  howpublished = {\url{https://openai.com/index/sora-2/}},
  note = {Accessed: 2026-05-03}
}

@misc{Sora_2_example,
  title = {OpenAI’s Sora Makes Disinformation Extremely Easy and Extremely Real.},
  howpublished = {\url{https://www.nytimes.com/2025/10/03/technology/sora-openai-video-disinformation.html}},
  note = {Accessed: 2026-05-03}
}

@misc{Runway-Gen3,
  title = {Introducing Gen-3 Alpha: A New Frontier for Video Generation.},
  howpublished = {\url{https://runwayml.com/research/introducing-gen-3-alpha/}},
  note = {Accessed: 2026-05-03}
}

@misc{Veo3,
  title = {Veo},
  howpublished = {\url{https://deepmind.google/models/veo/}},
  note = {Accessed: 2026-05-03}
}

@inproceedings{xing2024dynamicrafter,
  title={Dynamicrafter: Animating open-domain images with video diffusion priors},
  author={Xing, Jinbo and Xia, Menghan and Zhang, Yong and Chen, Haoxin and Yu, Wangbo and Liu, Hanyuan and Liu, Gongye and Wang, Xintao and Shan, Ying and Wong, Tien-Tsin},
  booktitle={European Conference on Computer Vision},
  pages={399--417},
  year={2024},
  organization={Springer}
}

@article{kong2024hunyuanvideo,
  title={Hunyuanvideo: A systematic framework for large video generative models},
  author={Kong, Weijie and Tian, Qi and Zhang, Zijian and Min, Rox and Dai, Zuozhuo and Zhou, Jin and Xiong, Jiangfeng and Li, Xin and Wu, Bo and Zhang, Jianwei and others},
  journal={arXiv preprint arXiv:2412.03603},
  year={2024}
}

@misc{Luma,
  title = {Luma Ray2 Video Model},
  howpublished = {\url{https://lumalabs.ai/ray2}},
  note = {Accessed: 2026-05-03}
}

@misc{Pika,
  title = {Pika Art},
  howpublished = {\url{https://pika.art/}},
  note = {Accessed: 2026-05-03}
}

@article{ho2022video,
  title={Video diffusion models},
  author={Ho, Jonathan and Salimans, Tim and Gritsenko, Alexey and Chan, William and Norouzi, Mohammad and Fleet, David J},
  journal={Advances in Neural Information Processing Systems},
  volume={35},
  pages={8633--8646},
  year={2022}
}

@article{vaswani2017attention,
  title={Attention is all you need},
  author={Vaswani, Ashish and Shazeer, Noam and Parmar, Niki and Uszkoreit, Jakob and Jones, Llion and Gomez, Aidan N and Kaiser, {\L}ukasz and Polosukhin, Illia},
  journal={Advances in neural information processing systems},
  volume={30},
  year={2017}
}

@article{hong2022cogvideo,
  title={Cogvideo: Large-scale pretraining for text-to-video generation via transformers},
  author={Hong, Wenyi and Ding, Ming and Zheng, Wendi and Liu, Xinghan and Tang, Jie},
  journal={arXiv preprint arXiv:2205.15868},
  year={2022}
}

@article{blattmann2023stable,
  title={Stable video diffusion: Scaling latent video diffusion models to large datasets},
  author={Blattmann, Andreas and Dockhorn, Tim and Kulal, Sumith and Mendelevitch, Daniel and Kilian, Maciej and Lorenz, Dominik and Levi, Yam and English, Zion and Voleti, Vikram and Letts, Adam and others},
  journal={arXiv preprint arXiv:2311.15127},
  year={2023}
}

@article{opensora,
  title={Open-sora: Democratizing efficient video production for all},
  author={Zheng, Zangwei and Peng, Xiangyu and Yang, Tianji and Shen, Chenhui and Li, Shenggui and Liu, Hongxin and Zhou, Yukun and Li, Tianyi and You, Yang},
  journal={arXiv preprint arXiv:2412.20404},
  year={2024}
}

@article{xing2024survey,
  title={A survey on video diffusion models},
  author={Xing, Zhen and Feng, Qijun and Chen, Haoran and Dai, Qi and Hu, Han and Xu, Hang and Wu, Zuxuan and Jiang, Yu-Gang},
  journal={ACM Computing Surveys},
  volume={57},
  number={2},
  pages={1--42},
  year={2024},
  publisher={ACM New York, NY}
}

@inproceedings{afchar2018mesonet,
  title={Mesonet: a compact facial video forgery detection network},
  author={Afchar, Darius and Nozick, Vincent and Yamagishi, Junichi and Echizen, Isao},
  booktitle={2018 IEEE international workshop on information forensics and security (WIFS)},
  pages={1--7},
  year={2018},
  organization={IEEE}
}

@inproceedings{liu2021spatial,
  title={Spatial-phase shallow learning: rethinking face forgery detection in frequency domain},
  author={Liu, Honggu and Li, Xiaodan and Zhou, Wenbo and Chen, Yuefeng and He, Yuan and Xue, Hui and Zhang, Weiming and Yu, Nenghai},
  booktitle={Proceedings of the IEEE/CVF conference on computer vision and pattern recognition},
  pages={772--781},
  year={2021}
}

@inproceedings{luo2021generalizing,
  title={Generalizing face forgery detection with high-frequency features},
  author={Luo, Yuchen and Zhang, Yong and Yan, Junchi and Liu, Wei},
  booktitle={Proceedings of the IEEE/CVF conference on computer vision and pattern recognition},
  pages={16317--16326},
  year={2021}
}

@inproceedings{zhang2019detecting,
  title={Detecting and simulating artifacts in gan fake images},
  author={Zhang, Xu and Karaman, Svebor and Chang, Shih-Fu},
  booktitle={2019 IEEE international workshop on information forensics and security (WIFS)},
  pages={1--6},
  year={2019},
  organization={IEEE}
}

@inproceedings{zheng2021exploring,
  title={Exploring temporal coherence for more general video face forgery detection},
  author={Zheng, Yinglin and Bao, Jianmin and Chen, Dong and Zeng, Ming and Wen, Fang},
  booktitle={Proceedings of the IEEE/CVF international conference on computer vision},
  pages={15044--15054},
  year={2021}
}

@inproceedings{xu2023tall,
  title={Tall: Thumbnail layout for deepfake video detection},
  author={Xu, Yuting and Liang, Jian and Jia, Gengyun and Yang, Ziming and Zhang, Yanhao and He, Ran},
  booktitle={Proceedings of the IEEE/CVF international conference on computer vision},
  pages={22658--22668},
  year={2023}
}

@article{guan2022delving,
  title={Delving into sequential patches for deepfake detection},
  author={Guan, Jiazhi and Zhou, Hang and Hong, Zhibin and Ding, Errui and Wang, Jingdong and Quan, Chengbin and Zhao, Youjian},
  journal={Advances in Neural Information Processing Systems},
  volume={35},
  pages={4517--4530},
  year={2022}
}

@inproceedings{khalid2020oc,
  title={Oc-fakedect: Classifying deepfakes using one-class variational autoencoder},
  author={Khalid, Hasam and Woo, Simon S},
  booktitle={Proceedings of the IEEE/CVF conference on computer vision and pattern recognition workshops},
  pages={656--657},
  year={2020}
}

@inproceedings{larue2023seeable,
  title={Seeable: Soft discrepancies and bounded contrastive learning for exposing deepfakes},
  author={Larue, Nicolas and Vu, Ngoc-Son and {\v{S}}truc, Vitomir and Peer, Peter and Christophides, Vassilis},
  booktitle={Proceedings of the IEEE/CVF international conference on computer vision},
  pages={21011--21021},
  year={2023}
}

@article{leyva2024data,
  title={Data-agnostic face image synthesis detection using Bayesian CNNs},
  author={Leyva, Roberto and Sanchez, Victor and Epiphaniou, Gregory and Maple, Carsten},
  journal={Pattern Recognition Letters},
  volume={183},
  pages={64--70},
  year={2024},
  publisher={Elsevier}
}

@inproceedings{stamnas2025difffake,
  title={DiffFake: Exposing Deepfakes using Differential Anomaly Detection},
  author={Stamnas, Sotirios and Sanchez, Victor},
  booktitle={Proceedings of the Winter Conference on Applications of Computer Vision Workshops},
  pages={695--705},
  year={2025}
}

@inproceedings{jiang2020deeperforensics,
  title={Deeperforensics-1.0: A large-scale dataset for real-world face forgery detection},
  author={Jiang, Liming and Li, Ren and Wu, Wayne and Qian, Chen and Loy, Chen Change},
  booktitle={Proceedings of the IEEE/CVF conference on computer vision and pattern recognition},
  pages={2889--2898},
  year={2020}
}

@article{dolhansky2020deepfake,
  title={The deepfake detection challenge (dfdc) dataset},
  author={Dolhansky, Brian and Bitton, Joanna and Pflaum, Ben and Lu, Jikuo and Howes, Russ and Wang, Menglin and Ferrer, Cristian Canton},
  journal={arXiv preprint arXiv:2006.07397},
  year={2020}
}

@inproceedings{wang2020cnn,
  title={CNN-generated images are surprisingly easy to spot... for now},
  author={Wang, Sheng-Yu and Wang, Oliver and Zhang, Richard and Owens, Andrew and Efros, Alexei A},
  booktitle={Proceedings of the IEEE/CVF conference on computer vision and pattern recognition},
  pages={8695--8704},
  year={2020}
}

@inproceedings{liu2024evalcrafter,
  title={Evalcrafter: Benchmarking and evaluating large video generation models},
  author={Liu, Yaofang and Cun, Xiaodong and Liu, Xuebo and Wang, Xintao and Zhang, Yong and Chen, Haoxin and Liu, Yang and Zeng, Tieyong and Chan, Raymond and Shan, Ying},
  booktitle={Proceedings of the IEEE/CVF Conference on Computer Vision and Pattern Recognition},
  pages={22139--22149},
  year={2024}
}

@article{xu2023youku,
  title={Youku-mplug: A 10 million large-scale chinese video-language dataset for pre-training and benchmarks},
  author={Xu, Haiyang and Ye, Qinghao and Wu, Xuan and Yan, Ming and Miao, Yuan and Ye, Jiabo and Xu, Guohai and Hu, Anwen and Shi, Yaya and Xu, Guangwei and others},
  journal={arXiv preprint arXiv:2306.04362},
  year={2023}
}

@inproceedings{monfort2021spoken,
  title={Spoken moments: Learning joint audio-visual representations from video descriptions},
  author={Monfort, Mathew and Jin, SouYoung and Liu, Alexander and Harwath, David and Feris, Rogerio and Glass, James and Oliva, Aude},
  booktitle={Proceedings of the IEEE/CVF Conference on Computer Vision and Pattern Recognition},
  pages={14871--14881},
  year={2021}
}

@article{hosler2019video,
  title={The video authentication and camera identification database: A new database for video forensics},
  author={Hosler, Brian C and Zhao, Xinwei and Mayer, Owen and Chen, Chen and Shackleford, James A and Stamm, Matthew C},
  journal={IEEE access},
  volume={7},
  pages={76937--76948},
  year={2019},
  publisher={IEEE}
}

@article{kay2017kinetics,
  title={The kinetics human action video dataset},
  author={Kay, Will and Carreira, Joao and Simonyan, Karen and Zhang, Brian and Hillier, Chloe and Vijayanarasimhan, Sudheendra and Viola, Fabio and Green, Tim and Back, Trevor and Natsev, Paul and others},
  journal={arXiv preprint arXiv:1705.06950},
  year={2017}
}

@article{xu2024easyanimate,
  title={Easyanimate: A high-performance long video generation method based on transformer architecture},
  author={Xu, Jiaqi and Zou, Xinyi and Huang, Kunzhe and Chen, Yunkuo and Liu, Bo and Cheng, MengLi and Shi, Xing and Huang, Jun},
  journal={arXiv preprint arXiv:2405.18991},
  year={2024}
}

@article{wang2025wan,
  title={Wan: Open and Advanced Large-Scale Video Generative Models},
  author={Wang, Ang and Ai, Baole and Wen, Bin and Mao, Chaojie and Xie, Chen-Wei and Chen, Di and Yu, Feiwu and Zhao, Haiming and Yang, Jianxiao and Zeng, Jianyuan and others},
  journal={arXiv preprint arXiv:2503.20314},
  year={2025}
}

@inproceedings{huang2024vbench,
  title={Vbench: Comprehensive benchmark suite for video generative models},
  author={Huang, Ziqi and He, Yinan and Yu, Jiashuo and Zhang, Fan and Si, Chenyang and Jiang, Yuming and Zhang, Yuanhan and Wu, Tianxing and Jin, Qingyang and Chanpaisit, Nattapol and others},
  booktitle={Proceedings of the IEEE/CVF Conference on Computer Vision and Pattern Recognition},
  pages={21807--21818},
  year={2024}
}

@article{abu2016youtube,
  title={Youtube-8m: A large-scale video classification benchmark},
  author={Abu-El-Haija, Sami and Kothari, Nisarg and Lee, Joonseok and Natsev, Paul and Toderici, George and Varadarajan, Balakrishnan and Vijayanarasimhan, Sudheendra},
  journal={arXiv preprint arXiv:1609.08675},
  year={2016}
}

@misc{pyscenedetect,
  title = {PySceneDetect },
  howpublished = {\url{https://www.scenedetect.com/}},
  note = {Accessed: 2026-05-03}
}

@inproceedings{baek2019CRAFT,
  title={Character region awareness for text detection},
  author={Baek, Youngmin and Lee, Bado and Han, Dongyoon and Yun, Sangdoo and Lee, Hwalsuk},
  booktitle={Proceedings of the IEEE/CVF conference on computer vision and pattern recognition},
  pages={9365--9374},
  year={2019}
}

@misc{OpenCV,
  title = {OpenCV },
  howpublished = {\url{https://opencv.org/}},
  note = {Accessed: 2026-05-03}
}

@inproceedings{hu2023exploiting,
  title={Exploiting multiple sequence lengths in fast end to end training for image captioning},
  author={Hu, Jia Cheng and Cavicchioli, Roberto and Capotondi, Alessandro},
  booktitle={2023 IEEE International Conference on Big Data (BigData)},
  pages={2173--2182},
  year={2023},
  organization={IEEE}
}

@misc{VideoBLIP,
  title = {VideoBLIP},
  author = {Keunwoo Peter Yu},
  howpublished = {\url{https://github.com/yukw777/VideoBLIP}},
  note = {Accessed: 2026-05-03}
}

@misc{Diffusers,
  title = {Diffusers},
  howpublished = {\url{https://huggingface.co/docs/diffusers/index}},
  note = {Accessed: 2026-05-03}
}

@misc{Runway_API,
  title = {RunwayML Python API library},
  howpublished = {\url{https://github.com/runwayml/sdk-python}},
  note = {Accessed: 2026-05-03}
}

@misc{Luma_API,
  title = {LumaAI Python API library},
  howpublished = {\url{https://github.com/lumalabs/lumaai-python}},
  note = {Accessed: 2026-05-03}
}

@inproceedings{chollet2017xception,
  title={Xception: Deep learning with depthwise separable convolutions},
  author={Chollet, Fran{\c{c}}ois},
  booktitle={Proceedings of the IEEE conference on computer vision and pattern recognition},
  pages={1251--1258},
  year={2017}
}

@inproceedings{tan2019efficientnet,
  title={Efficientnet: Rethinking model scaling for convolutional neural networks},
  author={Tan, Mingxing and Le, Quoc},
  booktitle={International conference on machine learning},
  pages={6105--6114},
  year={2019},
  organization={PMLR}
}

@inproceedings{liu2021swin,
  title={Swin transformer: Hierarchical vision transformer using shifted windows},
  author={Liu, Ze and Lin, Yutong and Cao, Yue and Hu, Han and Wei, Yixuan and Zhang, Zheng and Lin, Stephen and Guo, Baining},
  booktitle={Proceedings of the IEEE/CVF international conference on computer vision},
  pages={10012--10022},
  year={2021}
}

@misc{gpt4o,
  title = {GPT-4o},
  howpublished = {\url{https://platform.openai.com/docs/models/gpt-4o}},
  note = {Accessed: 2026-05-03}
}

@inproceedings{selvaraju2017grad,
  title={Grad-cam: Visual explanations from deep networks via gradient-based localization},
  author={Selvaraju, Ramprasaath R and Cogswell, Michael and Das, Abhishek and Vedantam, Ramakrishna and Parikh, Devi and Batra, Dhruv},
  booktitle={Proceedings of the IEEE international conference on computer vision},
  pages={618--626},
  year={2017}
}

@article{ni2025genvidbench,
  title={Genvidbench: A challenging benchmark for detecting ai-generated video},
  author={Ni, Zhenliang and Yan, Qiangyu and Huang, Mouxiao and Yuan, Tianning and Tang, Yehui and Hu, Hailin and Chen, Xinghao and Wang, Yunhe},
  journal={arXiv preprint arXiv:2501.11340},
  year={2025}
}

@article{yang2024vript,
  title={Vript: A video is worth thousands of words},
  author={Yang, Dongjie and Huang, Suyuan and Lu, Chengqiang and Han, Xiaodong and Zhang, Haoxin and Gao, Yan and Hu, Yao and Zhao, Hai},
  journal={Advances in Neural Information Processing Systems},
  volume={37},
  pages={57240--57261},
  year={2024}
}

@article{wang2024videofactory,
      title={Swap Attention in Spatiotemporal Diffusions for Text-to-Video Generation}, 
      author={Wenjing Wang and Huan Yang and Zixi Tuo and Huiguo He and Junchen Zhu and Jianlong Fu and Jiaying Liu},
      journal={arXiv preprint arXiv:2305.10874},
      year={2024}, 
}

@inproceedings{jia2022visual,
  title={Visual prompt tuning},
  author={Jia, Menglin and Tang, Luming and Chen, Bor-Chun and Cardie, Claire and Belongie, Serge and Hariharan, Bharath and Lim, Ser-Nam},
  booktitle={European conference on computer vision},
  pages={709--727},
  year={2022},
  organization={Springer}
}

@inproceedings{ricker2024aeroblade,
  title={Aeroblade: Training-free detection of latent diffusion images using autoencoder reconstruction error},
  author={Ricker, Jonas and Lukovnikov, Denis and Fischer, Asja},
  booktitle={Proceedings of the IEEE/CVF Conference on Computer Vision and Pattern Recognition},
  pages={9130--9140},
  year={2024}
}

@inproceedings{kundu2025towards,
  title={Towards a universal synthetic video detector: From face or background manipulations to fully ai-generated content},
  author={Kundu, Rohit and Xiong, Hao and Mohanty, Vishal and Balachandran, Athula and Roy-Chowdhury, Amit K},
  booktitle={Proceedings of the Computer Vision and Pattern Recognition Conference},
  pages={28050--28060},
  year={2025}
}

@article{unterthiner2018towards,
  title={Towards accurate generative models of video: A new metric \& challenges},
  author={Unterthiner, Thomas and Van Steenkiste, Sjoerd and Kurach, Karol and Marinier, Raphael and Michalski, Marcin and Gelly, Sylvain},
  journal={arXiv preprint arXiv:1812.01717},
  year={2018}
}

@inproceedings{radford2021learning,
  title={Learning transferable visual models from natural language supervision},
  author={Radford, Alec and Kim, Jong Wook and Hallacy, Chris and Ramesh, Aditya and Goh, Gabriel and Agarwal, Sandhini and Sastry, Girish and Askell, Amanda and Mishkin, Pamela and Clark, Jack and others},
  booktitle={International conference on machine learning},
  pages={8748--8763},
  year={2021},
  organization={PmLR}
}

@article{liu2023pre,
  title={Pre-train, prompt, and predict: A systematic survey of prompting methods in natural language processing},
  author={Liu, Pengfei and Yuan, Weizhe and Fu, Jinlan and Jiang, Zhengbao and Hayashi, Hiroaki and Neubig, Graham},
  journal={ACM computing surveys},
  volume={55},
  number={9},
  pages={1--35},
  year={2023},
  publisher={ACM New York, NY}
}

@inproceedings{lester-etal-2021-power,
    title = "The Power of Scale for Parameter-Efficient Prompt Tuning",
    author = "Lester, Brian  and
      Al-Rfou, Rami  and
      Constant, Noah",
    booktitle = "Proceedings of the 2021 Conference on Empirical Methods in Natural Language Processing",
    pages = "3045--3059",
    year = "2021",
}

@article{zhu2023prompt,
  title={Prompt-based learning for unpaired image captioning},
  author={Zhu, Peipei and Wang, Xiao and Zhu, Lin and Sun, Zhenglong and Zheng, Wei-Shi and Wang, Yaowei and Chen, Changwen},
  journal={IEEE Transactions on Multimedia},
  volume={26},
  pages={379--393},
  year={2024},
  publisher={IEEE}
}

@article{liu2022prompt,
  title={Prompt-matched semantic segmentation},
  author={Liu, Lingbo and Chang, Jianlong and Yu, Bruce XB and Lin, Liang and Tian, Qi and Chen, Chang-Wen},
  journal={arXiv preprint arXiv:2208.10159},
  year={2022}
}

@inproceedings{ojha2023towards,
  title={Towards universal fake image detectors that generalize across generative models},
  author={Ojha, Utkarsh and Li, Yuheng and Lee, Yong Jae},
  booktitle={Proceedings of the IEEE/CVF Conference on Computer Vision and Pattern Recognition},
  pages={24480--24489},
  year={2023}
}

@misc{timm,
  title = {PyTorch Image Models},
  author = {Wightman, Ross},
  howpublished = {\url{https://github.com/huggingface/pytorch-image-models}},
  note = {Accessed: 2026-05-03}
}

@inproceedings{caron2021emerging,
  title={Emerging properties in self-supervised vision transformers},
  author={Caron, Mathilde and Touvron, Hugo and Misra, Ishan and J{\'e}gou, Herv{\'e} and Mairal, Julien and Bojanowski, Piotr and Joulin, Armand},
  booktitle={Proceedings of the IEEE/CVF international conference on computer vision},
  pages={9650--9660},
  year={2021}
}

@inproceedings{li2023amt,
  title={Amt: All-pairs multi-field transforms for efficient frame interpolation},
  author={Li, Zhen and Zhu, Zuo-Liang and Han, Ling-Hao and Hou, Qibin and Guo, Chun-Le and Cheng, Ming-Ming},
  booktitle={Proceedings of the IEEE/CVF Conference on Computer Vision and Pattern Recognition},
  pages={9801--9810},
  year={2023}
}

@misc{Veo3_API,
  title = {Generate videos with Veo 3.1 in Gemini API},
  howpublished = {\url{https://ai.google.dev/gemini-api/docs/video}},
  note = {Accessed: 2026-05-03}
}

@misc{Sora2_API,
  title = {Sora 2},
  howpublished = {\url{https://developers.openai.com/api/docs/models/sora-2}},
  note = {Accessed: 2026-05-03}
}

@article{ImagenetC,
  title={Benchmarking Neural Network Robustness to Common Corruptions and Perturbations},
  author={Dan Hendrycks and Thomas Dietterich},
  journal={Proceedings of the International Conference on Learning Representations},
  year={2019}
}

@inproceedings{kundu2026saga,
  title={Saga: Source attribution of generative ai videos},
  author={Kundu, Rohit and Mohanty, Vishal and Xiong, Hao and Jia, Shan and Balachandran, Athula and Roy-Chowdhury, Amit K},
  booktitle={Proceedings of the IEEE/CVF Conference on Computer Vision and Pattern Recognition},
  pages={21273--21283},
  year={2026}
}

@inproceedings{ben2026training,
  title={Training-free detection of generated videos via spatial-temporal likelihoods},
  author={Ben Hayun, Omer and Betser, Roy and Levi, Meir Yossef and Kassel, Levi and Gilboa, Guy},
  booktitle={Proceedings of the IEEE/CVF Conference on Computer Vision and Pattern Recognition},
  pages={16299--16310},
  year={2026}
}

@IEEEtranBSTCTL{IEEEexample:BSTcontrol,
  CTLuse_forced_etal       = "yes",
  CTLmax_names_forced_etal = "6",
  CTLnames_show_etal       = "1"
}

@misc{ffmpeg,
  title = {{FFmpeg}},
  howpublished = {\url{https://ffmpeg.org/}},
  note = {Accessed: 2026-05-03}
}

@inproceedings{xu2016msr,
  title = {{MSR-VTT}: A Large Video Description Dataset for Bridging Video and Language},
  author = {Xu, Jun and Mei, Tao and Yao, Ting and Rui, Yong},
  booktitle = {Proceedings of the IEEE conference on computer vision and pattern recognition},
  pages = {5288--5296},
  year = {2016}
}

\end{document}